\def\fullversion{}
\newif\iffull
\ifdefined\fullversion \fulltrue \fi
\iffull
\documentclass[sigconf,nonacm]{acmart}
\else
\documentclass[sigconf]{acmart}
\fi
\AtBeginDocument{%
  }

\iffull\else\fi
\copyrightyear{2027}
\acmYear{2027}
\setcopyright{cc}
\setcctype{by}
\acmConference[KDD '27]{Proceedings of the 33rd ACM SIGKDD Conference on Knowledge Discovery and Data Mining V.1}{August 01--05, 2027}{San Jose, CA, USA}
\acmBooktitle{Proceedings of the 33rd ACM SIGKDD Conference on Knowledge Discovery and Data Mining V.1 (KDD '27), August 01--05, 2027, San Jose, CA, USA}
\acmDOI{10.1145/3862868.3871193}
\acmISBN{979-8-4007-3134-1/2027/08}

\usepackage{dsfont}
\usepackage{adjustbox}
\usepackage{wrapfig}
\usepackage{multirow}
\theoremstyle{definition}

\usepackage{algorithm}
\usepackage{algpseudocode}%
\algnewcommand{\LineComment}[1]{\State \(\triangleright\) #1}

\usepackage{tikz}
\usepackage[inline]{enumitem}

\usepackage{mdframed}

\usepackage{subcaption}

\newboolean{commentsOn}
\setboolean{commentsOn}{false}

\ifthenelse{\boolean{commentsOn}}{
\newcommand{\berkay}[1]{{\color{purple}{\bf Berkay:} #1}}}
{\newcommand{\berkay}[1]{}}

\ifthenelse{\boolean{commentsOn}}{\newcommand{\ananth}[1]{{\color{orange}{\bf AS:} #1}}}
{\newcommand{\ananth}[1]{}}

\ifthenelse{\boolean{commentsOn}}{\newcommand{\jonathan}[1]{{\color{red}{\bf JR:} #1}}}
{\newcommand{\jonathan}[1]{}}

\ifthenelse{\boolean{commentsOn}}{\newcommand{\ruoyu}[1]{{\color{brown}{\bf RS:} #1}}}
{\newcommand{\ruoyu}[1]{}}

\ifthenelse{\boolean{commentsOn}}{\newcommand{\zengxiang}[1]{{\color{blue}{\bf ZL:} #1}}}
{\newcommand{\zengxiang}[1]{}}

\ifthenelse{\boolean{commentsOn}}{}

\ifthenelse{\boolean{commentsOn}}{}

\ifthenelse{\boolean{commentsOn}}{\newcommand{\todoproj}[1]{{\color{blue}{\bf TODO:} #1}}}
{\newcommand{\todoproj}[1]{}}

\DeclareRobustCommand*\circled[1]{{\small{\tikz[baseline=(char.base)]{ \node[shape=circle,draw,color=white,fill=black,inner sep=0.5pt] (char){#1};}}}}

\usepackage{microtype}

\newcommand{\shortsectionBf}[1]{
\vspace{3pt}%
\noindent {\bf #1}}

\newcommand{\codeurl}{\url{https://github.com/purseclab/adversarial-endgames}}
\newcommand{\artifactdoi}{10.5281/zenodo.25393558}
\newcommand{\datadoi}{10.5281/zenodo.25391542}
\newif\ifartifactdoiset
\artifactdoisettrue

\input{versions}
\usepackage{algpseudocode}
\usepackage{eso-pic} %

\begin{document}

\title{Discovery of Adversarial Endgame Chess Positions}

\author{Jonathan Rosenthal}
\orcid{0009-0004-5586-2684}
\affiliation{%
  \institution{Purdue University}
  \city{West Lafayette}
  \state{Indiana}
  \country{USA}}
\email{rosenth0@purdue.edu}

\author{Ananth Shreekumar}
\orcid{0009-0001-5814-3501}
\affiliation{%
  \institution{Purdue University}
  \city{West Lafayette}
  \state{Indiana}
  \country{USA}}
\email{ashreeku@purdue.edu}

\author{Ruoyu Song}
\orcid{0009-0008-8807-048X}
\affiliation{%
  \institution{Purdue University}
  \city{West Lafayette}
  \state{Indiana}
  \country{USA}}
\email{song464@purdue.edu}

\author{Raymond Muller}
\orcid{0000-0002-4315-4160}
\affiliation{%
  \institution{Purdue University}
  \city{West Lafayette}
  \state{Indiana}
  \country{USA}}
\email{mullerr@purdue.edu}

\author{Zengxiang Lei}
\orcid{0000-0002-7639-438X}
\affiliation{%
  \institution{Purdue University}
  \city{West Lafayette}
  \state{Indiana}
  \country{USA}}
\email{lei67@purdue.edu}

\author{Z. Berkay Celik}
\orcid{0000-0001-7362-8905}
\affiliation{%
  \institution{Purdue University}
  \city{West Lafayette}
  \state{Indiana}
  \country{USA}}
\email{zcelik@purdue.edu}

\renewcommand{\shortauthors}{Rosenthal et al.}

\begin{abstract}
  Modern chess engines are widely treated as ground-truth oracles, yet in specific \textit{adversarial positions} they choose moves that change the game-theoretic outcome. Because the state space is vast and errors are sparse, we study query-efficient discovery and analysis of such errors using \textit{endgame tablebases} as a mathematical ground truth. Our core contribution is a data-driven characterization of the error landscape: adversarial positions are not uniformly distributed but instead form \textit{dense local clusters}. For Stockfish, the probability of finding an adversarial position in the neighborhood of a known error is $13\times$ to $46\times$ the base rate. The effect is not an artifact of one engine, one search paradigm, or one game: it persists under Monte Carlo tree search and in other games (International Draughts and Xiangqi). Guided by this structure, we introduce \textit{Adversarial Search via Local Exploration (AS-LE)}, a hybrid sampling algorithm that combines global exploration with targeted local search. AS-LE discovers $1.65\times$ to $4.1\times$ as many unique adversarial positions as the strongest of the combinatorial search and learned baselines we adapt from other domains. Transferability separates shared errors from engine-specific ones: adversarial positions transfer readily between the engines Winter and Floyd, while the errors of the top-rated engine Stockfish are idiosyncratic. We further show that discovery does not require a tablebase, or any engine stronger than the one under audit: a proxy oracle built from the target engine's own per-move win/draw/loss labels, computed with a larger search budget, retains most true errors at usable precision. Finally, we close the loop from audit to repair: finetuning Winter's evaluation network on AS-LE's own discoveries leaves it measurably harder to attack, with AS-LE finding $16$--$26\%$ fewer positions against the repaired engine at no measurable cost in playing strength.

\end{abstract}



\maketitle
\iffull
\AddToShipoutPictureFG*{\AtPageUpperLeft{\raisebox{-59pt}{\makebox[\paperwidth][c]{\normalsize
  \begin{tabular}{c}
  Extended version of \textit{Discovery of Adversarial Endgame Chess Positions}\\
  (Accepted at the ACM SIGKDD Conference on Knowledge Discovery and Data Mining, KDD 2027)
  \end{tabular}}}}}
\fi
\newif\ifshowavailability
\iffull\ifartifactdoiset\showavailabilitytrue\fi\else\showavailabilitytrue\fi
\ifshowavailability
\noindent\begin{minipage}{\columnwidth}\small\raggedright\textbf{Resource Availability:}\\
Code: \href{https://doi.org/\artifactdoi}{\nolinkurl{https://doi.org/}\artifactdoi} (GitHub: \codeurl). Data: \href{https://doi.org/\datadoi}{\nolinkurl{https://doi.org/}\datadoi}.
\end{minipage}\par
\fi

\section{Introduction}\label{sec:introduction}

Chess has long served as a benchmark domain for advances in artificial intelligence, from early game tree search algorithms to contemporary deep learning applications. %
Modern chess engines, from Stockfish~\citep{stockfish} and Leela Chess Zero~\citep{lc0} to research systems such as AlphaZero~\citep{alphazero}, have decisively outperformed human players for the past two decades.

\begin{figure}[t] %
    \centering
    \begin{subfigure}[b]{0.49\columnwidth}
        \centering
        \includegraphics[width=\textwidth]{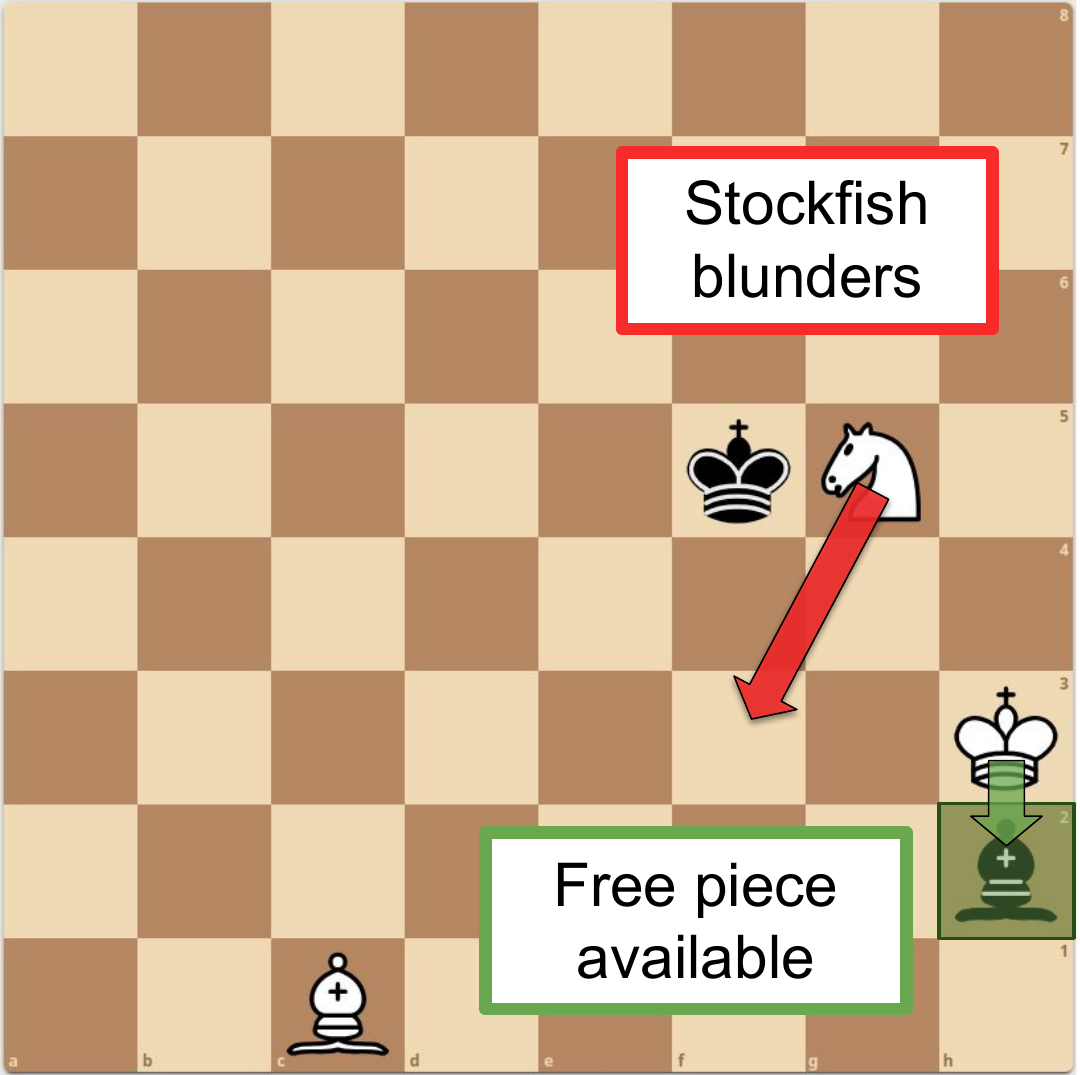} 
        \caption{5-piece Stockfish error.}
        \label{fig:motivation1}
    \end{subfigure}
    \begin{subfigure}[b]{0.49\columnwidth}
        \centering
        \includegraphics[width=\textwidth]{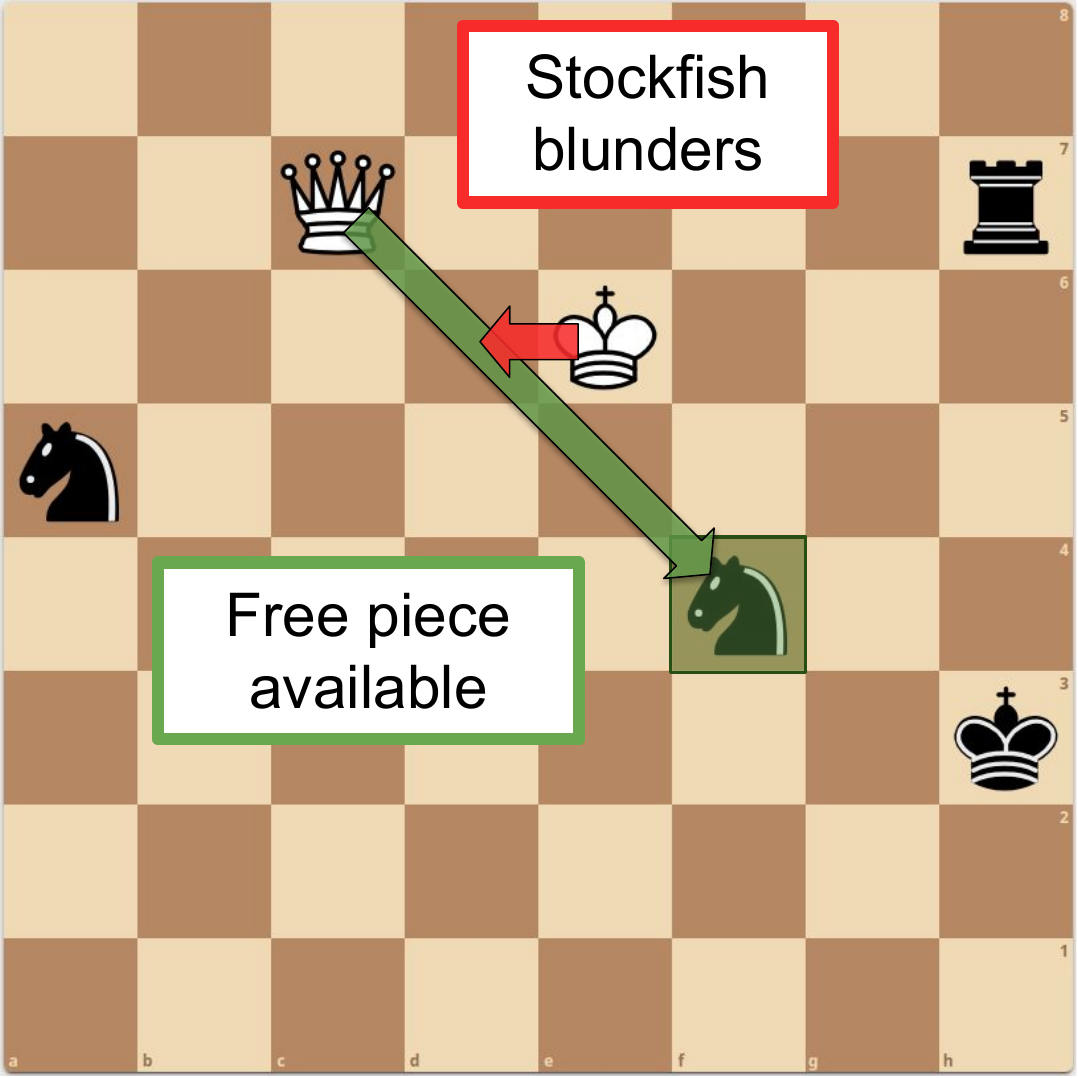}
        \caption{6-piece Stockfish error.}
        \label{fig:motivation2}
    \end{subfigure}
    \caption{Illustration of adversarial chess positions. In each position, the green move is the best move, %
    whereas Stockfish's selected red move is an error which changes the theoretical outcome from a win for White to a draw. %
    }
    \Description{Two endgame chess positions illustrating adversarial examples for Stockfish: in each subfigure a free piece is highlighted as the human move, while Stockfish instead chooses a suboptimal move, turning a win into a draw.}
    \label{fig:motivation}
\end{figure}

Despite significant advances in computer chess, engines still make errors in certain \emph{endgame} positions (i.e., board positions with few pieces)~\citep{sadmine2023stockfish}. We refer to these as \emph{adversarial positions}: endgame positions that reveal weaknesses in engine decision making, leading to suboptimal play that alters the theoretical game outcome (e.g., turning a win into a draw or loss, or a draw into a loss). Figure~\ref{fig:motivation} shows two adversarial positions (explained in Section~\ref{sec:background}).

\looseness=-1
From a data mining perspective, adversarial-position discovery is an instance of black-box auditing: uncovering rare but consequential errors in an enormous discrete input space using computationally expensive queries~\citep{miller1990empirical,godefroid2008automated,forrester2000}. Similar structures arise when stress-testing combinatorial decision systems such as planning/search procedures~\citep{steinmetz2022debugging}, program optimizers and compilers~\citep{yang2011finding}, or configuration solvers~\citep{brummayer2009fuzzing}, where correctness can only be assessed via simulation or verification.
In contrast, chess endgames provide a rigorous testbed because endgame tablebases (huge databases encoding perfect-play outcomes~\citep{Endgamet31:online}) exist
and thus serve as a ground-truth oracle. This enables objectively measuring error rates, structural properties (e.g., clustering), and sampling efficiency.

However, efficiently discovering such rare errors is difficult for one primary reason. The sheer number of possible chess positions (estimated at $10^{43}$ by \citet{ShannonProgramming1950}), even in endgame scenarios%
, makes exhaustive search impractical. Although tablebases contain perfect-play information for any position with up to seven pieces, these huge databases (18~TB for seven-piece tablebases in the most popular format, Syzygy) do not contain any information on engine errors. Therefore, finding all adversarial positions for a specific chess engine is computationally intractable.

These challenges motivate methods that discover errors without exhaustively enumerating the tablebases. Prior work is related but does not address this goal. \citet{sadmine2023stockfish} identified critical weaknesses in top engines' endgame play, but relied on uniform position generation, which confined them to subsets of five-piece tablebases; evaluations of Leela's endgame performance~\citep{haque2021road} and of AlphaZero-style agents in Chinese checkers~\citep{karki2024evaluating} analyze existing positions rather than generating adversarial ones. A recent study of position generation~\citep{pettersson2024transforming} used generative adversarial networks and decoder-only transformers to produce \emph{realistic} positions, not positions that induce suboptimal play. This leaves two gaps: (1) which classes of sampling or search method are most effective for discovering adversarial positions under realistic query budgets, and (2) what the structure of adversarial regions is and how vulnerabilities compare across competitive engines.

This paper asks: \emph{How can we efficiently discover outcome-changing engine errors in the endgame, using a limited number of expensive engine queries?} Because it is not feasible to check every position in a tablebase on every engine, adversarial-position discovery is best viewed as a \emph{query-efficient} rare-event mining problem over a massive discrete space, where correctness is only observable through the tablebase. We evaluate our methods on three open-source engines that differ widely in both playing strength and evaluation-function design (Stockfish, Winter, and Floyd), and we study transferability both across engines and across configurations of the same engine (e.g., different node budgets) to separate shared errors from configuration-specific ones. %

We begin by establishing a key structural property of the error landscape: adversarial positions are \textit{densely clustered}, and this clustering persists across search paradigms (Alpha-Beta~\citep{knuth1975analysis} and Monte Carlo tree search~\citep{coulom2006efficient}) and even across games (chess, International Draughts, and Xiangqi). We then formalize the discovery problem and, guided by this topology, design \textit{Adversarial Search via Local Exploration (AS-LE)}, which alternates global exploration with targeted local search and substantially improves unique discovery, while remaining simple enough to be adopted by engine developers. We benchmark AS-LE against representative families of discrete search and sampling methods: classical combinatorial search (random-restart hill climbing, simulated annealing, tabu search, and evolutionary algorithms), Markov Chain Monte Carlo (MCMC) sampling~\citep{metropolis1953equation}, and learned samplers (Generative Flow Networks~\citep{bengio2021flow} and reinforcement learning). Finally, we analyze the transferability of discovered positions across engines and across node budgets of the same engine, and show that discovery remains viable when the ground-truth oracle is replaced by win/draw/loss labels from the target engine itself.

In summary, our key contributions are as follows: 
\begin{itemize}[leftmargin=3.0mm]
    \item We show that adversarial positions form dense local clusters: a neighbor of a known adversarial position is $13\times$ to $46\times$ as likely to be adversarial as a neighbor of a uniformly sampled non-adversarial position. The effect persists for an MCTS-based engine (Monty~\citep{monty}) and in International Draughts (Scan~\citep{scan}) and Xiangqi (Pikafish~\citep{pikafish}).
    \item Guided by this topology, we design \textit{Adversarial Search via Local Exploration (AS-LE)}. Benchmarked against discrete search and sampling methods that we adapt to this problem (uniform sampling, MCMC, classical combinatorial search, and learned samplers), AS-LE discovers $1.65\times$ to $4.1\times$ as many unique adversarial positions as the best-performing baseline in each setting.
    \item We provide, to the best of our knowledge, the first cross-engine transferability study of adversarial positions, where the strongest engine's errors transfer less readily than a weaker engine's: positions found for Winter transfer to Floyd at $54\%$, versus $41\%$ for those found for Stockfish. Such transfer rates indicate which errors are worth tracking across engine updates.
    \item We show that discovery does not require a tablebase, or any engine stronger than the one under audit: replacing the oracle with the engine's own per-move win/draw/loss labels retains $75$--$80\%$ of the true errors encountered, at $66$--$77\%$ precision.
    \item We close the loop from audit to repair: finetuning Winter's evaluation network on AS-LE's discoveries cuts its blunder rate on held-out discoveries from $100\%$ to $43.7\%$, and AS-LE then discovers $16$--$26\%$ fewer positions against the repaired engine, at no measurable cost in playing strength.
    
\end{itemize}

\kddonly{An extended version of this paper with all appendices is available on arXiv~\cite{extendedversion}.}

\section{Related Work}
\label{sec:related_work}

Our work combines adversarial auditing with discrete sampling to test software robustness. We situate it within data mining and contrast our discrete setting with continuous adversarial examples and with adversarial game policies.

\shortsectionBf{Auditing Black-Box Systems via Sampling.}
Efficiently discovering rare events or anomalies in black-box systems is a core data mining problem. In continuous domains such as vision it is typically formulated as finding adversarial examples by gradient descent~\citep{madry2018towards}; for discrete domains like text, code, or board games, gradients are unavailable and the problem becomes combinatorial search. Standard approaches for discrete auditing include fuzzing and random testing. In the chess domain, \citet{sadmine2023stockfish} audited Stockfish using uniform random sampling, which establishes baseline error rates but is computationally inefficient for \textit{mining} rare errors in so vast a state space. We move from uniform sampling to \textit{density-based active search}~\citep{garnett2012bayesian,jiang2017efficient}, exploiting the local clustering of adversarial positions to substantially improve discovery rates.

\shortsectionBf{High-Dimensional Discrete Space Sampling.}
Sampling high-reward objects from discrete spaces is central to applications from molecule generation to checking software configurations. Markov Chain Monte Carlo (MCMC)~\citep{metropolis1953equation}, classical metaheuristics such as simulated annealing~\citep{kirkpatrick1983optimization} and tabu search~\citep{glover1986future}, and, more recently, Generative Flow Networks (GFlowNets)~\citep{bengio2021flow} are standard tools for this task, but none exploits the landscape of our problem: on the dense, isolated clusters that logical errors form, these general-purpose methods are less efficient than AS-LE. Exploiting locality rather than sweeping globally is a standard theme in graph mining, where \textit{local} clustering methods recover a dense region around a seed without processing the entire graph~\citep{andersen2006local,spielman2013local}.

\shortsectionBf{Adversarial Approaches in Games.}
\citet{gleave2020adversarial} and \citet{wang2023adversarial} demonstrated that agents can be trained to defeat superhuman opponents such as KataGo by taking actions outside the victim's training distribution. Their goal is to \textit{defeat} an agent, often by inducing pathological play; ours is more directly aligned with auditing. Closer to our setting, \citet{lan2022alphazero} perturb recorded Go positions with one or two meaningless stones that mislead both the policy-value network and the MCTS of AlphaZero-like agents, judged against an approximate search-based oracle. We instead generate \textit{static positions} independently of game records and search for those where an engine's recommended move is provably wrong under perfect play, using endgame tablebases as the oracle for the game-theoretic outcome and labeling a position adversarial when the engine's move changes that outcome. This yields verifiable regression tests rather than an adversarial policy that must itself be trained and evaluated.

\section{Preliminaries and the Error Landscape}
\label{sec:background}

We first summarize the components that our methodology treats as black boxes (chess engines) and oracles (tablebases). We then establish the empirical property that shapes the rest of the paper, namely that adversarial positions concentrate in dense local clusters.

\shortsectionBf{Chess Engines and Endgame Tablebases.} Modern chess engines, such as Stockfish~\citep{stockfish}, achieve superhuman performance by combining search algorithms with position evaluation functions. The search, typically a highly optimized variant of Alpha-Beta pruning~\citep{knuth1975analysis}, explores a tree of move sequences. As the tree is too large to search completely, the search continues until the allocated time or \textit{node budget}---the number of positions it may examine---is exhausted. The \textit{evaluation function} assigns a score to board positions within this tree, predicting the game's outcome: a win, draw or loss.

In the endgame (positions with few pieces), engine evaluations can be inaccurate~\citep{sadmine2023stockfish}. This weakness can be eliminated by \textit{endgame tablebases}~\citep{strohlein1970untersuchungen}, which are precomputed databases containing the exact win/loss/draw outcome for every possible position up to a certain number of pieces. However, their large size (the 6-piece tablebase ranges from 150~GB to 1.2~TB depending on the format) makes them impractical for resource-constrained environments, such as a Web browser, where engines must fall back on their potentially flawed search and evaluation functions.

\shortsectionBf{Motivating Example.} %
One would expect top-level engines to be perfect in simple endgames, but prior work shows otherwise~\citep{sadmine2023stockfish}. Figure~\ref{fig:motivation} shows two positions, one 5-piece and one 6-piece, in which Stockfish~\citep{stockfish} (the strongest engine currently available~\citep{tcec_s29}) discards a win. In Figure~\ref{fig:motivation1} it declines a free bishop and retreats its knight, conceding a draw from a winning position. In Figure~\ref{fig:motivation2} it sacrifices its queen with a king move instead of capturing an unprotected knight, and does so even at $64{,}000$ nodes, ten times the largest budget used in our experiments (Section~\ref{sec:experimental_setup}).

\shortsectionBf{The Clustering Intuition.}
\label{ssec:clustering_intuition}
Discovery at scale means searching an enormous discrete space in which adversarial outcomes are rare and every query is expensive, since it requires running the engine under a node budget and consulting the tablebase. Uniform sampling therefore spends most of its iterations on non-adversarial positions, which motivates biasing the search toward promising regions---but doing so requires knowing how adversarial positions are distributed among legal ones. Engine errors might be independent events from speculative pruning or hash collisions; we hypothesize instead that they are \textit{densely clustered}.

\begin{figure}[t]
    \centering
    \begin{subfigure}[b]{0.49\columnwidth}
        \centering
        \includegraphics[width=\textwidth]{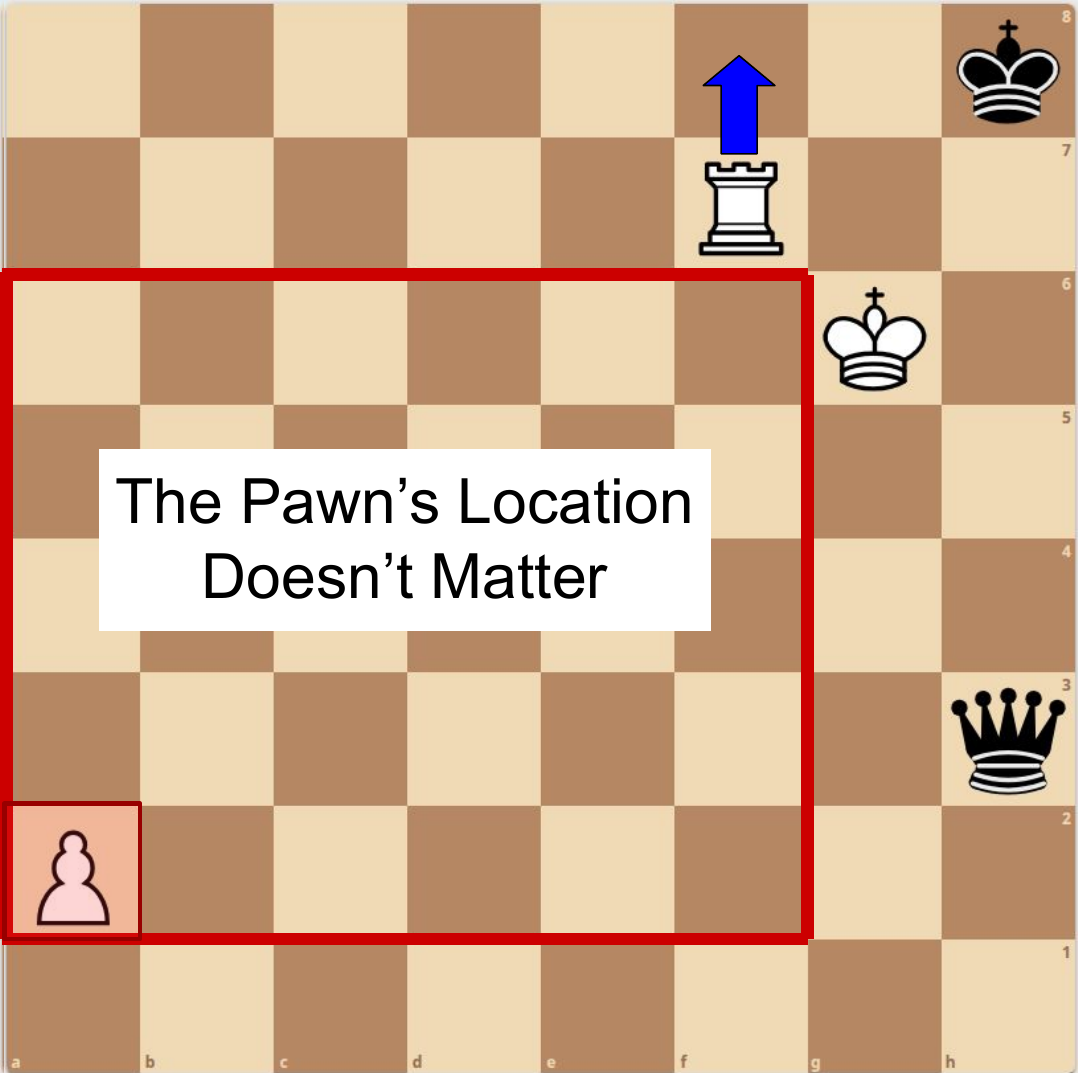}
    \end{subfigure}
    \hfill
    \begin{subfigure}[b]{0.49\columnwidth}
        \centering
        \includegraphics[width=\textwidth]{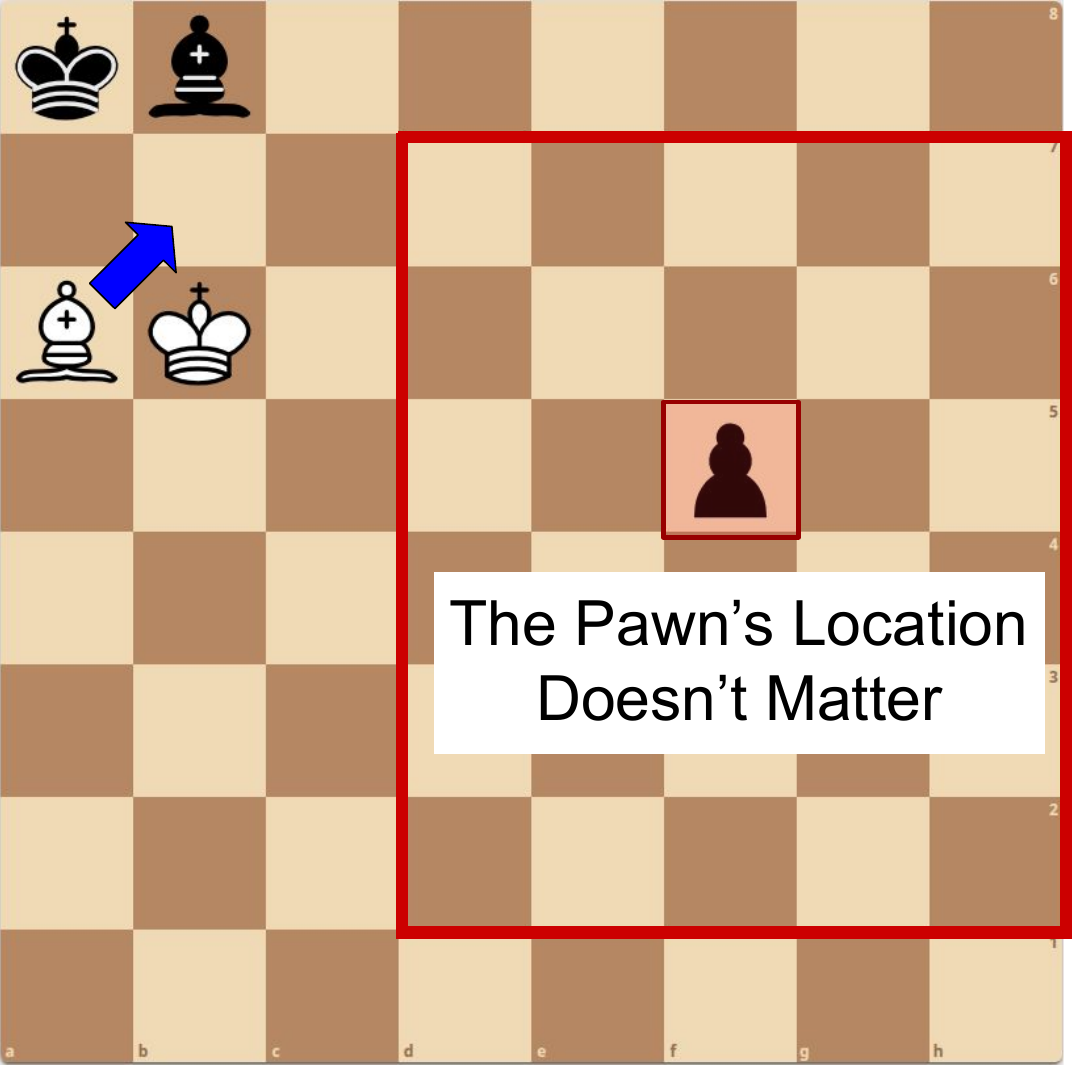}
    \end{subfigure}
    \caption{If the engine misses the checkmate (blue), moving the pawn to any square in the red box likely yields another adversarial position, forming a dense cluster of errors.}
    \Description{Two side-by-side chess diagrams illustrating a clustered engine error: a checkmate motif highlighted in blue and a region of pawn moves highlighted in red that produces nearby adversarial positions.}
    \label{fig:asle_motivation}
\end{figure}

Engine errors often stem from specific tactical motifs, such as a fortress setup~\citep{SteingrimssonFortresses2021} or a zugzwang~\citep{HaworthZugwang2011}. If an engine fails to recognize a checkmate sequence in position $b$, perturbing a non-critical piece yields a neighbor $b_{neighbor}$ that likely retains the tactical features causing the error (Figure~\ref{fig:asle_motivation}). Consequently, if $b$ is adversarial, the probability that $b_{neighbor}$ is adversarial should be substantially higher than the base rate.

\looseness=-1
\shortsectionBf{Measuring the Clustering Effect.}
We empirically compared the density of adversarial positions in the neighborhood of two kinds of seeds: \emph{regular} positions (uniformly sampled legal positions on which the engine does not err) and \emph{adversarial} positions (discovered via the uniform sampler of Section~\ref{ssec:adapting_samplers}). We define a \emph{neighbor} as any position reachable by moving a single piece to any empty square, without changing its type, and a \emph{cluster} as a maximal set of adversarial positions that is connected under this neighbor relation.
We sampled seeds of both kinds in equal numbers, generated their legal neighbors, and tested whether they are adversarial. We ran this analysis against two engines with %
different search paradigms, Stockfish (Alpha-Beta) and Monty~\citep{monty} (Monte Carlo tree search, MCTS)\footnote{Engine versions: Monty dev-20260713-0950aff1, Scan 3.1, Pikafish dev-20260716-7c09ec25; Stockfish as in Section~\ref{sec:experimental_setup}.}, with $800$ positions of each kind per setting for Monty and all positions on file for Stockfish ($880$--$27{,}470$). To test whether the effect is specific to chess, we repeated the analysis in International Draughts against the engine Scan~\citep{scan} ($4$--$7$ pieces) and in Xiangqi against the engine Pikafish~\citep{pikafish} ($5$--$6$ pieces), using the same protocol.

\begin{table}[h!]
\centering
\caption{Adversarial density analysis in chess: the probability of finding an adversarial neighbor around Regular versus Adversarial positions, for Stockfish (Alpha-Beta) and Monty (MCTS). Corresponding results for International Draughts and Xiangqi, along with full sweeps over all node budgets and piece counts, are in \appref{app:full_density}. Ratios are computed from unrounded probabilities.}
\label{tab:clustering_analysis}
\renewcommand{\arraystretch}{0.9}
\begin{adjustbox}{max width=\linewidth}
\begin{tabular}{cccccccc}
\toprule
& & \multicolumn{3}{c}{\textit{Stockfish (Alpha-Beta)}} & \multicolumn{3}{c}{\textit{Monty (MCTS)}} \\
\cmidrule(lr){3-5} \cmidrule(lr){6-8}
\textit{Pieces} & \textit{Nodes} & \textit{Reg. (\%)} & \textit{Adv. (\%)} & \textit{Ratio} & \textit{Reg. (\%)} & \textit{Adv. (\%)} & \textit{Ratio} \\
\midrule
5 & 6400 & 0.11 & 5.17 & 45.6$\times$ & 0.07 & 17.37 & 249.0$\times$ \\
5 & 400  & 0.54 & 10.71 & 19.7$\times$ & 0.14 & 14.68 & 103.1$\times$ \\
\midrule
6 & 6400 & 0.20 & 6.10 & 30.2$\times$ & 0.16 & 8.36 & 53.8$\times$ \\
6 & 400  & 0.84 & 11.35 & 13.4$\times$ & 0.23 & 10.21 & 44.8$\times$ \\
\bottomrule
\end{tabular}
\end{adjustbox}
\end{table}

Table~\ref{tab:clustering_analysis} presents the results. The \textit{Ratio} column indicates how much more likely a neighbor is to be adversarial if the seed is adversarial compared to a regular seed. The clustering effect is large in every setting. For 5-piece positions at 6400 nodes, a neighbor of an adversarial position is roughly \textit{46 times} as likely to be adversarial as a neighbor of a regular position. Moreover, the effect is not specific to Alpha-Beta search: for the MCTS-based engine Monty, adversarial neighbors are between $38.1\times$ and $249.0\times$ as likely as the base rate (full node-budget sweep in \appref{app:full_density}). Nor is it specific to chess: in International Draughts, adversarial neighbors are between $12.9\times$ and $25.7\times$ as likely as the base rate (Table~\xnum{tab:full_density_draughts}, \appref{app:full_density}), and in Xiangqi the ratio exceeds $47\times$ in every setting (\xref{Table}{tab:full_density_xiangqi}). The ratio depends on the chosen neighbor relation, and a coarser or finer notion of locality changes its magnitude but not the conclusion. For Stockfish at $6{,}400$ nodes, moving a piece only to an adjacent square gives $72\times$ (five pieces) and $40\times$ (six), and taking the positions after a legal move gives $31\times$ and $35\times$, against $46\times$ and $30\times$ for our one-piece relation. This confirms that adversarial positions concentrate in dense regions where an engine errs systematically.

\section{Discovering Adversarial Positions}
\label{sec:methodology}

We model the discovery of adversarial chess positions as a sampling problem over the set of legal board configurations. In this section, we formalize \emph{adversarial positions} as \emph{outcome-changing} engine errors under perfect play---prior work~\citep{sadmine2023stockfish} has identified such positions empirically, but has not formalized this weakness in a way that supports systematic discovery and evaluation. We then propose a high-level system framework, present \textit{Adversarial Search via Local Exploration (AS-LE)}, an algorithm designed to match the clustered error landscape established in Section~\ref{sec:background}, describe how we adapt general-purpose samplers to this problem, and finally show how the tablebase itself can be replaced when none is available.

\subsection{Formal Problem Statement}
\label{sec:problem_statement}
Let $\mathcal{B}$ be the set of all \emph{legal} chessboard positions. Throughout, we call a position legal if it satisfies the static rules of chess: each side has exactly one king, the side not to move is not in check, and no pawn stands on the first or last rank. Such a position need not be reachable from the starting position (Section~\ref{sec:discussion}). For each position $b \in \mathcal{B}$, let $\mathcal{M}(b)$ be its set of legal moves, and let $g(b, m) \in \mathcal{B}$ be the position that results from playing move $m \in \mathcal{M}(b)$. Let $\mathcal{T} \subset \mathcal{B}$ be the set of terminal positions, such as checkmate, stalemate, and a draw under the fifty-move rule. Finally, let $h : \mathcal{T} \rightarrow \{-1, 0, 1\}$ map each terminal position to its result from White's perspective: $1$ for a win, $0$ for a draw, and $-1$ for a loss.

We represent the chess engine as a function $f$ that maps each nonterminal position $b \in \mathcal{B} \setminus \mathcal{T}$ to the move $f(b) \in \mathcal{M}(b)$ that it \emph{perceives} as best.

We formally define a tablebase as a function $\mathbb{O} : \mathcal{B} \rightarrow \{-1, 0, 1\}$ that maps each position to its result under perfect play. Writing $\sigma(b) = +1$ if White is to move in $b$ and $\sigma(b) = -1$ otherwise, and recalling that outcomes are given from White's perspective, $\mathbb{O}$ is the minimax value
\begin{equation}
\mathbb{O}(b) = \begin{cases}
    \max_{m \in \mathcal{M}(b)} \mathbb{O}\big(g(b, m)\big) & b \not\in \mathcal{T},\; \sigma(b) = +1 \\
    \min_{m \in \mathcal{M}(b)} \mathbb{O}\big(g(b, m)\big) & b \not\in \mathcal{T},\; \sigma(b) = -1 \\
    h(b) & b \in \mathcal{T}
\end{cases},
\label{eq:oracle}
\end{equation}
which tablebases compute by retrograde analysis over the finite set of positions with a given material configuration. A position may admit several moves that preserve its outcome, and playing any of them is not an error.

\begin{figure}
    \centering
    \includegraphics[width=1\linewidth]{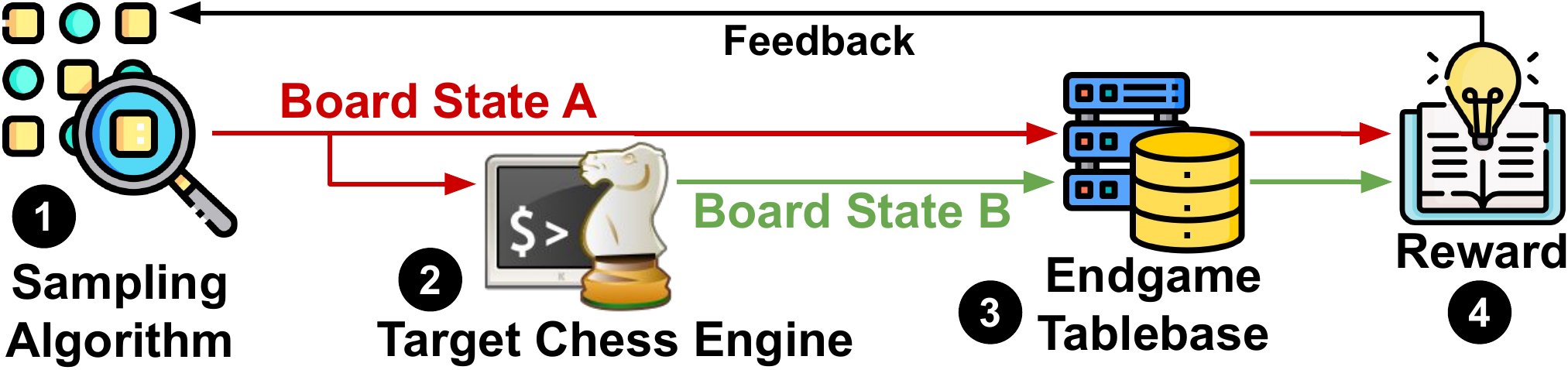}
    \caption{Overview of the end-to-end discovery pipeline. A sampler proposes a position \circled{1}, the target engine selects a move under a fixed node budget \circled{2}, the tablebase supplies the perfect-play outcome before and after that move \circled{3}, and the resulting adversarial/non-adversarial verdict is stored and converted into a reward that guides the next proposal \circled{4}.}
    \Description{Block diagram of the end-to-end pipeline: a sampler proposes a chess position, an engine selects a move under a node budget, the tablebase evaluates outcomes before/after the move, and the result is used to label/store adversarial positions and provide reward feedback to the sampler.}
    \label{fig:system}
\end{figure}

Given a target engine $f$, we call a position $b$ \emph{adversarial} if the engine's move changes its game-theoretic outcome under perfect play, an \textit{outcome-changing} error. Our goal is to discover positions in the set $\mathcal{A} \subseteq \mathcal{B}$ of adversarial positions, those nonterminal $b$ for which
\begin{equation}
\mathbb{O}\big(g(b, f(b))\big) \neq \mathbb{O}(b).
\label{eq:global_objective}
\end{equation}

\subsection{High-Level System Overview}

We cast discovery as sampling from $\mathcal{B}$ and evaluate every candidate through the iterative pipeline of Figure~\ref{fig:system}: a sampler proposes a position \circled{1}, the target engine $f$ selects a move under a fixed node budget \circled{2}, and the tablebase supplies $\mathbb{O}$ before and after that move \circled{3}. Positions satisfying Equation~\ref{eq:global_objective} are stored, and the verdict becomes a reward that guides the next proposal \circled{4}. Only the sampler differs among the methods we compare.

\subsection{Adversarial Search via Local Exploration}%
\label{ssec:asle}
The clustering property identified in Section~\ref{sec:background} (Table~\ref{tab:clustering_analysis}) implies that general-purpose optimization methods may be inefficient if they do not explicitly account for locality. An optimal strategy should instead explore globally to find a cluster, then exploit locally to exhaust the cluster. Based on this insight, we propose Algorithm~\ref{alg:asle}: \textit{Adversarial Search via Local Exploration (AS-LE)}, a hybrid algorithm that alternates between two distinct search modes.

\begin{algorithm}[t!]
\caption{Adversarial Search via Local Exploration (AS-LE)}
\label{alg:asle}
\begin{algorithmic}[1]
\State \textbf{Initialize:} $Q_{explore} \leftarrow \emptyset$, $\mathcal{A}_{found} \leftarrow \emptyset, \text{Visited} \leftarrow \emptyset$
\While{budget not exhausted}
    \If{$Q_{explore}$ is empty} \Comment{Phase 1: Global Discovery}
        \State $\text{Visited} \leftarrow \emptyset$; $b \leftarrow \text{UniformSample}(\mathcal{B})$
        \State $Q_{explore}.\text{push}(b)$
    \Else \Comment{Phase 2: Local Exploration}
        \State $b \leftarrow Q_{explore}.\text{pop}()$ \Comment{$Q_{explore}$ is a LIFO stack}
        \If{$b \notin \text{Visited}$}
            \State $\text{Visited}.\text{add}(b)$
            \State \textit{// Budget use}
            \If{$\text{IsAdversarial}(b)$}
                \State $\mathcal{A}_{found}.\text{add}(b)$
                \For{$b_{neighbor} \in \text{GetNeighbors}(b)$}
                    \State $Q_{explore}.\text{push}(b_{neighbor})$
                \EndFor
            \EndIf
        \EndIf
    \EndIf
\EndWhile
\end{algorithmic}
\end{algorithm}

\shortsectionBf{Phase 1: Global Discovery.} Since the location of clusters is unknown, we begin with uniform sampling over the legal state space. This ensures global coverage and prevents initialization bias.  We continue this until a seed adversarial position is identified.

\shortsectionBf{Phase 2: Local Exploration.} Once a seed is identified, AS-LE switches to a local search. We generate neighbors by moving any piece to an empty square such that the result is legal; if the moved piece is not a king, its type is resampled with probability $p_t$. The seed's neighbors are pushed onto $Q_{explore}$, a last-in-first-out stack; whenever a popped position is adversarial, its neighbors are pushed in turn. Positions already queried since the last seed are skipped. This recursively mines the cluster (\texttt{GetNeighbors} and the frontier $Q_{explore}$ in Algorithm~\ref{alg:asle}).

\subsection{Adapting Baseline Samplers}
\label{ssec:adapting_samplers}

To the best of our knowledge, prior work on adversarial position generation has relied solely on uniform sampling~\citep{sadmine2023stockfish}. However, sophisticated sampling methods exist for other domains characterized by large, sparse state spaces. We propose the following adaptations to apply these techniques to our specific problem.

\shortsectionBf{Uniform Sampling.} For our baseline, we first sample squares for the white and black kings. For each further piece, we sample squares and non-king piece types (white/black pawn, knight, bishop, rook, or queen) until the desired piece count is reached.

\shortsectionBf{Markov Chain Monte Carlo (MCMC).} Markov Chain Monte Carlo (MCMC) methods sample from a target distribution by constructing a Markov chain whose stationary distribution matches the target. In our experiments, we instantiate this family using the Metropolis--Hastings (MH) algorithm~\citep{metropolis1953equation,hastings1970monte}, which proposes local perturbations and accepts or rejects them to explore the state space.

We use a proposal distribution over \emph{states} that is symmetric, so that the MH acceptance probability reduces to a ratio of target densities. Here, a \emph{state} $x$ is a legal board configuration with a fixed piece count (e.g., all 5-piece positions).

The initial state is drawn from the uniform sampler described above, and each proposal step applies the same single-piece perturbation as AS-LE's local exploration (Section~\ref{ssec:asle}): a randomly chosen piece is moved to a random empty square, and, if it is not a king, its type is resampled with probability $p_t$. This keeps the piece count fixed and preserves exactly one king per side, satisfying the state constraint above. The proposal is symmetric by construction: for any pair of states $x,y$ connected by one such move, proposing $x$ from $y$ is as likely as proposing $y$ from $x$.

\shortsectionBf{Combinatorial Search.}
We further adapt four classical combinatorial optimization algorithms. All four operate on the same single-piece perturbation neighborhood as MH and optimize the unified reward described at the end of this subsection, under the same engine-query budget as every other sampler. \emph{Random-Restart Hill Climbing (RRHC)}~\citep{russell2010artificial} moves to a proposed neighbor whenever its reward is greater than or equal to the current reward---accepting equal rewards lets the search traverse the reward plateaus that dominate our landscape---and restarts from a fresh uniform sample after $1024$ steps without strict improvement. \emph{Simulated Annealing (SA)}~\citep{kirkpatrick1983optimization} additionally accepts reward-decreasing proposals with a probability governed by an exponentially cooling temperature. \emph{Tabu Search (TS)}~\citep{glover1986future} performs steepest-ascent moves over the full neighborhood, while a fixed-tenure tabu list of visited positions prevents cycling. Finally, an \emph{Evolutionary Algorithm (EA)}~\citep{holland1992adaptation} evolves a population of $64$ positions using tournament selection, elitism, square-wise crossover, and the same single-piece mutation.

\shortsectionBf{Learned Samplers.} We further adapt two learned samplers that train a generative policy against the unified reward. For \emph{Reinforcement Learning (RL)}~\citep{sutton2018reinforcement}, we use Proximal Policy Optimization (PPO)~\citep{schulman2017proximal}, which learns a policy that maximizes expected reward; states are encoded as a 2D board matrix, and actions select a piece and its destination square. To encourage diversity, each episode starts by sampling the kings' locations uniformly. Non-king pieces are then placed on empty squares until the desired piece count is reached. \emph{Generative Flow Networks (GFlowNets)}~\citep{bengio2021flow} instead learn a stochastic policy that samples objects with probability proportional to a positive reward $R(x)$, aiming for a diverse set of high-reward outcomes rather than a single reward-maximizing mode. GFlowNets reuse the same state and action spaces as RL and are trained with the subtrajectory balance (SubTB) objective and a learned backward policy. SubTB generalizes trajectory balance~\citep{malkin2022trajectory} by matching flows on partial trajectories, which is reported to improve credit assignment and training stability~\citep{madan2023learning,shen2023towards}.

\shortsectionBf{Reward Functions.}
Aside from uniform sampling and our own proposed method (AS-LE, Section~\ref{ssec:asle}), all methods described herein require a defined reward function. We adopt a unified reward structure across all baselines. A minimal reward $\epsilon > 0$ is assigned to all positions to ensure numerical stability. We grant a small reward to positions that are legal as defined in Section~\ref{sec:problem_statement}. This reward increases if the position is materially balanced, as extreme material advantages (e.g., one side possessing five queens) rarely yield adversarial positions. Finally, the maximal reward is reserved for adversarial positions. We provide further details in \appref{sec:reward}.

\subsection{Substituting the Oracle}
\label{ssec:proxy_oracle}

The framework above obtains the perfect-play operator $\mathbb{O}$ from a tablebase, which confines discovery to positions a tablebase covers. Because the oracle is a single component of the pipeline (\circled{3} in Figure~\ref{fig:system}), it can be replaced without touching the sampler, and we describe here the substitute we evaluate in Section~\ref{eva:notb}.

\shortsectionBf{Search-Based Proxy Oracle.} The target engine selects its move under a \textit{player} budget of $N_p$ nodes. The proxy oracle then searches the position resulting from every legal move for $N_o$ nodes and maps each evaluation to a win, draw, or loss label using centipawn thresholds (win $\geq +150$, draw within $[-100, +100]$, loss $\leq -150$; evaluations between bands remain unclassified). In place of Equation~\ref{eq:global_objective}, a position is flagged as a candidate adversarial position if the label reached by the engine's move is strictly worse than that of some alternative move. The draw band is inherited from Stockfish's own win/draw/loss model, in which $\pm 100$ centipawns is the point where a win and a draw become equally likely; we checked the resulting thresholds against Syzygy rather than fitting them to it (\appref{app:proxy_oracle}). The proxy uses the same engine as the player and differs from it only in the node budget $N_o$, so no stronger external verifier is assumed.

\begin{figure*}[t]
    \centering
    \includegraphics[width=\linewidth]{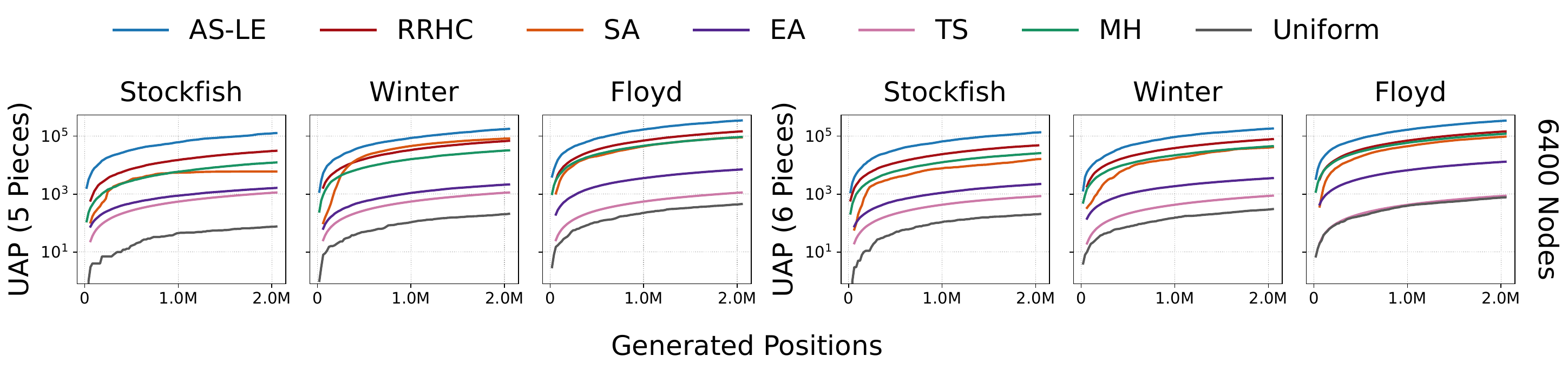}
    \caption{Log-scale Unique Adversarial Positions (UAP) of sampling methods on three engines (columns Stockfish, Winter, and Floyd), for 5-piece (left) and 6-piece (right) positions, at a $6400$-node budget. Curves are means over three runs (two for RRHC against Stockfish at $6$ pieces, one for Uniform). For other node budgets refer to \appref{app:more_experiments}.}
    \Description{Grid of plots comparing sampling methods by the number of unique adversarial chess positions found (log scale), across engines and piece counts, at a 6400-node budget.}
    \label{fig:uap_usr_comparison}
\end{figure*}

\section{Evaluation}\label{sec:evaluation}
We evaluate AS-LE and the samplers we adapt from other domains along four dimensions. Section~\ref{eva:comparison} benchmarks AS-LE against the combinatorial search baselines (RRHC, SA, TS, EA), MH, and uniform sampling, testing the clustering hypothesis of Section~\ref{sec:background}, and reports how discovery scales with the target engine's node budget. Section~\ref{eva:transferability} asks whether positions discovered for one engine transfer to others, separating shared errors from engine-specific ones. Section~\ref{eva:notb} examines whether discovery survives the removal of the ground-truth oracle. Section~\ref{eva:closing_loop} closes the loop, using the discovered positions to repair the target engine. %
\kddonly{The node-budget sweep, the learned samplers, and a qualitative error analysis are in Appendices~\xnum{app:more_experiments}--\xnum{app:qualitative} of the extended version~\cite{extendedversion}.}%
\fullonly{The appendix reports the node-budget sweep (Appendix~\xnum{app:more_experiments}), the learned samplers (Appendix~\xnum{app:learned_samplers}), and a qualitative error analysis (Appendix~\xnum{app:qualitative}).}

\subsection{Experimental Setup}\label{sec:experimental_setup}

\shortsectionBf{Chess Engines.}
We evaluate our system using three chess engines: Stockfish dev-20241004-81c1d310~\citep{stockfish}, Winter v4.02~\citep{Winter}, and Floyd v0.9~\citep{Floyd}, selected to span both playing strength and evaluation-function design: Stockfish uses an NNUE~\citep{nasu2018efficiently}, Winter a small graph neural network, and Floyd a traditional handcrafted evaluation function. All use variants of the Alpha-Beta search. Each engine runs on a single thread and uses a fixed $1$ MB transposition table (minimal size sufficient for the largest node budget) and a node budget of $400$, $800$, $1600$, $3200$, or $6400$ nodes, fixed per experiment.

\shortsectionBf{Implementation Details.} We implemented Metropolis--Hastings, uniform sampling, the combinatorial baselines, and AS-LE from scratch. The learned samplers use PyTorch~\citep{pytorch}, TorchGFN~\citep{torchgfn}, and Stable-Baselines3~\citep{stable-baselines3}. Additional details are in \appref{app:implementation}. Our code and data are available at \codeurl.

\shortsectionBf{Evaluation Metrics.}
All methods are compared at a common budget of $2{,}048{,}000$ generated positions, each evaluated with one engine query and a pair of tablebase lookups (the perfect-play outcome before and after the engine's move). Throughout, a \emph{configuration} $c$ is an engine together with a node budget, and $\mathcal{A}_c = \{b \in \mathcal{B} \mid \mathbb{O}(g(b, c(b))) \neq \mathbb{O}(b)\}$ is the set of positions that are adversarial for $c$, i.e., Equation~\ref{eq:global_objective} with $c$ in place of $f$. All three metrics below are defined in terms of $\mathcal{A}_c$.

\emph{Unique Adversarial Positions} (UAP), our primary metric, counts distinct discoveries. Writing $\mathcal{Q}^i_c$ for the set of distinct positions among the first $i$ generated in a run against $c$, we define $\text{UAP}^i_c = |\mathcal{Q}^i_c \cap \mathcal{A}_c|$. Because $\mathcal{Q}^i_c$ is a set, regenerating a position that has already been found consumes a query without increasing UAP.

\emph{Adversarial Position Transferability} (APT) asks whether errors carry over between two configurations, which may differ in engine, in node budget, or in both. Let $\mathcal{D}_{c_1}$ be the adversarial positions a completed run discovers for $c_1$, that is, $\mathcal{Q}^i_{c_1} \cap \mathcal{A}_{c_1}$ at the full budget. We define $\text{APT}(c_1, c_2) = 100\% \times |\mathcal{D}_{c_1} \cap \mathcal{A}_{c_2}| \,/\, |\mathcal{D}_{c_1}|$: the percentage of the positions found for $c_1$ that are also adversarial for $c_2$.

\emph{Precision} and \emph{recall} apply only where the tablebase is replaced by the proxy oracle of Section~\ref{ssec:proxy_oracle}, and score the proxy's verdict against tablebase ground truth. Let $\mathcal{V}$ be the positions a run visits and $\mathcal{F} \subseteq \mathcal{V}$ those the proxy flags as adversarial. Precision is $|\mathcal{F} \cap \mathcal{A}_c| \,/\, |\mathcal{F}|$, the fraction of flags that are genuine, and recall is $|\mathcal{F} \cap \mathcal{A}_c| \,/\, |\mathcal{V} \cap \mathcal{A}_c|$, the fraction of the true errors present in $\mathcal{V}$ that the proxy catches. Since the proxy guides the search, both describe the discovery loop's own visit distribution rather than uniformly sampled positions.

\subsection{Efficacy of Sampling Approaches}
\label{eva:comparison}

We first compare AS-LE against the combinatorial search baselines (RRHC, SA, TS, and EA), MH, and uniform sampling. Figure~\ref{fig:uap_usr_comparison} plots the number of Unique Adversarial Positions (UAP), on a logarithmic scale, for each method across three different engines (Stockfish, Winter, Floyd) and two piece count configurations (5 and 6 pieces), at a $6400$-node budget (other node budgets are in \appref{app:more_experiments}).

The resulting hierarchy corroborates the density analysis of Section~\ref{sec:background}. AS-LE outperforms all other methods in each of the $30$ evaluated settings, discovering between $1.65\times$ and $4.1\times$ as many unique adversarial positions as the strongest baseline in that setting, and in every setting its weakest run beats every baseline run. The gap is widest in the hardest setting: against Stockfish with a $6400$-node budget and 5 pieces, AS-LE discovers $127{,}841$ unique adversarial positions, a $4.1\times$ improvement over RRHC ($31{,}301$). The ordering also holds beyond chess. Repeating the comparison in International Draughts and Xiangqi, AS-LE remains the strongest sampler at every piece count, the only close call being simulated annealing in $7$-piece Draughts (Appendix~\xnum{app:other_games}, Figures~\xnum{fig:uap_draughts} and~\xnum{fig:uap_xiangqi}\xsuffix{app:other_games}).

This ordering reflects the structure of the solution space. Adversarial positions are densely clustered (Table~\ref{tab:clustering_analysis}), and the reward between clusters is constant. The classical methods all pick their next move by comparing scores, so between clusters there is nothing to compare, and what separates them is only how fast they abandon a barren region and restart. Which one is strongest therefore varies with the target (RRHC against Stockfish and Floyd, SA against Winter). The weakest pay additional overheads: TS spends its budget evaluating entire neighborhoods, and EA's crossover recombines two cluster members into a position outside either cluster. AS-LE instead separates the two regimes, harvesting each cluster through its exploration stack and reverting to uniform seeding between them; ablating its components (\appref{app:asle_ablation}) locates the advantage in this decomposition rather than in the restart rule.

MH's strong performance is likewise consistent with our hypothesis: relying on local perturbations, it exploits the clustering property once it stumbles upon a valid region, but lacks AS-LE's explicit local-exploitation phase and so mines clusters less efficiently. Uniform sampling, the primary methodology of prior work~\citep{sadmine2023stockfish}, performs worst, confirming that finding these positions by chance is statistically improbable.

The learned samplers (GFlowNets and PPO) are consistently outperformed by AS-LE, MH, and RRHC despite far greater compute---roughly a week of GPU time for PPO against under a day of CPU time per heuristic sampler. Given the landscape, this is expected, since a sparse reward offers a global policy no gradient between disjoint clusters. We treat it as corroborating the clustering hypothesis rather than as a verdict on the methods (\appref{app:learned_samplers}).

Discovery becomes harder as the target engine is given more search: sweeping the node budget from $400$ nodes (matching prior work~\citep{sadmine2023stockfish}) to $6400$ lowers AS-LE's yield steadily, since deeper search resolves the tactical oversights that produce many errors (\appref{app:more_experiments}). Even at the largest budgets AS-LE still finds substantial numbers of errors, suggesting that structural weaknesses such as unrecognized fortresses persist where tactical ones do not, and Floyd's decline is the shallowest, consistent with its handcrafted evaluation erring on structural rather than tactical grounds.

\subsection{Adversarial Position Transferability}
\label{eva:transferability}

\begin{figure}[t]
    \centering
    \includegraphics[width=\linewidth]{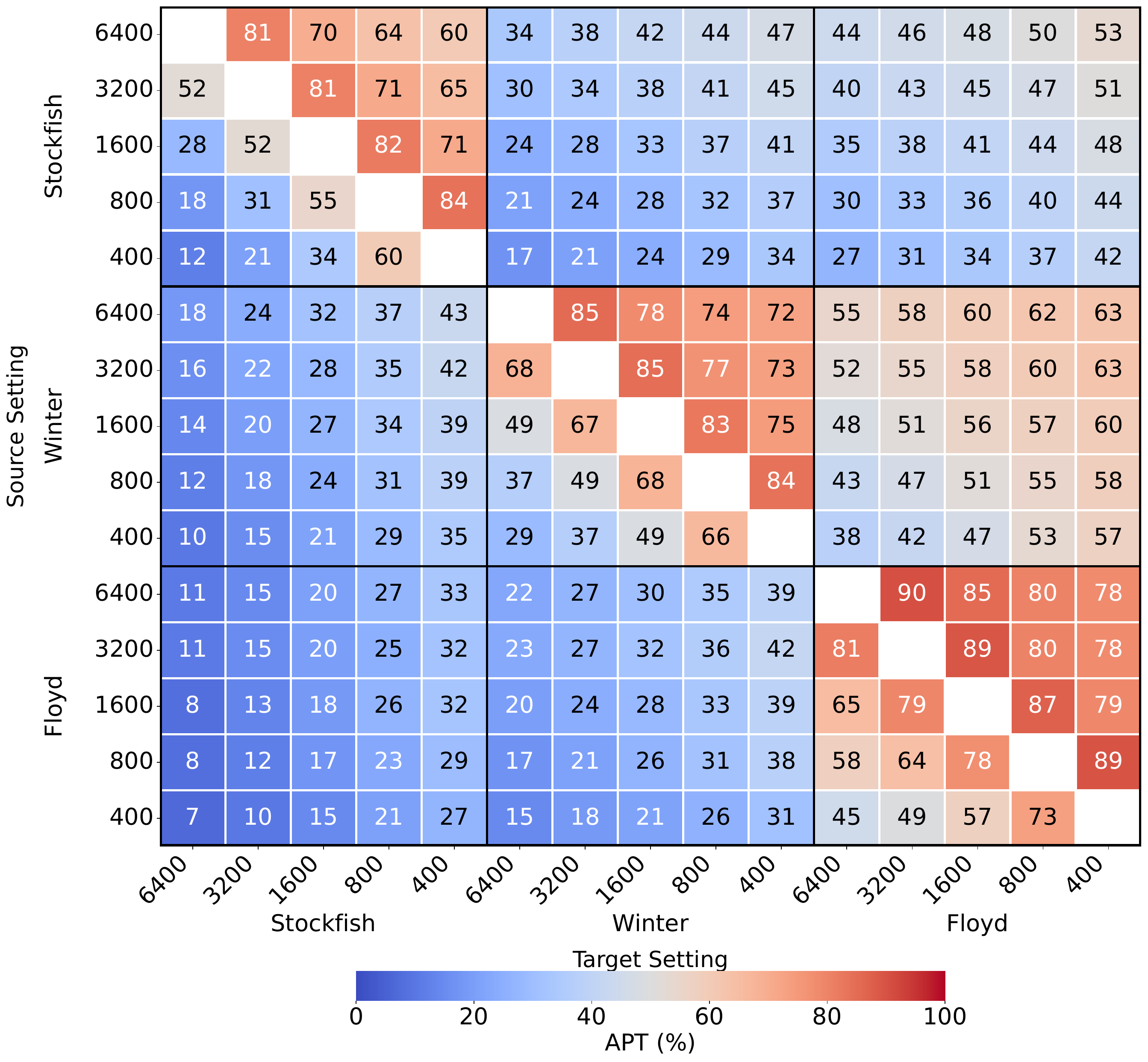}
    \caption{Five-piece Adversarial Position Transferability (APT) matrix. Intra-engine transferability decreases as the node-budget gap widens. Positions generated for Winter transfer to Floyd more readily than those for the stronger Stockfish, suggesting that Winter and Floyd share errors. Same-setting entries on the diagonal are omitted.} %
    \Description{Heatmap matrix of adversarial position transferability between engines and node-budget settings; diagonal cells show intra-engine transfer and off-diagonal cells show inter-engine transfer.}
    \label{fig:transferability}
    \vspace{-10pt}
\end{figure}

Beyond discovery efficiency, we ask whether errors are engine-specific or reflect shared vulnerabilities. A key question in adversarial machine learning is transferability: does an input designed to fool Model A also fool Model B? We define \textit{Adversarial Position Transferability (APT)} as the probability that a position discovered for a source engine $c_1$ is also adversarial for a target engine $c_2$. The transferability matrix in Figure~\ref{fig:transferability} shows how adversarial positions generated for a source engine and node budget (rows) transfer to a target engine and node budget (columns).

\shortsectionBf{Intra-Engine Transferability.} We first measured transferability between different configurations of the \textit{same} engine (e.g., Stockfish 400 nodes vs. Stockfish 6400 nodes). Transferability decreases as the difference between search-node budgets grows. This holds whether the node budget increases or decreases. When moving to a higher budget, the engine's deeper search can resolve the error. Conversely, a lower budget drastically changes the shape of the search tree, which can cause previously adversarial positions to no longer be problematic. Notably, positions generated for Stockfish are the least transferable across its own node settings, suggesting its evaluation is highly sensitive to search depth, making its vulnerabilities more configuration-specific.

\shortsectionBf{Inter-Engine Transferability.}
If adversarial positions were universally difficult, those able to fool the strongest engine should transfer readily to weaker ones. Our data contradicts this: positions discovered for \textit{Winter} transfer to \textit{Floyd} at a markedly higher rate than positions discovered for the stronger \textit{Stockfish} do ($54\%$ vs.\ $41\%$ APT, averaged over the node-budget combinations in Figure~\ref{fig:transferability}). Adversariality is therefore not merely a function of difficulty; it reflects distinct \textit{kinds of error}.
Winter and Floyd likely share structural weaknesses common to less heavily tuned search implementations, whereas the positions that fool Stockfish tend to be idiosyncratic, exploiting advanced pruning heuristics such as ProbCut~\citep{buroprobcut1995} that the other two may not even employ.

\subsection{Discovery without Tablebase Access}
\label{eva:notb}

Our pipeline relies on tablebases as the ground-truth operator $\mathbb{O}$, which limits discovery to positions with at most seven pieces. We therefore ask whether adversarial positions can still be discovered when no tablebase is available, using the search-based proxy oracle of Section~\ref{ssec:proxy_oracle} in place of $\mathbb{O}$.

\shortsectionBf{Setup.} We run AS-LE against Stockfish on 5- and 6-piece positions, guided solely by the proxy oracle. The tablebase is consulted only afterwards, to label the visited positions for this evaluation. We test three pairs of player and oracle budgets, $(N_p, N_o) \in \{(400, 400), (400, 6400), (6400, 6400)\}$, and visit $0.5$ to $2$ million positions per setting. We report \emph{precision}, the share of flagged positions that are truly adversarial, and \emph{recall}, the share of truly adversarial visited positions that the proxy flags. Table~\ref{tab:proxy_summary} summarizes the results, and Table~\xnum{tab:notb} in \appref{app:proxy_oracle} gives the full confusion matrices.

\begin{table}[t]
\centering
\caption{Tablebase-free discovery against Stockfish, by player/oracle node budget ($N_p/N_o$). \textit{Hits} is the share of visited positions that are adversarial and flagged.}
\label{tab:proxy_summary}
\renewcommand{\arraystretch}{0.9}
\begin{adjustbox}{max width=\linewidth}
\begin{tabular}{lcccccc}
\toprule
& \multicolumn{3}{c}{\textit{5 pieces}} & \multicolumn{3}{c}{\textit{6 pieces}} \\
\cmidrule(lr){2-4} \cmidrule(lr){5-7}
$N_p/N_o$ & \textit{Prec. (\%)} & \textit{Rec. (\%)} & \textit{Hits (\%)} & \textit{Prec. (\%)} & \textit{Rec. (\%)} & \textit{Hits (\%)} \\
\midrule
$400/6400$ & \textbf{66} & \textbf{80} & \textbf{6.34} & \textbf{77} & \textbf{75} & \textbf{7.35} \\
$400/400$ & 34 & 59 & 3.13 & 39 & 53 & 3.30 \\
$6400/6400$ & 9 & 53 & 0.89 & 23 & 42 & 1.31 \\
\bottomrule
\end{tabular}
\end{adjustbox}
\end{table}

\shortsectionBf{With a Budget Advantage.} When the oracle has $16\times$ the player's budget ($N_o/N_p = 6400/400$, the extremes of our node-budget range), discovery without a tablebase is effective, reaching $75$--$80\%$ recall at $66$--$77\%$ precision. The deeper oracle search resolves most of the errors that the player's shallower search could not see, and it raises the fewest false flags of any setting ($2.2$--$3.3\%$ of visited positions). The guidance is correspondingly accurate: confirmed errors make up $6.3\%$ and $7.4\%$ of all visited positions at $5$ and $6$ pieces, about twice the share at $400/400$ and six to seven times that at $6400/6400$.

\shortsectionBf{At Equal Budgets.} Without that advantage the proxy is much weaker. At $400/400$ it still recovers $53$--$59\%$ of the true errors at $34$--$39\%$ precision. Searching every successor separately exposes shallow errors that the player's own search missed, so the proxy remains usable as a prefilter. At $6400/6400$, precision falls to $9$--$23\%$. This is expected: the errors that survive a strong player's search are exactly those the same search cannot detect. The flags are then dominated by evaluation noise near the label thresholds, and guided exploration clusters where the proxy contradicts itself rather than around true errors. With $5$ pieces, false positives outnumber true positives more than ten to one.

Proxy-guided discovery therefore works when verification can afford a much larger budget than the player's search, as an offline audit usually can, and it offers a path toward auditing beyond the reach of tablebases.

\subsection{Closing the Loop: Repairing the Engine}
\label{eva:closing_loop}

An audit is only as valuable as the repair it enables. An adversarial position is usually evaluated adequately itself; it is the engine's search over its descendants that errs. We therefore took $304{,}424$ adversarial positions AS-LE found against Winter as seeds and expanded each into the descendants that search relies on: every position after a legal move or on the engine's expected line, labeled with its exact tablebase outcome. Finetuning Winter's evaluation network on the resulting $10$M positions, mixed with its original $260$M training set, gives $\text{Winter}^{+}$, which AS-LE then re-attacks. \appref{app:closing_loop} gives the full protocol and a sweep over the data mixture.

\shortsectionBf{Blunder Rate and Playing Strength.} We first replay held-out AS-LE discoveries, positions on which stock Winter errs by construction. $\text{Winter}^{+}$ still errs on $43.74\%$ of them, its \emph{blunder rate}, and the largest data mixture we trained brings this down to $29.26\%$. The gain is not memorization: across the $15$ trained variants, positions seen in training are misplayed only $0.41$ percentage points less often than held-out ones, within a per-model standard error of about $1$ point. Nor does the gain cost playing strength. In $13{,}636$ games against stock Winter, $\text{Winter}^{+}$ scored $+1.89 \pm 3.72$ Elo, and a sequential probability ratio test ruled out any loss larger than $5$ Elo, which is less than one percentage point of expected score.

\shortsectionBf{Re-Attack.} With the same budget of $2{,}048{,}000$ queries, AS-LE finds $25.8\%$ fewer distinct adversarial positions against $\text{Winter}^{+}$ than against stock Winter at $5$ pieces, and $15.7\%$ fewer at $6$. At $5$ pieces the result is clean: all three $\text{Winter}^{+}$ runs fall below both stock runs at every node budget. The reduction also grows with the budget: $\text{Winter}^{+}$ yields $0.79$, $0.73$ and $0.68$ times as many positions as stock Winter at $400$, $1600$ and $6400$ nodes. The repair therefore helps most at the deepest search we tested, the setting that matters most in practice, since engines used for analysis or in tournaments search deeper still. AS-LE still succeeds on $5.8$--$10.8\%$ of its queries against $\text{Winter}^{+}$, so the claim we support is that the audit makes the engine measurably harder to attack, not that it eliminates its errors.

\shortsectionBf{A Failed First Attempt.} The improvement is not automatic. Our first attempt used a similar number of seeds ($319$K, against $304$K) and as many positions ($10$M), but drew the seeds evenly across material signatures. Because AS-LE's discoveries concentrate in the material the engine misjudges most, this \emph{balanced} selection undersampled exactly that material. It left both the blunder rate ($79.18\%$) and AS-LE's yield ($1.00\times$ and $0.96\times$ the stock yield) statistically unchanged.

\shortsectionBf{Gain or Relocation.} A repair could also just move the errors elsewhere, and transferability tests this. Only $\text{APT}(\text{Winter}, \text{Winter}^{+}) = 43.0\%$ of the positions found against stock Winter still beat $\text{Winter}^{+}$. In the other direction, $\text{APT}(\text{Winter}^{+}, \text{Winter}) = 60.1\%$ of the positions found against $\text{Winter}^{+}$ already beat stock Winter. The attacker is thus pushed into a residue of positions the original network also erred on, rather than onto a new weakness. The failed first attempt, by contrast, is nearly symmetric ($79.0\%$ and $79.8\%$), as expected of a network that barely changed. Because the two directions are measured on different positions, we also tested both networks on a common pool that neither selected: $18{,}000$ positions AS-LE found against Stockfish and Floyd. $\text{Winter}^{+}$ errs on $24.5\%$ of them, against $31.0\%$ for stock Winter, and less often in all twelve settings. About a third of its errors on this pool are new, so the repair is a net reduction with partial relocation.

\section{Discussion and Limitations}
\label{sec:discussion}

\shortsectionBf{Scope of the Ground-Truth Oracle.}
Our notion of adversariality is defined relative to a tablebase, which confines the audit to positions with at most seven pieces. This is what makes each discovered position a verifiable search error rather than a stylistic difference: in middlegames and openings an ``error'' can only be measured as disagreement between engines. Section~\ref{eva:notb} takes a first step past this constraint without removing it: the proxy oracle stays precise only while its node budget greatly exceeds the player's.

\shortsectionBf{Extent of the Repair.}
Section~\ref{eva:closing_loop} shows that the audit is actionable, not that it is sufficient: AS-LE still succeeds on $5.8$--$10.8\%$ of its queries against the repaired network, and we verified playing strength only for the network we report, not for the heavier mixtures. Whether iterating the loop converges or merely relocates the errors is open. Nor did we try seeds from other samplers: since the repair depends on the adversarial mass seen rather than on the number of distinct seeds (\appref{app:closing_loop}), AS-LE's role in it is throughput, supplying adversarial data more cheaply than the baselines.

\shortsectionBf{Reachability and Occurrence in Play.}
We identify static positions, not the \textit{trajectories} needed to reach them. For a sample of $90$ adversarial positions, $15$ five-piece and $15$ six-piece for each of Stockfish, Winter and Floyd, we constructed \textit{proof games}: legal move sequences from the standard starting position that reach the discovered position. One exists for every sampled position (\appref{app:qualitative}), and such positions also arise in actual play (\appref{app:occurrence}). We tested Stockfish at $6{,}400$ nodes on the $142{,}689$ distinct five- and six-piece positions from the $121{,}332$ rated Lichess games of January 2013, where it errs nine to ten times as often as on uniformly sampled positions. In Stockfish's self-play, $1.8\%$ of the games that reach such an endgame pass through a position it misjudges. Recovering such sequences automatically, by backward search, is future work.

\shortsectionBf{Comparison with Other Algorithms.}
Mechanically, AS-LE belongs to the multi-start family and we claim no novelty for its components; the contribution is matching a simple procedure to the measured structure of the error landscape. What differs is that it keeps no incumbent and needs no improvement signal, decisive on a plateau-dominated landscape, and enumerates each cluster through a frontier stack instead of passing through it; \appref{app:asle_relation} makes the comparison precise. Its local phase is closest to adaptive cluster sampling~\citep{thompson1990adaptive}, in which every sampled unit that meets a condition triggers sampling of its neighbors, a design known to suit rare, clustered populations such as the error sets we measure.

\section{Conclusion}\label{conclusion}
We studied the query-efficient discovery of adversarial endgame positions, on which strong engines make outcome-changing errors under perfect play. Our central finding is that such positions form dense local clusters, a property holding across engines, search paradigms (Alpha-Beta and MCTS), and games (chess, International Draughts, and Xiangqi). Adversarial Search via Local Exploration (AS-LE), which alternates uniform global seeding with systematic local exploration, discovers $1.65\times$ to $4.1\times$ as many unique adversarial positions as the strongest combinatorial search, MCMC, and learned baselines under matched query budgets. Transferability separates shared errors from engine-specific ones: adversarial positions transfer readily between Winter and Floyd, while Stockfish's errors are idiosyncratic and highly sensitive to its search budget. Discovery also survives the loss of the ground-truth oracle, since a proxy built from the engine's own per-move win/draw/loss labels retains most true errors at usable precision. The audit is finally actionable: finetuning Winter's evaluation network on AS-LE's own discoveries cuts its blunder rate on held-out discoveries from $100\%$ to $43.7\%$ at no measurable cost in playing strength, and AS-LE then finds $16$--$26\%$ fewer positions against the repaired engine: measurably harder to attack, though far from error-free. These results give a practical template for query-efficient auditing and repair of heuristic search systems.

\begin{acks}
This material is based upon work supported by the National Science Foundation under grant no.~2229876 and is supported in part by funds provided by the National Science Foundation (NSF), by the Department of Homeland Security, and by IBM. Any opinions, findings, and conclusions or recommendations expressed in this material are those of the author(s) and do not necessarily reflect the views of the NSF or its federal agency and industry partners.
\end{acks}

\bibliographystyle{ACM-Reference-Format}
\bibliography{references}


\begin{thebibliography}{58}


\ifx \showCODEN    \undefined \def \showCODEN     #1{\unskip}     \fi
\ifx \showISBNx    \undefined \def \showISBNx     #1{\unskip}     \fi
\ifx \showISBNxiii \undefined \def \showISBNxiii  #1{\unskip}     \fi
\ifx \showISSN     \undefined \def \showISSN      #1{\unskip}     \fi
\ifx \showLCCN     \undefined \def \showLCCN      #1{\unskip}     \fi
\ifx \shownote     \undefined \def \shownote      #1{#1}          \fi
\ifx \showarticletitle \undefined \def \showarticletitle #1{#1}   \fi
\ifx \showURL      \undefined \def \showURL       {\relax}        \fi
\providecommand\bibfield[2]{#2}
\providecommand\bibinfo[2]{#2}
\providecommand\natexlab[1]{#1}
\providecommand\showeprint[2][]{arXiv:#2}

\bibitem[Andersen et~al\mbox{.}(2006)]%
        {andersen2006local}
\bibfield{author}{\bibinfo{person}{Reid Andersen}, \bibinfo{person}{Fan Chung},
  {and} \bibinfo{person}{Kevin~J. Lang}.} \bibinfo{year}{2006}\natexlab{}.
\newblock \showarticletitle{Local Graph Partitioning using {PageRank} Vectors}.
  In \bibinfo{booktitle}{\emph{47th Annual IEEE Symposium on Foundations of
  Computer Science (FOCS 2006)}}. \bibinfo{publisher}{IEEE}.
\newblock
\href{https://doi.org/10.1109/FOCS.2006.44}{doi:\nolinkurl{10.1109/FOCS.2006.44}}


\bibitem[Bengio et~al\mbox{.}(2021)]%
        {bengio2021flow}
\bibfield{author}{\bibinfo{person}{Emmanuel Bengio}, \bibinfo{person}{Moksh
  Jain}, \bibinfo{person}{Maksym Korablyov}, \bibinfo{person}{Doina Precup},
  {and} \bibinfo{person}{Yoshua Bengio}.} \bibinfo{year}{2021}\natexlab{}.
\newblock \showarticletitle{Flow network based generative models for
  non-iterative diverse candidate generation}. In
  \bibinfo{booktitle}{\emph{Advances in Neural Information Processing
  Systems}}, Vol.~\bibinfo{volume}{34}.
\newblock


\bibitem[Brummayer and Biere(2009)]%
        {brummayer2009fuzzing}
\bibfield{author}{\bibinfo{person}{Robert Brummayer} {and}
  \bibinfo{person}{Armin Biere}.} \bibinfo{year}{2009}\natexlab{}.
\newblock \showarticletitle{Fuzzing and delta-debugging {SMT} solvers}. In
  \bibinfo{booktitle}{\emph{Proceedings of the 7th International Workshop on
  Satisfiability Modulo Theories (SMT)}}. \bibinfo{publisher}{ACM}.
\newblock
\href{https://doi.org/10.1145/1670412.1670413}{doi:\nolinkurl{10.1145/1670412.1670413}}


\bibitem[Buro(1995)]%
        {buroprobcut1995}
\bibfield{author}{\bibinfo{person}{Michael Buro}.}
  \bibinfo{year}{1995}\natexlab{}.
\newblock \showarticletitle{ProbCut: An Effective Selective Extension of the
  $\alpha$-$\beta$ Algorithm}.
\newblock \bibinfo{journal}{\emph{ICGA Journal}} \bibinfo{volume}{18},
  \bibinfo{number}{2} (\bibinfo{year}{1995}).
\newblock
\href{https://doi.org/10.3233/ICG-1995-18202}{doi:\nolinkurl{10.3233/ICG-1995-18202}}


\bibitem[{Chessdom}(2026)]%
        {tcec_s29}
\bibfield{author}{\bibinfo{person}{{Chessdom}}.}
  \bibinfo{year}{2026}\natexlab{}.
\newblock \bibinfo{title}{Stockfish claims its 19th {TCEC} title, defeating
  Reckless in the Superfinal}.
\newblock
  \bibinfo{howpublished}{\url{https://www.chessdom.com/stockfish-claims-its-19th-tcec-title-defeating-reckless-in-the-superfinal/}}.
\newblock
\newblock
\shownote{Top Chess Engine Championship Season 29 Superfinal, final score
  59--41. [Online; accessed 2026-07-21]}.


\bibitem[Coulom(2007)]%
        {coulom2006efficient}
\bibfield{author}{\bibinfo{person}{R{\'e}mi Coulom}.}
  \bibinfo{year}{2007}\natexlab{}.
\newblock \showarticletitle{Efficient selectivity and backup operators in
  Monte-Carlo tree search}. In \bibinfo{booktitle}{\emph{Computers and Games}}
  \emph{(\bibinfo{series}{Lecture Notes in Computer Science})}. Springer,
  \bibinfo{pages}{72--83}.
\newblock
\href{https://doi.org/10.1007/978-3-540-75538-8_7}{doi:\nolinkurl{10.1007/978-3-540-75538-8_7}}


\bibitem[Feo and Resende(1995)]%
        {feo1995greedy}
\bibfield{author}{\bibinfo{person}{Thomas~A Feo} {and}
  \bibinfo{person}{Mauricio~GC Resende}.} \bibinfo{year}{1995}\natexlab{}.
\newblock \showarticletitle{Greedy randomized adaptive search procedures}.
\newblock \bibinfo{journal}{\emph{Journal of Global Optimization}}
  \bibinfo{volume}{6}, \bibinfo{number}{2} (\bibinfo{year}{1995}).
\newblock
\href{https://doi.org/10.1007/BF01096763}{doi:\nolinkurl{10.1007/BF01096763}}


\bibitem[Forrester and Miller(2000)]%
        {forrester2000}
\bibfield{author}{\bibinfo{person}{Justin Forrester} {and}
  \bibinfo{person}{Barton Miller}.} \bibinfo{year}{2000}\natexlab{}.
\newblock \showarticletitle{An Empirical Study of the Robustness of Windows
  {NT} Applications Using Random Testing}. In \bibinfo{booktitle}{\emph{4th
  USENIX Windows Systems Symposium}}. \bibinfo{publisher}{USENIX Association},
  \bibinfo{address}{Seattle, WA}.
\newblock
\urldef\tempurl%
\url{https://www.usenix.org/conference/4th-usenix-windows-systems-symposium/empirical-study-robustness-windows-nt-applications}
\showURL{%
\tempurl}


\bibitem[Garnett et~al\mbox{.}(2012)]%
        {garnett2012bayesian}
\bibfield{author}{\bibinfo{person}{Roman Garnett}, \bibinfo{person}{Yamuna
  Krishnamurthy}, \bibinfo{person}{Xuehan Xiong}, \bibinfo{person}{Jeff
  Schneider}, {and} \bibinfo{person}{Richard Mann}.}
  \bibinfo{year}{2012}\natexlab{}.
\newblock \showarticletitle{Bayesian Optimal Active Search and Surveying}. In
  \bibinfo{booktitle}{\emph{Proceedings of the 29th International Conference on
  Machine Learning (ICML)}}.
\newblock


\bibitem[Gleave et~al\mbox{.}(2020)]%
        {gleave2020adversarial}
\bibfield{author}{\bibinfo{person}{Adam Gleave}, \bibinfo{person}{Michael
  Dennis}, \bibinfo{person}{Cody Wild}, \bibinfo{person}{Neel Kant},
  \bibinfo{person}{Sergey Levine}, {and} \bibinfo{person}{Stuart Russell}.}
  \bibinfo{year}{2020}\natexlab{}.
\newblock \showarticletitle{Adversarial Policies: Attacking Deep Reinforcement
  Learning}. In \bibinfo{booktitle}{\emph{International Conference on Learning
  Representations}}. \bibinfo{publisher}{OpenReview.net},
  \bibinfo{address}{Online}.
\newblock


\bibitem[Glover(1986)]%
        {glover1986future}
\bibfield{author}{\bibinfo{person}{Fred Glover}.}
  \bibinfo{year}{1986}\natexlab{}.
\newblock \showarticletitle{Future paths for integer programming and links to
  artificial intelligence}.
\newblock \bibinfo{journal}{\emph{Computers \& Operations Research}}
  \bibinfo{volume}{13}, \bibinfo{number}{5} (\bibinfo{year}{1986}).
\newblock
\href{https://doi.org/10.1016/0305-0548(86)90048-1}{doi:\nolinkurl{10.1016/0305-0548(86)90048-1}}


\bibitem[Godefroid et~al\mbox{.}(2008)]%
        {godefroid2008automated}
\bibfield{author}{\bibinfo{person}{Patrice Godefroid},
  \bibinfo{person}{Michael~Y Levin}, {and} \bibinfo{person}{David~A Molnar}.}
  \bibinfo{year}{2008}\natexlab{}.
\newblock \showarticletitle{Automated Whitebox Fuzz Testing}. In
  \bibinfo{booktitle}{\emph{Network and Distributed System Security Symposium
  (NDSS)}}.
\newblock


\bibitem[Haque et~al\mbox{.}(2022)]%
        {haque2021road}
\bibfield{author}{\bibinfo{person}{Rejwana Haque}, \bibinfo{person}{Ting~Han
  Wei}, {and} \bibinfo{person}{Martin M{\"u}ller}.}
  \bibinfo{year}{2022}\natexlab{}.
\newblock \showarticletitle{On the Road to Perfection? {Evaluating Leela Chess
  Zero} Against Endgame Tablebases}. In \bibinfo{booktitle}{\emph{Advances in
  Computer Games}} \emph{(\bibinfo{series}{Lecture Notes in Computer
  Science})}. \bibinfo{pages}{142--152}.
\newblock
\href{https://doi.org/10.1007/978-3-031-11488-5_13}{doi:\nolinkurl{10.1007/978-3-031-11488-5_13}}


\bibitem[Harris et~al\mbox{.}(2020)]%
        {numpy}
\bibfield{author}{\bibinfo{person}{Charles~R. Harris},
  \bibinfo{person}{K.~Jarrod Millman}, \bibinfo{person}{St{\'{e}}fan~J. van~der
  Walt}, \bibinfo{person}{Ralf Gommers}, \bibinfo{person}{Pauli Virtanen},
  {et~al\mbox{.}}} \bibinfo{year}{2020}\natexlab{}.
\newblock \showarticletitle{Array programming with NumPy}.
\newblock \bibinfo{journal}{\emph{Nature}} (\bibinfo{year}{2020}).
\newblock
\href{https://doi.org/10.1038/s41586-020-2649-2}{doi:\nolinkurl{10.1038/s41586-020-2649-2}}


\bibitem[Hastings(1970)]%
        {hastings1970monte}
\bibfield{author}{\bibinfo{person}{W.~K. Hastings}.}
  \bibinfo{year}{1970}\natexlab{}.
\newblock \showarticletitle{Monte Carlo sampling methods using Markov chains
  and their applications}.
\newblock \bibinfo{journal}{\emph{Biometrika}} \bibinfo{volume}{57},
  \bibinfo{number}{1} (\bibinfo{date}{April} \bibinfo{year}{1970}).
\newblock
\href{https://doi.org/10.1093/biomet/57.1.97}{doi:\nolinkurl{10.1093/biomet/57.1.97}}


\bibitem[Haworth et~al\mbox{.}(2011)]%
        {HaworthZugwang2011}
\bibfield{author}{\bibinfo{person}{G.McC. Haworth}, \bibinfo{person}{H.M.J.F.
  van~der Heijden}, {and} \bibinfo{person}{E. Bleicher}.}
  \bibinfo{year}{2011}\natexlab{}.
\newblock \showarticletitle{Zugzwangs in Chess Studies}.
\newblock \bibinfo{journal}{\emph{ICGA Journal}} \bibinfo{volume}{34},
  \bibinfo{number}{2} (\bibinfo{year}{2011}).
\newblock
\href{https://doi.org/10.3233/ICG-2011-34205}{doi:\nolinkurl{10.3233/ICG-2011-34205}}


\bibitem[He et~al\mbox{.}(2016)]%
        {he2016deep}
\bibfield{author}{\bibinfo{person}{Kaiming He}, \bibinfo{person}{Xiangyu
  Zhang}, \bibinfo{person}{Shaoqing Ren}, {and} \bibinfo{person}{Jian Sun}.}
  \bibinfo{year}{2016}\natexlab{}.
\newblock \showarticletitle{Deep residual learning for image recognition}. In
  \bibinfo{booktitle}{\emph{Proceedings of the IEEE Conference on Computer
  Vision and Pattern Recognition}}.
\newblock
\href{https://doi.org/10.1109/CVPR.2016.90}{doi:\nolinkurl{10.1109/CVPR.2016.90}}


\bibitem[Holland(1992)]%
        {holland1992adaptation}
\bibfield{author}{\bibinfo{person}{John~H Holland}.}
  \bibinfo{year}{1992}\natexlab{}.
\newblock \bibinfo{booktitle}{\emph{Adaptation in Natural and Artificial
  Systems: An Introductory Analysis with Applications to Biology, Control, and
  Artificial Intelligence}}.
\newblock \bibinfo{publisher}{{MIT} Press}.
\newblock
\href{https://doi.org/10.7551/mitpress/1090.001.0001}{doi:\nolinkurl{10.7551/mitpress/1090.001.0001}}


\bibitem[Jiang et~al\mbox{.}(2017)]%
        {jiang2017efficient}
\bibfield{author}{\bibinfo{person}{Shali Jiang}, \bibinfo{person}{Gustavo
  Malkomes}, \bibinfo{person}{Geoff Converse}, \bibinfo{person}{Alyssa
  Shofner}, \bibinfo{person}{Benjamin Moseley}, {and} \bibinfo{person}{Roman
  Garnett}.} \bibinfo{year}{2017}\natexlab{}.
\newblock \showarticletitle{Efficient Nonmyopic Active Search}. In
  \bibinfo{booktitle}{\emph{Proceedings of the 34th International Conference on
  Machine Learning (ICML)}}.
\newblock


\bibitem[Karki(2024)]%
        {karki2024evaluating}
\bibfield{author}{\bibinfo{person}{Bigyan Karki}.}
  \bibinfo{year}{2024}\natexlab{}.
\newblock \emph{\bibinfo{title}{Evaluating AlphaZero in a Strongly Solved
  Game}}.
\newblock \bibinfo{thesistype}{Master's\ thesis}. \bibinfo{school}{University
  of Alberta}.
\newblock


\bibitem[Kervinck(2016)]%
        {Floyd}
\bibfield{author}{\bibinfo{person}{Marcel~van Kervinck}.}
  \bibinfo{year}{2016}\natexlab{}.
\newblock \bibinfo{title}{Floyd}.
\newblock
\urldef\tempurl%
\url{https://github.com/kervinck/floyd}
\showURL{%
\tempurl}
\newblock
\shownote{[Online; accessed 2024-11-13]}.


\bibitem[Kirkpatrick et~al\mbox{.}(1983)]%
        {kirkpatrick1983optimization}
\bibfield{author}{\bibinfo{person}{Scott Kirkpatrick},
  \bibinfo{person}{C~Daniel Gelatt}, {and} \bibinfo{person}{Mario~P Vecchi}.}
  \bibinfo{year}{1983}\natexlab{}.
\newblock \showarticletitle{Optimization by simulated annealing}.
\newblock \bibinfo{journal}{\emph{Science}} \bibinfo{volume}{220},
  \bibinfo{number}{4598} (\bibinfo{year}{1983}).
\newblock
\href{https://doi.org/10.1126/science.220.4598.671}{doi:\nolinkurl{10.1126/science.220.4598.671}}


\bibitem[Knuth and Moore(1975)]%
        {knuth1975analysis}
\bibfield{author}{\bibinfo{person}{Donald~E Knuth} {and}
  \bibinfo{person}{Ronald~W Moore}.} \bibinfo{year}{1975}\natexlab{}.
\newblock \showarticletitle{An analysis of alpha-beta pruning}.
\newblock \bibinfo{journal}{\emph{Artificial Intelligence}}
  \bibinfo{volume}{6}, \bibinfo{number}{4} (\bibinfo{year}{1975}).
\newblock
\href{https://doi.org/10.1016/0004-3702(75)90019-3}{doi:\nolinkurl{10.1016/0004-3702(75)90019-3}}


\bibitem[Lahlou et~al\mbox{.}(2023)]%
        {torchgfn}
\bibfield{author}{\bibinfo{person}{Salem Lahlou}, \bibinfo{person}{Joseph~D
  Viviano}, \bibinfo{person}{Victor Schmidt}, {and} \bibinfo{person}{Yoshua
  Bengio}.} \bibinfo{year}{2023}\natexlab{}.
\newblock \showarticletitle{torchgfn: A {PyTorch} {GFlowNet} library}.
\newblock \bibinfo{journal}{\emph{arXiv preprint arXiv:2305.14594}}
  (\bibinfo{year}{2023}).
\newblock
\href{https://doi.org/10.48550/arXiv.2305.14594}{doi:\nolinkurl{10.48550/arXiv.2305.14594}}


\bibitem[Lan et~al\mbox{.}(2022)]%
        {lan2022alphazero}
\bibfield{author}{\bibinfo{person}{Li-Cheng Lan}, \bibinfo{person}{Huan Zhang},
  \bibinfo{person}{Ti-Rong Wu}, \bibinfo{person}{Meng-Yu Tsai},
  \bibinfo{person}{I-Chen Wu}, {and} \bibinfo{person}{Cho-Jui Hsieh}.}
  \bibinfo{year}{2022}\natexlab{}.
\newblock \showarticletitle{Are {AlphaZero}-like Agents Robust to Adversarial
  Perturbations?}
\newblock \bibinfo{journal}{\emph{Advances in Neural Information Processing
  Systems}}  \bibinfo{volume}{35} (\bibinfo{year}{2022}).
\newblock
\href{https://doi.org/10.52202/068431-0816}{doi:\nolinkurl{10.52202/068431-0816}}


\bibitem[Letouzey(2019)]%
        {scan}
\bibfield{author}{\bibinfo{person}{Fabien Letouzey}.}
  \bibinfo{year}{2019}\natexlab{}.
\newblock \bibinfo{title}{Scan}.
\newblock
\urldef\tempurl%
\url{https://github.com/rhalbersma/scan}
\showURL{%
\tempurl}
\newblock
\shownote{Open-source International Draughts engine, version 3.1}.


\bibitem[Louren{\c{c}}o et~al\mbox{.}(2003)]%
        {lourenco2003iterated}
\bibfield{author}{\bibinfo{person}{Helena~R Louren{\c{c}}o},
  \bibinfo{person}{Olivier~C Martin}, {and} \bibinfo{person}{Thomas
  St{\"u}tzle}.} \bibinfo{year}{2003}\natexlab{}.
\newblock \showarticletitle{Iterated local search}.
\newblock In \bibinfo{booktitle}{\emph{Handbook of Metaheuristics}}.
  \bibinfo{publisher}{Springer}.
\newblock
\href{https://doi.org/10.1007/0-306-48056-5_11}{doi:\nolinkurl{10.1007/0-306-48056-5_11}}


\bibitem[Madan et~al\mbox{.}(2023)]%
        {madan2023learning}
\bibfield{author}{\bibinfo{person}{Kanika Madan}, \bibinfo{person}{Jarrid
  Rector-Brooks}, \bibinfo{person}{Maksym Korablyov}, \bibinfo{person}{Emmanuel
  Bengio}, \bibinfo{person}{Moksh Jain}, \bibinfo{person}{Andrei~Cristian
  Nica}, \bibinfo{person}{Tom Bosc}, \bibinfo{person}{Yoshua Bengio}, {and}
  \bibinfo{person}{Nikolay Malkin}.} \bibinfo{year}{2023}\natexlab{}.
\newblock \showarticletitle{Learning {GFlowNets} from partial episodes for
  improved convergence and stability}. In
  \bibinfo{booktitle}{\emph{International Conference on Machine Learning}}.
  \bibinfo{publisher}{PMLR}.
\newblock


\bibitem[Madry et~al\mbox{.}(2018)]%
        {madry2018towards}
\bibfield{author}{\bibinfo{person}{Aleksander Madry},
  \bibinfo{person}{Aleksandar Makelov}, \bibinfo{person}{Ludwig Schmidt},
  \bibinfo{person}{Dimitris Tsipras}, {and} \bibinfo{person}{Adrian Vladu}.}
  \bibinfo{year}{2018}\natexlab{}.
\newblock \showarticletitle{Towards Deep Learning Models Resistant to
  Adversarial Attacks}. In \bibinfo{booktitle}{\emph{International Conference
  on Learning Representations}}.
\newblock


\bibitem[Malkin et~al\mbox{.}(2022)]%
        {malkin2022trajectory}
\bibfield{author}{\bibinfo{person}{Nikolay Malkin}, \bibinfo{person}{Moksh
  Jain}, \bibinfo{person}{Emmanuel Bengio}, \bibinfo{person}{Chen Sun}, {and}
  \bibinfo{person}{Yoshua Bengio}.} \bibinfo{year}{2022}\natexlab{}.
\newblock \showarticletitle{Trajectory balance: Improved credit assignment in
  {GFlowNets}}. In \bibinfo{booktitle}{\emph{Advances in Neural Information
  Processing Systems}}, Vol.~\bibinfo{volume}{35}.
\newblock
\href{https://doi.org/10.52202/068431-0431}{doi:\nolinkurl{10.52202/068431-0431}}


\bibitem[Metropolis et~al\mbox{.}(1953)]%
        {metropolis1953equation}
\bibfield{author}{\bibinfo{person}{Nicholas Metropolis},
  \bibinfo{person}{Arianna~W Rosenbluth}, \bibinfo{person}{Marshall~N
  Rosenbluth}, \bibinfo{person}{Augusta~H Teller}, {and}
  \bibinfo{person}{Edward Teller}.} \bibinfo{year}{1953}\natexlab{}.
\newblock \showarticletitle{Equation of state calculations by fast computing
  machines}.
\newblock \bibinfo{journal}{\emph{The Journal of Chemical Physics}}
  \bibinfo{volume}{21}, \bibinfo{number}{6} (\bibinfo{year}{1953}).
\newblock
\href{https://doi.org/10.1063/1.1699114}{doi:\nolinkurl{10.1063/1.1699114}}


\bibitem[Miller et~al\mbox{.}(1990)]%
        {miller1990empirical}
\bibfield{author}{\bibinfo{person}{Barton~P Miller}, \bibinfo{person}{Lars
  Fredriksen}, {and} \bibinfo{person}{Bryan So}.}
  \bibinfo{year}{1990}\natexlab{}.
\newblock \showarticletitle{An empirical study of the reliability of UNIX
  utilities}.
\newblock \bibinfo{journal}{\emph{Commun. ACM}} \bibinfo{volume}{33},
  \bibinfo{number}{12} (\bibinfo{year}{1990}).
\newblock
\href{https://doi.org/10.1145/96267.96279}{doi:\nolinkurl{10.1145/96267.96279}}


\bibitem[Nasu(2018)]%
        {nasu2018efficiently}
\bibfield{author}{\bibinfo{person}{Yu Nasu}.} \bibinfo{year}{2018}\natexlab{}.
\newblock \showarticletitle{Efficiently updatable neural-network-based
  evaluation functions for computer shogi}.
\newblock \bibinfo{journal}{\emph{The 28th World Computer Shogi Championship
  Appeal Document}}  \bibinfo{volume}{185} (\bibinfo{year}{2018}).
\newblock


\bibitem[Paszke et~al\mbox{.}(2019)]%
        {pytorch}
\bibfield{author}{\bibinfo{person}{Adam Paszke}, \bibinfo{person}{Sam Gross},
  \bibinfo{person}{Francisco Massa}, \bibinfo{person}{Adam Lerer},
  \bibinfo{person}{James Bradbury}, \bibinfo{person}{Gregory Chanan},
  \bibinfo{person}{Trevor Killeen}, \bibinfo{person}{Zeming Lin},
  \bibinfo{person}{Natalia Gimelshein}, \bibinfo{person}{Luca Antiga},
  {et~al\mbox{.}}} \bibinfo{year}{2019}\natexlab{}.
\newblock \showarticletitle{{PyTorch}: An imperative style, high-performance
  deep learning library}. In \bibinfo{booktitle}{\emph{Advances in Neural
  Information Processing Systems}}, Vol.~\bibinfo{volume}{32}.
\newblock


\bibitem[Pettersson(2024)]%
        {pettersson2024transforming}
\bibfield{author}{\bibinfo{person}{William Pettersson}.}
  \bibinfo{year}{2024}\natexlab{}.
\newblock \emph{\bibinfo{title}{Transforming Chess: Investigating Decoder-Only
  Architecture for Generating Realistic Game-Like Positions}}.
\newblock \bibinfo{thesistype}{Master's\ thesis}. \bibinfo{school}{Ume\r{a}
  University}.
\newblock


\bibitem[Raffin et~al\mbox{.}(2021)]%
        {stable-baselines3}
\bibfield{author}{\bibinfo{person}{Antonin Raffin}, \bibinfo{person}{Ashley
  Hill}, \bibinfo{person}{Adam Gleave}, \bibinfo{person}{Anssi Kanervisto},
  \bibinfo{person}{Maximilian Ernestus}, {and} \bibinfo{person}{Noah Dormann}.}
  \bibinfo{year}{2021}\natexlab{}.
\newblock \showarticletitle{Stable-Baselines3: Reliable Reinforcement Learning
  Implementations}.
\newblock \bibinfo{journal}{\emph{Journal of Machine Learning Research}}
  \bibinfo{volume}{22}, \bibinfo{number}{268} (\bibinfo{year}{2021}).
\newblock
\urldef\tempurl%
\url{http://jmlr.org/papers/v22/20-1364.html}
\showURL{%
\tempurl}


\bibitem[Romstad et~al\mbox{.}(2024)]%
        {stockfish}
\bibfield{author}{\bibinfo{person}{Tord Romstad}, \bibinfo{person}{Marco
  Costalba}, \bibinfo{person}{Joona Kiiski}, \bibinfo{person}{Gary Linscott},
  \bibinfo{person}{Yu Nasu}, \bibinfo{person}{Motohiro Isozaki}, {and}
  \bibinfo{person}{Hisayori Noda}.} \bibinfo{year}{2024}\natexlab{}.
\newblock \bibinfo{title}{Stockfish}.
\newblock
\urldef\tempurl%
\url{https://stockfishchess.org/}
\showURL{%
\tempurl}
\newblock
\shownote{https://github.com/official-stockfish/Stockfish}.


\bibitem[Rosenthal(2024)]%
        {Winter}
\bibfield{author}{\bibinfo{person}{Jonathan Rosenthal}.}
  \bibinfo{year}{2024}\natexlab{}.
\newblock \bibinfo{title}{Winter}.
\newblock
\urldef\tempurl%
\url{https://github.com/rosenthj/Winter}
\showURL{%
\tempurl}
\newblock
\shownote{[Online; accessed 2024-11-13]}.


\bibitem[Russell and Norvig(2010)]%
        {russell2010artificial}
\bibfield{author}{\bibinfo{person}{Stuart~J Russell} {and}
  \bibinfo{person}{Peter Norvig}.} \bibinfo{year}{2010}\natexlab{}.
\newblock \bibinfo{booktitle}{\emph{Artificial Intelligence: A Modern Approach}
  (\bibinfo{edition}{3rd} ed.)}.
\newblock \bibinfo{publisher}{Prentice Hall}.
\newblock


\bibitem[Sadmine et~al\mbox{.}(2024)]%
        {sadmine2023stockfish}
\bibfield{author}{\bibinfo{person}{Quazi~Asif Sadmine}, \bibinfo{person}{Asmaul
  Husna}, {and} \bibinfo{person}{Martin M{\"u}ller}.}
  \bibinfo{year}{2024}\natexlab{}.
\newblock \showarticletitle{Stockfish or Leela Chess Zero? A Comparison Against
  Endgame Tablebases}.
\newblock In \bibinfo{booktitle}{\emph{Advances in Computer Games}}.
  \bibinfo{publisher}{Springer}, \bibinfo{pages}{26--35}.
\newblock
\href{https://doi.org/10.1007/978-3-031-54968-7_3}{doi:\nolinkurl{10.1007/978-3-031-54968-7_3}}


\bibitem[Schulman et~al\mbox{.}(2017)]%
        {schulman2017proximal}
\bibfield{author}{\bibinfo{person}{John Schulman}, \bibinfo{person}{Filip
  Wolski}, \bibinfo{person}{Prafulla Dhariwal}, \bibinfo{person}{Alec Radford},
  {and} \bibinfo{person}{Oleg Klimov}.} \bibinfo{year}{2017}\natexlab{}.
\newblock \showarticletitle{Proximal policy optimization algorithms}.
\newblock \bibinfo{journal}{\emph{arXiv preprint arXiv:1707.06347}}
  (\bibinfo{year}{2017}).
\newblock
\href{https://doi.org/10.48550/arXiv.1707.06347}{doi:\nolinkurl{10.48550/arXiv.1707.06347}}


\bibitem[Shannon(1950)]%
        {ShannonProgramming1950}
\bibfield{author}{\bibinfo{person}{Claude~E. Shannon}.}
  \bibinfo{year}{1950}\natexlab{}.
\newblock \showarticletitle{XXII. Programming a computer for playing chess}.
\newblock \bibinfo{journal}{\emph{The London, Edinburgh, and Dublin
  Philosophical Magazine and Journal of Science}} \bibinfo{volume}{41},
  \bibinfo{number}{314} (\bibinfo{year}{1950}).
\newblock
\href{https://doi.org/10.1080/14786445008521796}{doi:\nolinkurl{10.1080/14786445008521796}}


\bibitem[Shen et~al\mbox{.}(2023)]%
        {shen2023towards}
\bibfield{author}{\bibinfo{person}{Max~W Shen}, \bibinfo{person}{Emmanuel
  Bengio}, \bibinfo{person}{Ehsan Hajiramezanali}, \bibinfo{person}{Andreas
  Loukas}, \bibinfo{person}{Kyunghyun Cho}, {and} \bibinfo{person}{Tommaso
  Biancalani}.} \bibinfo{year}{2023}\natexlab{}.
\newblock \showarticletitle{Towards understanding and improving {GFlowNet}
  training}. In \bibinfo{booktitle}{\emph{International Conference on Machine
  Learning}}. PMLR.
\newblock


\bibitem[Silver et~al\mbox{.}(2018)]%
        {alphazero}
\bibfield{author}{\bibinfo{person}{David Silver}, \bibinfo{person}{Thomas
  Hubert}, \bibinfo{person}{Julian Schrittwieser}, \bibinfo{person}{Ioannis
  Antonoglou}, \bibinfo{person}{Matthew Lai}, \bibinfo{person}{Arthur Guez},
  \bibinfo{person}{Marc Lanctot}, \bibinfo{person}{Laurent Sifre},
  \bibinfo{person}{Dharshan Kumaran}, \bibinfo{person}{Thore Graepel},
  {et~al\mbox{.}}} \bibinfo{year}{2018}\natexlab{}.
\newblock \showarticletitle{A general reinforcement learning algorithm that
  masters chess, shogi, and Go through self-play}.
\newblock \bibinfo{journal}{\emph{Science}} \bibinfo{volume}{362},
  \bibinfo{number}{6419} (\bibinfo{year}{2018}).
\newblock
\href{https://doi.org/10.1126/science.aar6404}{doi:\nolinkurl{10.1126/science.aar6404}}


\bibitem[Spielman and Teng(2013)]%
        {spielman2013local}
\bibfield{author}{\bibinfo{person}{Daniel~A. Spielman} {and}
  \bibinfo{person}{Shang-Hua Teng}.} \bibinfo{year}{2013}\natexlab{}.
\newblock \showarticletitle{A Local Clustering Algorithm for Massive Graphs and
  its Application to Nearly-Linear Time Graph Partitioning}.
\newblock \bibinfo{journal}{\emph{SIAM J. Comput.}} \bibinfo{volume}{42},
  \bibinfo{number}{1} (\bibinfo{year}{2013}).
\newblock
\href{https://doi.org/10.1137/080744888}{doi:\nolinkurl{10.1137/080744888}}


\bibitem[Steingrimsson(2021)]%
        {SteingrimssonFortresses2021}
\bibfield{author}{\bibinfo{person}{Hedinn Steingrimsson}.}
  \bibinfo{year}{2021}\natexlab{}.
\newblock \showarticletitle{Chess fortresses, a causal test for state of the
  art Symbolic [Neuro] architectures}. In \bibinfo{booktitle}{\emph{2021 IEEE
  Conference on Games (CoG)}}.
\newblock
\href{https://doi.org/10.1109/CoG52621.2021.9619010}{doi:\nolinkurl{10.1109/CoG52621.2021.9619010}}


\bibitem[Steinmetz et~al\mbox{.}(2022)]%
        {steinmetz2022debugging}
\bibfield{author}{\bibinfo{person}{Marcel Steinmetz}, \bibinfo{person}{Daniel
  Fi{\v{s}}er}, \bibinfo{person}{Hasan~Ferit Eniser}, \bibinfo{person}{Patrick
  Ferber}, \bibinfo{person}{Timo~P. Gros}, \bibinfo{person}{Philippe Heim},
  \bibinfo{person}{Daniel H{\"o}ller}, \bibinfo{person}{Xandra Schuler},
  \bibinfo{person}{Valentin W{\"u}stholz}, \bibinfo{person}{Maria Christakis},
  {and} \bibinfo{person}{J{\"o}rg Hoffmann}.} \bibinfo{year}{2022}\natexlab{}.
\newblock \showarticletitle{Debugging a policy: Automatic action-policy testing
  in {AI} planning}. In \bibinfo{booktitle}{\emph{Proceedings of the
  International Conference on Automated Planning and Scheduling (ICAPS)}},
  Vol.~\bibinfo{volume}{32}.
\newblock
\href{https://doi.org/10.1609/icaps.v32i1.19820}{doi:\nolinkurl{10.1609/icaps.v32i1.19820}}


\bibitem[Str{\"o}hlein(1970)]%
        {strohlein1970untersuchungen}
\bibfield{author}{\bibinfo{person}{Thomas Str{\"o}hlein}.}
  \bibinfo{year}{1970}\natexlab{}.
\newblock \emph{\bibinfo{title}{Untersuchungen {\"u}ber kombinatorische
  Spiele}}.
\newblock \bibinfo{thesistype}{Ph.\,D. Dissertation}.
  \bibinfo{school}{Technische Hochschule M{\"u}nchen}.
\newblock


\bibitem[Sutton and Barto(2018)]%
        {sutton2018reinforcement}
\bibfield{author}{\bibinfo{person}{Richard~S Sutton} {and}
  \bibinfo{person}{Andrew~G Barto}.} \bibinfo{year}{2018}\natexlab{}.
\newblock \bibinfo{booktitle}{\emph{Reinforcement learning: An introduction}}.
\newblock \bibinfo{publisher}{MIT press}.
\newblock


\bibitem[{The LCZero Authors}(2024)]%
        {lc0}
\bibfield{author}{\bibinfo{person}{{The LCZero Authors}}.}
  \bibinfo{year}{2024}\natexlab{}.
\newblock \bibinfo{title}{Lc0: Leela Chess Zero}.
\newblock
\urldef\tempurl%
\url{https://lczero.org/}
\showURL{%
\tempurl}
\newblock
\shownote{https://github.com/LeelaChessZero/lc0}.


\bibitem[{The Monty Authors}(2026)]%
        {monty}
\bibfield{author}{\bibinfo{person}{{The Monty Authors}}.}
  \bibinfo{year}{2026}\natexlab{}.
\newblock \bibinfo{title}{Monty}.
\newblock
\urldef\tempurl%
\url{https://github.com/official-monty/Monty}
\showURL{%
\tempurl}
\newblock
\shownote{Open-source MCTS chess engine, version dev-20260713-0950aff1}.


\bibitem[{The Pikafish Authors}(2026)]%
        {pikafish}
\bibfield{author}{\bibinfo{person}{{The Pikafish Authors}}.}
  \bibinfo{year}{2026}\natexlab{}.
\newblock \bibinfo{title}{Pikafish}.
\newblock
\urldef\tempurl%
\url{https://github.com/official-pikafish/Pikafish}
\showURL{%
\tempurl}
\newblock
\shownote{Open-source Xiangqi engine derived from Stockfish, version
  dev-20260716-7c09ec25}.


\bibitem[{The Stockfish Team}(2026)]%
        {stockfish18}
\bibfield{author}{\bibinfo{person}{{The Stockfish Team}}.}
  \bibinfo{year}{2026}\natexlab{}.
\newblock \bibinfo{title}{Stockfish 18}.
\newblock
  \bibinfo{howpublished}{\url{https://stockfishchess.org/blog/2026/stockfish-18/}}.
\newblock
\newblock
\shownote{Accessed: 2026-07-25}.


\bibitem[Thompson(1990)]%
        {thompson1990adaptive}
\bibfield{author}{\bibinfo{person}{Steven~K. Thompson}.}
  \bibinfo{year}{1990}\natexlab{}.
\newblock \showarticletitle{Adaptive Cluster Sampling}.
\newblock \bibinfo{journal}{\emph{J. Amer. Statist. Assoc.}}
  \bibinfo{volume}{85}, \bibinfo{number}{412} (\bibinfo{year}{1990}),
  \bibinfo{pages}{1050--1059}.
\newblock
\href{https://doi.org/10.1080/01621459.1990.10474975}{doi:\nolinkurl{10.1080/01621459.1990.10474975}}


\bibitem[to~Wikimedia~projects(2005)]%
        {Endgamet31:online}
\bibfield{author}{\bibinfo{person}{Contributors to Wikimedia~projects}.}
  \bibinfo{year}{2005}\natexlab{}.
\newblock \bibinfo{title}{Endgame tablebase - Wikipedia}.
\newblock
\urldef\tempurl%
\url{https://en.wikipedia.org/wiki/Endgame_tablebase}
\showURL{%
\tempurl}
\newblock
\shownote{[Online; accessed 2024-12-27]}.


\bibitem[Wales and Doye(1997)]%
        {wales1997global}
\bibfield{author}{\bibinfo{person}{David~J Wales} {and}
  \bibinfo{person}{Jonathan~PK Doye}.} \bibinfo{year}{1997}\natexlab{}.
\newblock \showarticletitle{Global optimization by basin-hopping and the lowest
  energy structures of Lennard-Jones clusters containing up to 110 atoms}.
\newblock \bibinfo{journal}{\emph{The Journal of Physical Chemistry A}}
  \bibinfo{volume}{101}, \bibinfo{number}{28} (\bibinfo{year}{1997}).
\newblock
\href{https://doi.org/10.1021/jp970984n}{doi:\nolinkurl{10.1021/jp970984n}}


\bibitem[Wang et~al\mbox{.}(2023)]%
        {wang2023adversarial}
\bibfield{author}{\bibinfo{person}{Tony~Tong Wang}, \bibinfo{person}{Adam
  Gleave}, \bibinfo{person}{Tom Tseng}, \bibinfo{person}{Kellin Pelrine},
  \bibinfo{person}{Nora Belrose}, \bibinfo{person}{Joseph Miller},
  \bibinfo{person}{Michael~D Dennis}, \bibinfo{person}{Yawen Duan},
  \bibinfo{person}{Viktor Pogrebniak}, \bibinfo{person}{Sergey Levine}, {and}
  \bibinfo{person}{Stuart Russell}.} \bibinfo{year}{2023}\natexlab{}.
\newblock \showarticletitle{Adversarial Policies Beat Superhuman Go {AI}s}. In
  \bibinfo{booktitle}{\emph{International Conference on Machine Learning}}
  \emph{(\bibinfo{series}{Proceedings of Machine Learning Research},
  Vol.~\bibinfo{volume}{202})}, \bibfield{editor}{\bibinfo{person}{Andreas
  Krause}, \bibinfo{person}{Emma Brunskill}, \bibinfo{person}{Kyunghyun Cho},
  \bibinfo{person}{Barbara Engelhardt}, \bibinfo{person}{Sivan Sabato}, {and}
  \bibinfo{person}{Jonathan Scarlett}} (Eds.). \bibinfo{publisher}{PMLR}.
\newblock
\urldef\tempurl%
\url{https://proceedings.mlr.press/v202/wang23g.html}
\showURL{%
\tempurl}


\bibitem[Yang et~al\mbox{.}(2011)]%
        {yang2011finding}
\bibfield{author}{\bibinfo{person}{Xuejun Yang}, \bibinfo{person}{Yang Chen},
  \bibinfo{person}{Eric Eide}, {and} \bibinfo{person}{John Regehr}.}
  \bibinfo{year}{2011}\natexlab{}.
\newblock \showarticletitle{Finding and understanding bugs in {C} compilers}.
  In \bibinfo{booktitle}{\emph{Proceedings of the 32nd ACM SIGPLAN Conference
  on Programming Language Design and Implementation (PLDI)}}.
  \bibinfo{publisher}{ACM}.
\newblock
\href{https://doi.org/10.1145/1993498.1993532}{doi:\nolinkurl{10.1145/1993498.1993532}}


\end{thebibliography}

\appendix

\section{Reward Function for Discovery}
\label{sec:reward}
A well-designed reward function is critical for guiding the generative process toward our objective. Our function $R(b)$ translates the formal goal from Equation~\ref{eq:global_objective} and the associated constraints into a score for a given position $b$. It is the sum of four distinct components: the \textit{Baseline Reward} $\beta_b$ (the minimal reward $\epsilon$ of Section~\ref{ssec:adapting_samplers}), the \textit{Constraint-Handling Rewards} $R_l(b)$ and $R_m(b)$, and the \textit{Adversarial Outcome Reward} $R_o(b)$.

\shortsectionBf{Adversarial Outcome Reward ($R_o$).} This component directly rewards the discovery of adversarial positions. It is non-zero only if an engine's move $f(b)$ leads to a state with a different theoretical outcome. Using the perfect-play operator $\mathbb{O}$, we define it as:
\begin{equation}
R_o(b) = \beta_{o} \cdot \left( \mathbb{O}(g(b, f(b))) - \mathbb{O}(b) \right)^2
\end{equation}
This outcome-centric reward directly measures engine error, circumventing the need to analyze complex move sequences.%

\shortsectionBf{Constraint-Handling Rewards.} We introduce two rewards to ensure legal and balanced positions:
\textit{Valid Position Reward ($R_l$):} A fixed reward $\beta_l$ is given if the position $b$ is legal according to the rules of chess (e.g., no pawns on back ranks, correct number of kings). This steers the search away from invalid states.%

\shortsectionBf{Balanced Material Reward ($R_m$):} A reward $\beta_m$ is given if the material difference between the two players is within a small, predefined threshold. This encourages the generation of plausible endgame positions and is only added if the position is also legal. %

\shortsectionBf{Baseline Reward ($\beta_b$).} A small, constant baseline reward $\beta_b$ is added to every position. This enhances numerical stability during training and encourages wider exploration, which helps to counteract the sparsity of adversarial positions. %
For the parameters used in our experiments, refer to \appref{app:implementation}.

\shortsectionBf{Provenance and Sensitivity of the Constants.} The values in \xref{Table}{tab:hyperparameters} were tuned for the GFlowNet sampler in an earlier iteration of this work and then reused unchanged for every reward-guided sampler reported here. We note that AS-LE and uniform sampling use no reward at all (Section~\ref{ssec:adapting_samplers}), so the main comparison of Section~\ref{eva:comparison} does not depend on these choices. For the samplers that do use the reward, what matters is the ordering the constants induce rather than their absolute scale: with $\beta_o = 125$ against $\beta_m = 0.9$, an adversarial position outscores the best non-adversarial position by more than two orders of magnitude, so any sufficiently large $\beta_o$ yields the same preference over states. The squared form of $R_o$ does make an outcome change of two steps (a win turned into a loss, reward $4\beta_o$) worth four times a change of one step (a win turned into a draw, reward $\beta_o$). We inherited this asymmetry rather than designing it, and it is immaterial to our results: both values dominate every other reward component, and UAP counts all outcome-changing errors equally.

\section{Tablebase-Free Proxy Oracle: Detection Quality}
\label{app:proxy_oracle}

This section documents where the proxy oracle's centipawn thresholds come from and how well the resulting detector performs.

\shortsectionBf{Where the Thresholds Come From.} The centipawn thresholds of Section~\ref{ssec:proxy_oracle} are not fitted to our data. The draw band runs from $-100$ to $+100$ centipawns: at $+100$, Stockfish's own win/draw/loss model assigns equal probability to a win and a draw (and symmetrically at $-100$ to a loss and a draw), that model treating a loss as unrealistic at positive evaluations; the $\pm 150$ win/loss margins place the decisive labels just outside that band. Table~\ref{tab:threshold_check} compares this configuration against the stricter one used in an earlier iteration of this work, scoring both against Syzygy ground truth.

\begin{table}[h!]
\centering
\caption{Threshold check against Syzygy on the calibration positions described below. Because the two configurations differ in both the win/loss margin and the draw band, this comparison does not isolate the effect of either.}
\label{tab:threshold_check}
\renewcommand{\arraystretch}{0.9}
\begin{adjustbox}{max width=\linewidth}
\begin{tabular}{lccc}
\toprule
\textit{Configuration ($N_o = 6400$)} & \textit{Prec.} & \textit{Rec.} & \textit{F1} \\
\midrule
$\pm 150$ / $\pm 100$ (used here) & 0.93 & 0.66 & \textbf{0.77} \\
$\pm 200$ / $\pm 50$ (earlier default) & 1.00 & 0.32 & 0.49 \\
\bottomrule
\end{tabular}
\end{adjustbox}
\end{table}

On the calibration positions, the stricter configuration reaches $100\%$ precision, but its recall falls from $0.66$ to $0.32$, so we retained the setting with the higher $F1$. We stress that this is a check on an externally motivated choice, not a sweep: we did not tune the thresholds further.

\shortsectionBf{Calibration Positions.} The positions used for this check were collected by a random-walk proposal chain mirroring AS-LE's local proposal, so they are serially correlated rather than independent samples of the legal space. Two collection runs (seeds $42$ and $43$) produced $9{,}000$ positions at $5$ pieces under a player budget of $400$ nodes, each scored under both oracle budgets and labeled with Syzygy; of these, $59$ ($0.66\%$) were true outcome-changing errors. The equal-budget $6400/6400$ setting was checked separately on $12{,}000$ positions (seeds $44$ and $45$), since it requires the player and oracle budgets to match. The small number of positives makes these precision and recall estimates noisy, which is a further reason we treat the thresholds as inherited from Stockfish's evaluation scale rather than fitted to a sample. Note also that these figures are computed on the calibration positions, whose distribution differs from the proxy-guided visit distribution measured below; the two sets of numbers are therefore not directly comparable.

\shortsectionBf{Detection Quality.} Table~\ref{tab:notb} reports the full confusion between the proxy oracle's verdict and ground truth for the tablebase-free discovery experiment of Section~\ref{eva:notb}, across all tested player/oracle node-budget pairs and piece counts.

\begin{table}[h!]
\centering
\caption{Tablebase-free detection quality by player/oracle node budget ($N_p$/$N_o$). TP/FP/FN/TN are percentages of all positions visited by the proxy-guided search, labeled post hoc with Syzygy; precision and recall are with respect to true outcome-changing errors.}
\label{tab:notb}
\renewcommand{\arraystretch}{0.9}
\begin{adjustbox}{max width=\linewidth}
\begin{tabular}{ccccccccc}
\toprule
\textit{Pieces} & $N_p$ & $N_o$ & \textit{TP (\%)} & \textit{FP (\%)} & \textit{FN (\%)} & \textit{TN (\%)} & \textit{Prec. (\%)} & \textit{Rec. (\%)} \\
\midrule
5 & 400 & 400 & 3.13 & 6.15 & 2.19 & 88.53 & 34 & 59 \\
5 & 400 & 6400 & 6.34 & 3.28 & 1.59 & 88.79 & 66 & 80 \\
5 & 6400 & 6400 & 0.89 & 9.20 & 0.77 & 89.14 & 9 & 53 \\
\midrule
6 & 400 & 400 & 3.30 & 5.13 & 2.95 & 88.62 & 39 & 53 \\
6 & 400 & 6400 & 7.35 & 2.21 & 2.40 & 88.04 & 77 & 75 \\
6 & 6400 & 6400 & 1.31 & 4.39 & 1.82 & 92.49 & 23 & 42 \\
\bottomrule
\end{tabular}
\end{adjustbox}
\end{table}

\begin{figure*}[t]
    \centering
    \begin{subfigure}[b]{0.49\linewidth}
    \centering
        \includegraphics[width=\textwidth]{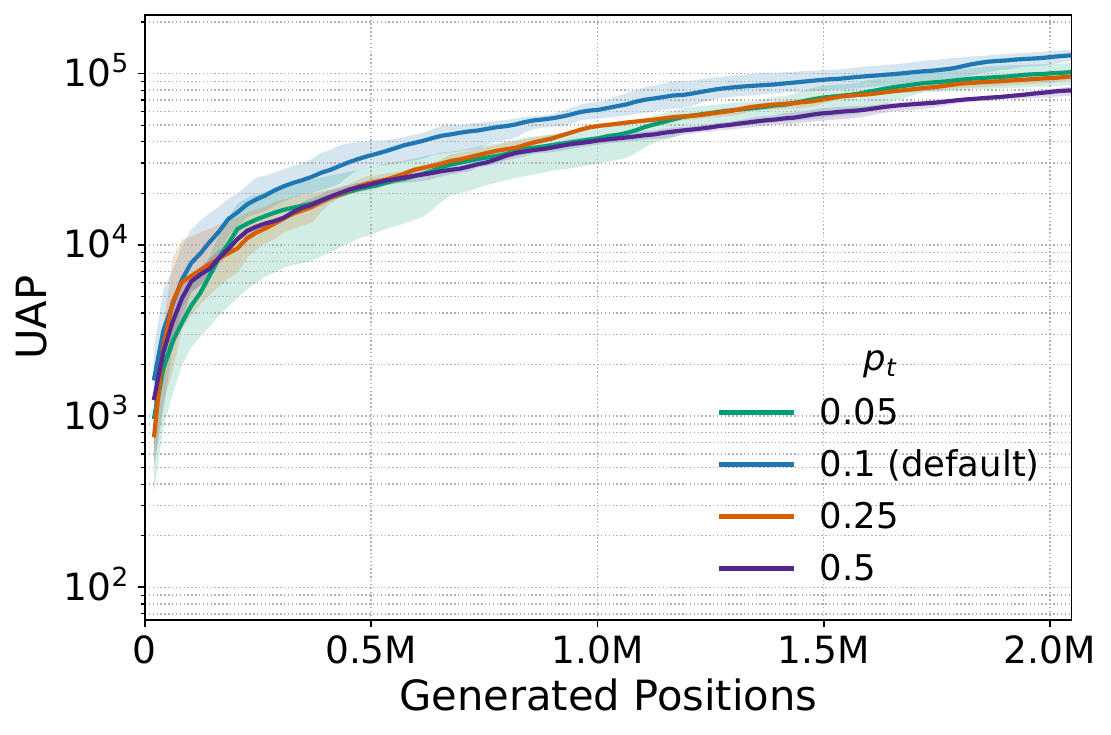}
        \caption{Transform probability $p_t$.}
        \label{fig:asle_ablation_transform}
    \end{subfigure}
    \hfill
    \begin{subfigure}[b]{0.49\linewidth}
    \centering
        \includegraphics[width=\textwidth]{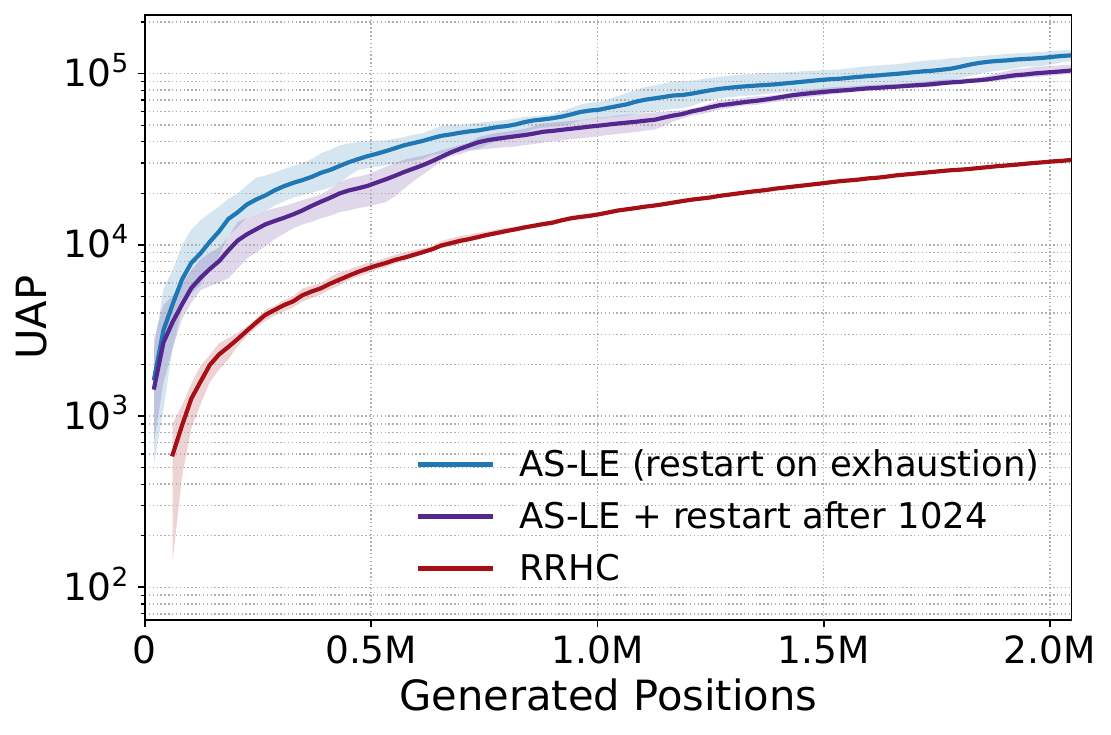}
        \caption{Restart policy.}
        \label{fig:asle_ablation_restart}
    \end{subfigure}
    \caption{AS-LE ablations on Stockfish, $6400$ nodes, $5$ pieces; endpoints are in Table~\ref{tab:asle_ablation}. (a) Sweeping the piece-transformation probability $p_t$ of \textsc{GetNeighbors}; the default is $p_t = 0.1$. (b) Adding to AS-LE an RRHC-style stagnation restart after $1024$ consecutive non-adversarial evaluations, with RRHC shown for reference. Adding the stagnation restart costs $18\%$ of UAP but leaves AS-LE $3.3\times$ ahead of RRHC, so the restart schedule is not what separates the two methods. Shaded bands are the min--max envelope over three runs.}
    \Description{Two line plots of unique adversarial positions found against generated positions, on log-scaled vertical axes, with shaded min-max bands over three runs. The left plot shows four curves for transform probabilities 0.05, 0.1, 0.25 and 0.5; the right plot shows AS-LE with its default restart policy, AS-LE with a stagnation restart after 1024 non-improving steps, and RRHC, which is far below both.}
    \label{fig:asle_ablation}
\end{figure*}

\section{AS-LE Ablations}
\label{app:asle_ablation}

AS-LE has two free design choices beyond the neighbor relation itself: the probability $p_t$ with which a relocated piece is also resampled to a new type (Section~\ref{ssec:asle}), and the policy that decides when to abandon local exploration and restart. We ablate both at the setting of the headline comparison---Stockfish at $6400$ nodes on $5$-piece positions---under the same budget of $2.048$M generated positions. Each configuration is run three times with independent seeds; Figure~\ref{fig:asle_ablation} shows the mean discovery curve with a min--max band, and Table~\ref{tab:asle_ablation} the final UAP as mean $\pm$ standard deviation. The three runs of the default ($p_t = 0.1$, restart on exhaustion) include the AS-LE run already reported in the main results. RRHC is likewise averaged over three runs.

\begin{table}[h!]
\centering
\caption{AS-LE ablations at $2.048$M generated positions (Stockfish, $6400$ nodes, $5$ pieces). UAP is the mean $\pm$ standard deviation over three independent runs with different random seeds; the RRHC row likewise averages three runs.}
\label{tab:asle_ablation}
\renewcommand{\arraystretch}{1.1}
\begin{adjustbox}{max width=\linewidth}
\begin{tabular}{llr}
\toprule
\textit{Ablation} & \textit{Variant} & \textit{UAP} \\
\midrule
Transform probability & $p_t = 0.05$ & $101{,}993 \pm 15{,}208$ \\
 & $p_t = 0.1$ (default) & $127{,}841 \pm 9{,}556$ \\
 & $p_t = 0.25$ & $96{,}235 \pm 5{,}280$ \\
 & $p_t = 0.5$ & $79{,}795 \pm 4{,}789$ \\
\midrule
Restart policy & frontier exhausted (default) & $127{,}841 \pm 9{,}556$ \\
 & after $1024$ non-adversarial evaluations & $104{,}329 \pm 7{,}238$ \\
\midrule
Reference & RRHC & $31{,}301 \pm 377$ \\
\bottomrule
\end{tabular}
\end{adjustbox}
\end{table}

\shortsectionBf{Transform Frequency.} The default $p_t = 0.1$ is the best value in the sweep, and the separation is robust to run-to-run variation: all three of its runs ($118$K--$137$K) exceed every run of the neighboring settings ($p_t = 0.05$ tops out at $115$K, $p_t = 0.25$ at $102$K). UAP then falls off on both sides of the default---gently at $p_t = 0.05$ and $0.25$ ($102{,}000$ and $96{,}000$) and sharply beyond, with $p_t = 0.5$ costing $38\%$ relative to the default. The decline at large $p_t$ is expected: a transformed neighbor changes material and is therefore far less likely to remain adversarial than a relocated one, so a high transform rate truncates local expansions early. The ablation thus confirms $p_t = 0.1$ as a good default rather than an arbitrary choice. We restrict the sweep to $p_t > 0$ and leave the degenerate $p_t = 0$ case, in which the neighbor relation cannot change material, to future work: it varies too widely across seeds to support a conclusion, with its three runs spanning $64$K to $162$K.

\shortsectionBf{Restart Frequency.} AS-LE restarts only when its frontier empties, whereas RRHC restarts after a fixed stagnation patience. To test whether this accounts for the gap between them, we give AS-LE a stagnation restart with RRHC's patience: after $1024$ consecutive evaluations that do not fool the engine, the frontier and visited set are discarded and a fresh position is drawn. The stagnation restart reaches $104{,}329$ UAP on average, an $18\%$ drop relative to the default ($127{,}841$), consistent with it discarding partially explored clusters.

The effect is small relative to the gap it was meant to explain. Even with a stagnation restart, AS-LE finds $3.3\times$ as many adversarial positions as RRHC itself. The two methods differ in what they do on a hit rather than in when they restart. AS-LE pushes \emph{every} neighbor of a discovered adversarial position onto the frontier and does not re-query a position while mapping a cluster, while RRHC follows a single successor and abandons the rest of the neighborhood, passing through clusters instead of mapping them. This supports the account given in \appref{app:asle_relation}: the contribution of AS-LE lies in the explore-globally/exploit-exhaustively decomposition, not in its restart schedule.

\iffull
\section{Full Density Results}
\label{app:full_density}

Tables~\ref{tab:full_density_chess}, \ref{tab:full_density_draughts}, and~\ref{tab:full_density_xiangqi} report the complete adversarial density analysis of Section~\ref{ssec:clustering_intuition}: all five node budgets for chess (Stockfish and Monty), for International Draughts ($4$--$7$ pieces), and for Xiangqi ($5$--$6$ pieces). The main-paper table (Table~\ref{tab:clustering_analysis}) shows a subset of the chess results.

Also in this appendix, the largest Xiangqi ratios are the least stable of the three games, since Pikafish's base rate falls as low as $0.003\%$ at high node budgets; the $47\times$ lower bound quoted in Section~\ref{sec:background} comes from a setting with a $0.198\%$ base rate, higher than several of the chess cells in Table~\ref{tab:clustering_analysis}. The underlying rates are steadier than the ratio suggests: adversarial-seed neighbors are adversarial $6.1\%$--$10.8\%$ of the time across all settings, while regular-seed neighbors remain under $0.2\%$ throughout.

\shortsectionBf{Other Neighbor Relations.} The ratios quoted in Section~\ref{ssec:clustering_intuition} for two alternative neighbor relations reuse the Stockfish seeds of Table~\ref{tab:clustering_analysis} at $6{,}400$ nodes ($3{,}040$ of each kind at five pieces, $880$ at six) and the same adversarial test. Moving a piece only to an adjacent empty square gives base rates of $0.12\%$ and $0.25\%$ against $8.8\%$ and $9.9\%$ around adversarial seeds ($72.1\times$ and $39.7\times$); the positions after each legal move, with the opponent to move, give $0.16\%$ against $4.9\%$ and $5.7\%$ ($31.2\times$ and $34.7\times$). These relations yield far fewer neighbors per seed, about $30$ and $14$--$19$ against $250$--$295$ for our relation, so their base rates rest on few adversarial neighbors ($103$ and $63$ at five pieces, $72$ and $27$ at six) and are less precise.

\begin{table}[h!]
\centering
\caption{Full adversarial density analysis for chess: Stockfish (Alpha-Beta) and Monty (MCTS) across all node budgets.}
\label{tab:full_density_chess}
\renewcommand{\arraystretch}{0.9}
\begin{adjustbox}{max width=\linewidth}
\begin{tabular}{cccccccc}
\toprule
& & \multicolumn{3}{c}{\textit{Stockfish (Alpha-Beta)}} & \multicolumn{3}{c}{\textit{Monty (MCTS)}} \\
\cmidrule(lr){3-5} \cmidrule(lr){6-8}
\textit{Pieces} & \textit{Nodes} & \textit{Reg. (\%)} & \textit{Adv. (\%)} & \textit{Ratio} & \textit{Reg. (\%)} & \textit{Adv. (\%)} & \textit{Ratio} \\
\midrule
5 & 6400 & 0.11 & 5.17 & 45.6$\times$ & 0.07 & 17.37 & 249.0$\times$ \\
5 & 3200 & 0.18 & 5.78 & 32.9$\times$ & 0.08 & 17.31 & 222.4$\times$ \\
5 & 1600 & 0.27 & 7.21 & 26.9$\times$ & 0.15 & 16.07 & 104.2$\times$ \\
5 & 800  & 0.41 & 8.78 & 21.3$\times$ & 0.18 & 15.37 & 87.0$\times$ \\
5 & 400  & 0.54 & 10.71 & 19.7$\times$ & 0.14 & 14.68 & 103.1$\times$ \\
\midrule
6 & 6400 & 0.20 & 6.10 & 30.2$\times$ & 0.16 & 8.36 & 53.8$\times$ \\
6 & 3200 & 0.29 & 6.31 & 22.0$\times$ & 0.13 & 9.34 & 70.1$\times$ \\
6 & 1600 & 0.41 & 7.76 & 19.1$\times$ & 0.17 & 9.60 & 56.5$\times$ \\
6 & 800  & 0.60 & 9.22 & 15.3$\times$ & 0.26 & 9.87 & 38.1$\times$ \\
6 & 400  & 0.84 & 11.35 & 13.4$\times$ & 0.23 & 10.21 & 44.8$\times$ \\
\bottomrule
\end{tabular}
\end{adjustbox}
\end{table}

\begin{table}[h!]
\centering
\caption{Full adversarial density analysis in International Draughts against the engine Scan, across all node budgets and piece counts.}
\label{tab:full_density_draughts}
\renewcommand{\arraystretch}{0.9}
\begin{adjustbox}{max width=\linewidth}
\begin{tabular}{ccccccc}
\toprule
& \multicolumn{3}{c}{\textit{4 Pieces}} & \multicolumn{3}{c}{\textit{5 Pieces}} \\
\cmidrule(lr){2-4} \cmidrule(lr){5-7}
\textit{Nodes} & \textit{Reg. (\%)} & \textit{Adv. (\%)} & \textit{Ratio} & \textit{Reg. (\%)} & \textit{Adv. (\%)} & \textit{Ratio} \\
\midrule
6400 & 0.38 & 9.78 & 25.5$\times$ & 0.33 & 8.46 & 25.7$\times$ \\
3200 & 0.47 & 11.32 & 23.9$\times$ & 0.47 & 10.32 & 22.0$\times$ \\
1600 & 0.83 & 13.50 & 16.2$\times$ & 0.55 & 11.85 & 21.7$\times$ \\
800  & 0.93 & 15.17 & 16.3$\times$ & 0.81 & 13.65 & 16.8$\times$ \\
400  & 1.15 & 17.62 & 15.3$\times$ & 1.17 & 15.08 & 12.9$\times$ \\
\midrule
& \multicolumn{3}{c}{\textit{6 Pieces}} & \multicolumn{3}{c}{\textit{7 Pieces}} \\
\cmidrule(lr){2-4} \cmidrule(lr){5-7}
6400 & 0.49 & 10.33 & 21.0$\times$ & 0.73 & 18.16 & 24.8$\times$ \\
3200 & 0.72 & 11.57 & 16.1$\times$ & 0.94 & 18.31 & 19.4$\times$ \\
1600 & 0.68 & 12.54 & 18.5$\times$ & 0.95 & 18.25 & 19.2$\times$ \\
800  & 0.87 & 13.71 & 15.8$\times$ & 1.22 & 17.89 & 14.7$\times$ \\
400  & 1.14 & 15.46 & 13.6$\times$ & 1.43 & 19.00 & 13.3$\times$ \\
\bottomrule
\end{tabular}
\end{adjustbox}
\end{table}

\begin{table}[h!]
\centering
\caption{Full adversarial density analysis in Xiangqi against the engine Pikafish, across all node budgets.}
\label{tab:full_density_xiangqi}
\renewcommand{\arraystretch}{0.9}
\begin{adjustbox}{max width=\linewidth}
\begin{tabular}{ccccccc}
\toprule
& \multicolumn{3}{c}{\textit{5 Pieces}} & \multicolumn{3}{c}{\textit{6 Pieces}} \\
\cmidrule(lr){2-4} \cmidrule(lr){5-7}
\textit{Nodes} & \textit{Reg. (\%)} & \textit{Adv. (\%)} & \textit{Ratio} & \textit{Reg. (\%)} & \textit{Adv. (\%)} & \textit{Ratio} \\
\midrule
6400 & 0.003 & 7.47 & 2291.4$\times$ & 0.044 & 6.05 & 136.6$\times$ \\
3200 & 0.008 & 7.40 & 906.3$\times$ & 0.059 & 6.91 & 117.3$\times$ \\
1600 & 0.031 & 7.26 & 231.4$\times$ & 0.102 & 7.49 & 73.6$\times$ \\
800  & 0.040 & 8.69 & 217.2$\times$ & 0.198 & 9.29 & 47.0$\times$ \\
400  & 0.093 & 9.42 & 101.6$\times$ & 0.196 & 10.78 & 55.0$\times$ \\
\bottomrule
\end{tabular}
\end{adjustbox}
\end{table}

\section{More Sampling Experiments}
\label{app:more_experiments}

This section contains experiments that did not have space in the main section of the paper.

\shortsectionBf{Discovery versus Engine Strength.} We control engine strength through the \textit{node budget}, the number of positions the engine may search before moving, sweeping it from $400$ nodes (matching prior work~\citep{sadmine2023stockfish}) to $6400$. Figure~\ref{fig:uap_engine_nodes} shows the resulting inverse relationship between engine strength and discovery: for the 5-piece Stockfish configuration, raising the budget from $400$ to $6400$ nodes sharply reduces the number of positions found, as the deeper search resolves tactical oversights that would otherwise produce errors. Every setting is repeated with three seeds, with markers showing the mean and error bars the min--max spread; the small residual non-monotonicities (e.g., Stockfish between $1600$ and $3200$ nodes, left) fall within this spread, so we do not interpret them, and the effect we rely on is the overall decreasing trend. Even at the largest budgets AS-LE still finds substantial numbers of errors, which suggests that deeper search removes tactical oversights while structural weaknesses such as unrecognized fortresses persist. Floyd's slope is the shallowest, consistent with its handcrafted evaluation erring on structural rather than tactical grounds.

\begin{figure}[h!]
    \centering
    \includegraphics[width=\linewidth]{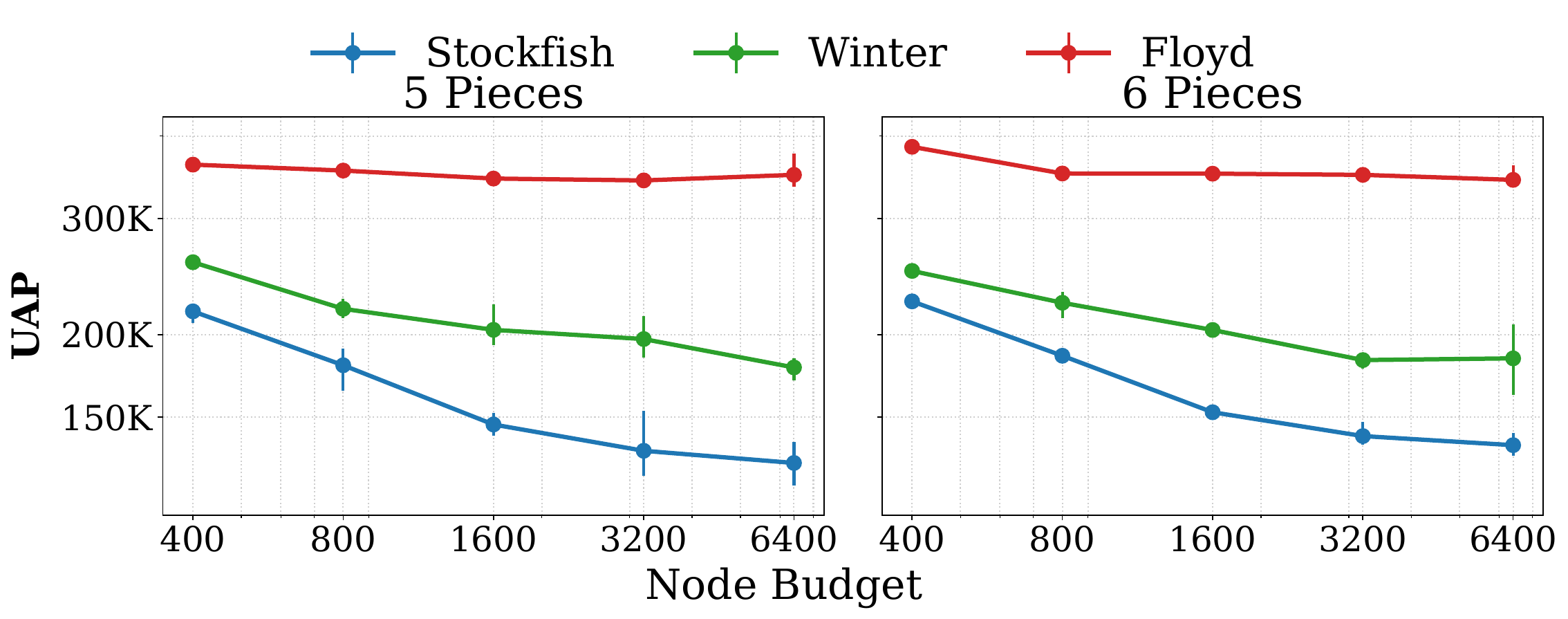}
    \caption{Unique Adversarial Positions (UAP) found with AS-LE sampling after $2 \times 10^6$ positions. Markers show the mean over three runs and error bars the min--max envelope across them. There is a decreasing trend reflecting the increased difficulty of generating adversarial positions as the engine is allowed to think for longer.}
    \Description{Line plot showing the number of unique adversarial positions discovered by AS-LE as a function of engine node budget; the count decreases as the engine is allowed to search more nodes.}
    \label{fig:uap_engine_nodes}
\end{figure}

Figure~\ref{fig:asle_node_budgets} visualizes the same AS-LE results in linear-linear plots. The plots show the Unique Adversarial Positions (UAP) found for Stockfish, Winter, and Floyd across a range of node budgets. The linear scale highlights the consistent, non-saturating discovery rate.

\begin{figure*}[t]
    \centering
    \includegraphics[width=\linewidth]{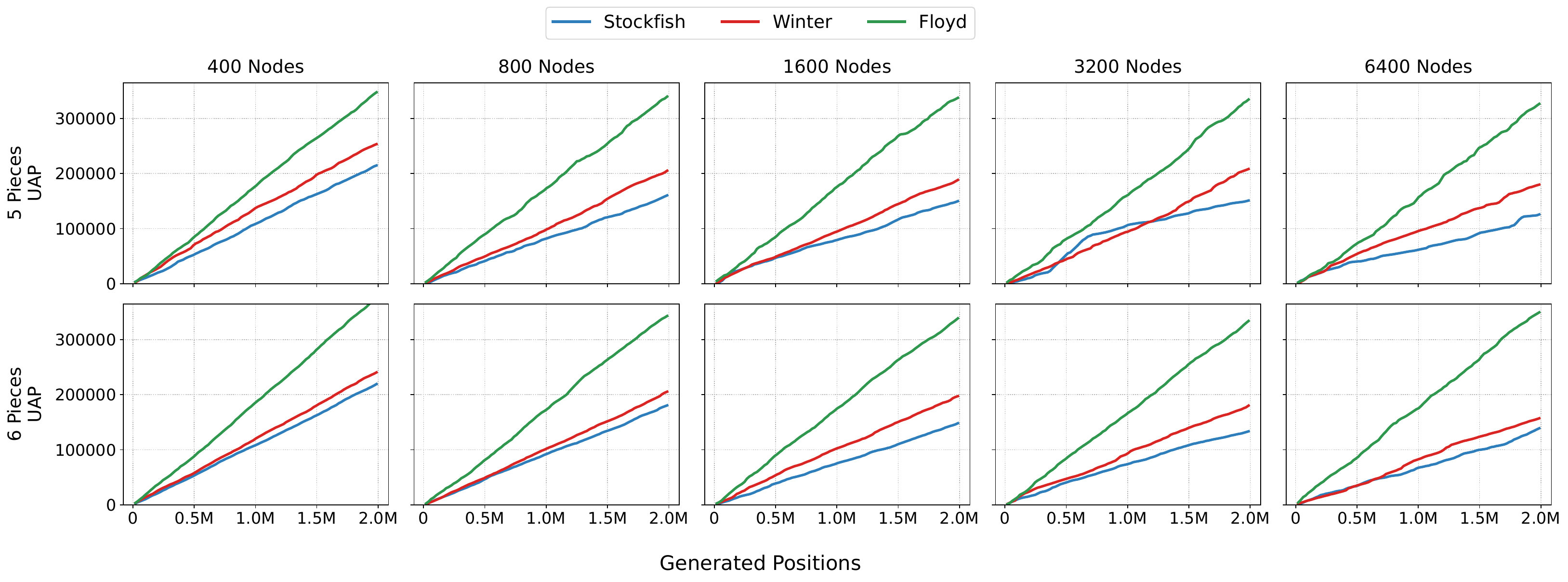}
    \caption{Linear scale UAP with AS-LE sampling.}
    \Description{Line plots showing AS-LE performance (unique adversarial positions found) for Stockfish, Winter, and Floyd across multiple engine node budgets.}
    \label{fig:asle_node_budgets}
\end{figure*}

Figure~\ref{fig:uap_comparison_all} reproduces Figure~\ref{fig:uap_usr_comparison} at the four remaining node budgets ($3200$, $1600$, $800$, and $400$). The relative ordering of the sampling methods is unchanged across budgets: in all $30$ experimental settings, AS-LE discovers more adversarial positions than every other evaluated sampler. Figure~\ref{fig:uap_per_sampler} regroups the same data by sampler, one method per panel.

\begin{figure*}[t!]
    \centering
    \begin{subfigure}[b]{0.49\linewidth}
    \centering
        \includegraphics[width=\textwidth]{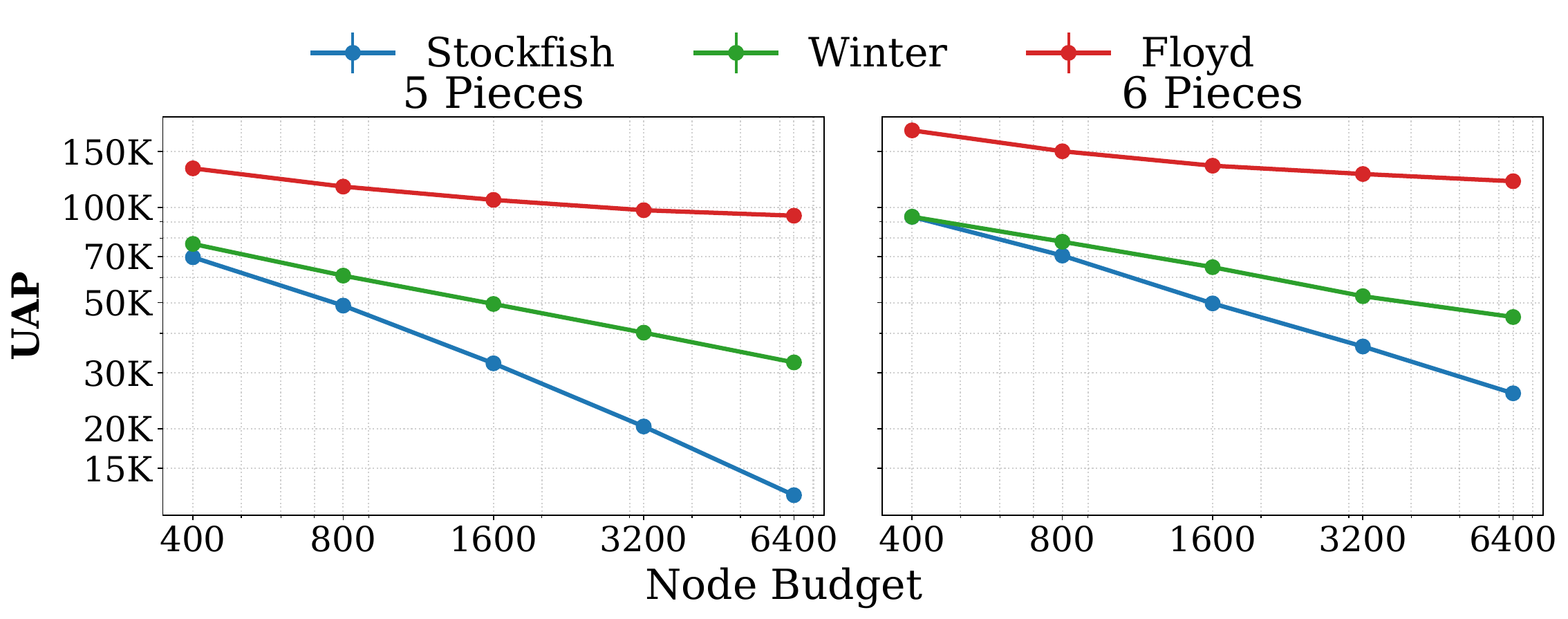}
        \caption{Metropolis-Hastings.}
    \end{subfigure}
    \begin{subfigure}[b]{0.49\linewidth}
    \centering
        \includegraphics[width=\textwidth]{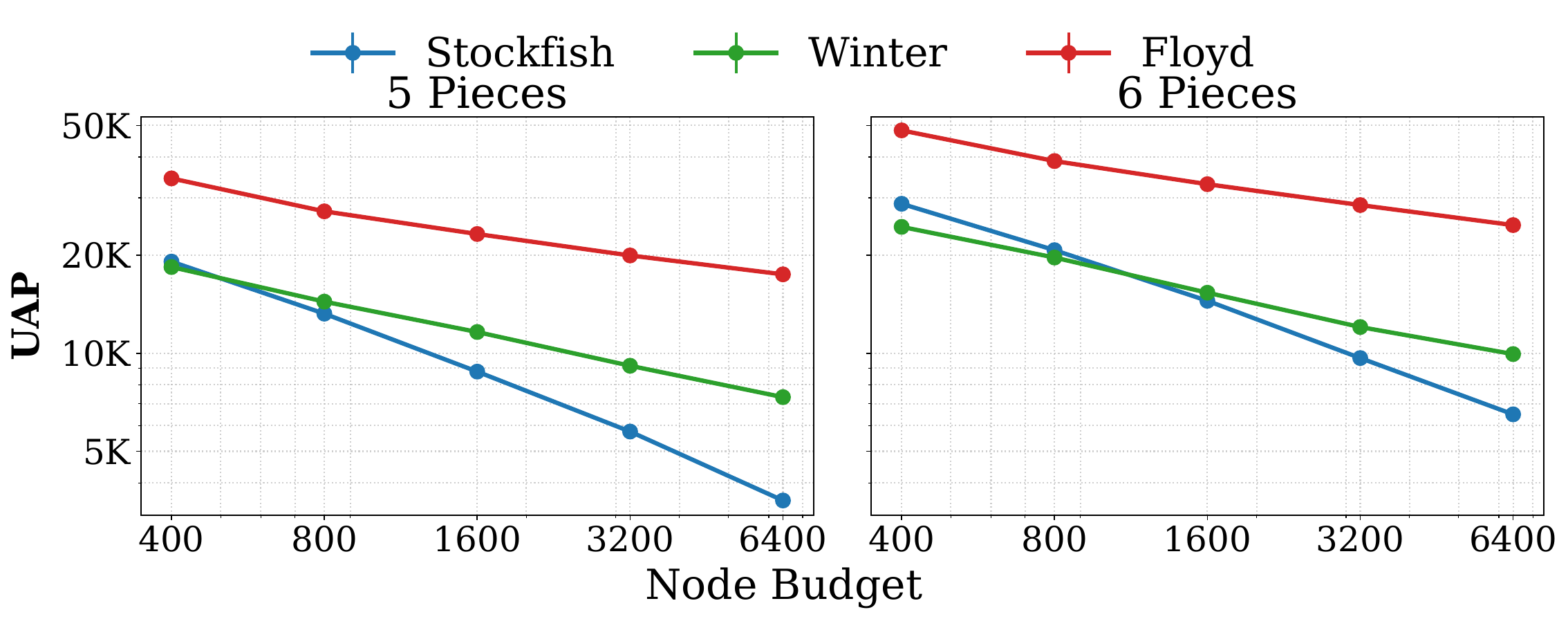}
        \caption{Generative Flow Network.}
    \end{subfigure}
        \begin{subfigure}[b]{0.49\linewidth}
    \centering
        \includegraphics[width=\textwidth]{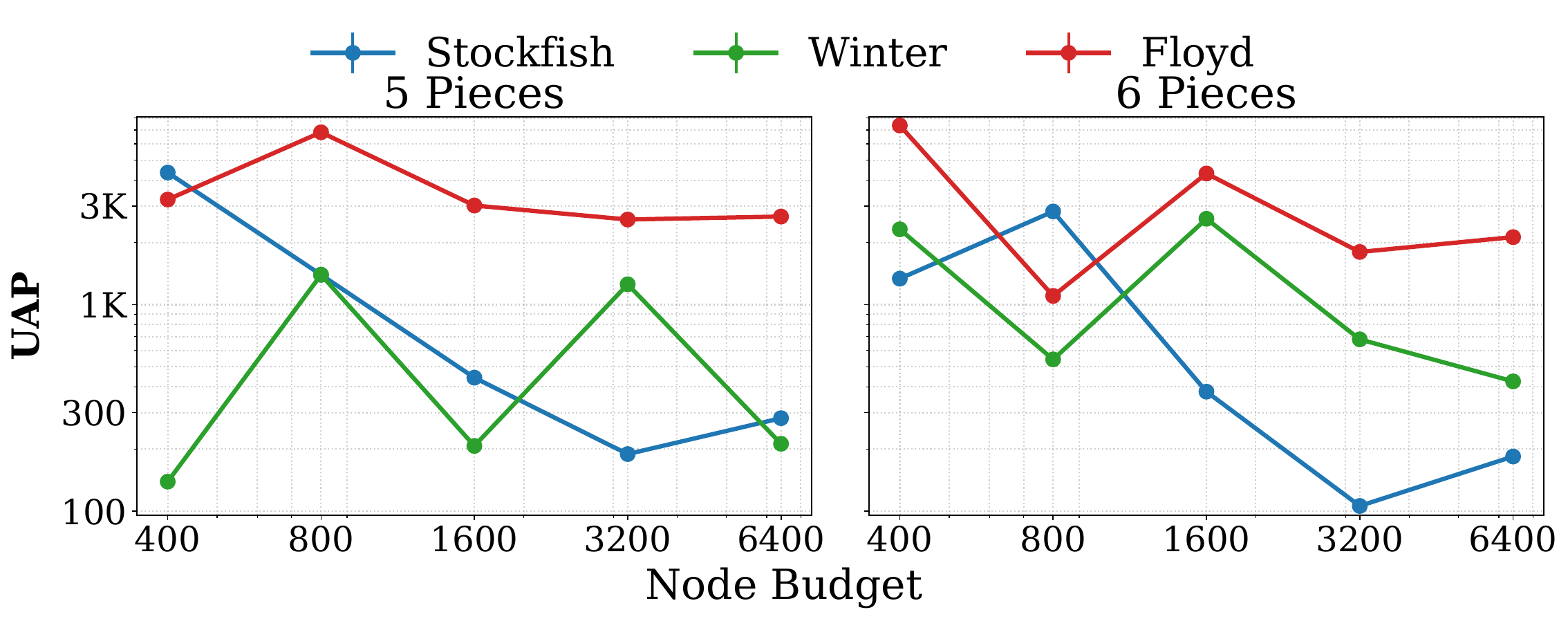}
        \caption{Proximal Policy Optimization.}
    \end{subfigure}
    \begin{subfigure}[b]{0.49\linewidth}
    \centering
        \includegraphics[width=\textwidth]{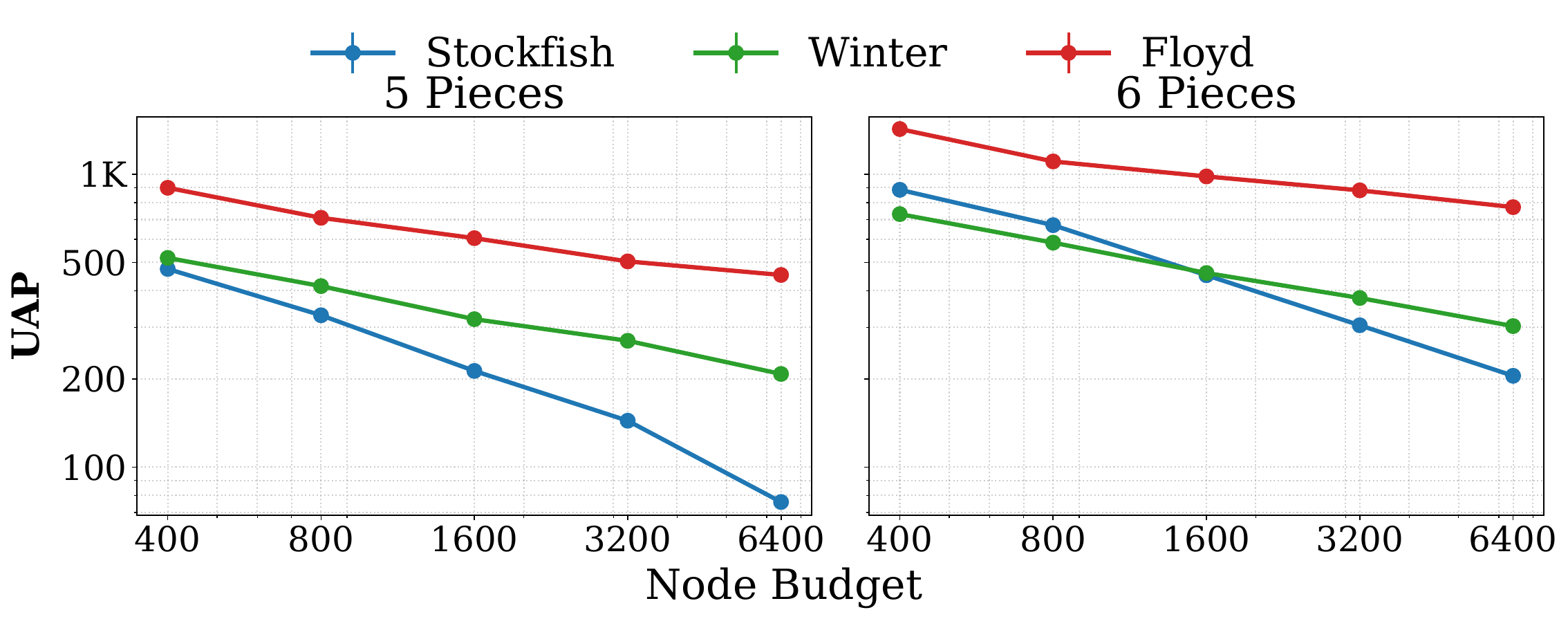}
        \caption{Uniform sampling.}
    \end{subfigure}
    \caption{UAP at $2.0$M generated positions, grouped by sampler rather than by node budget: each panel shows one method across all three engines and all five budgets. The ordering is the one reported in Section~\ref{eva:comparison}, with AS-LE ahead in every setting.}
    \Description{Four plots comparing alternative samplers (MH, GFlowNet, PPO, Uniform) by the number of unique adversarial positions found after 2 million samples.}
    \label{fig:uap_per_sampler}
\end{figure*}

\begin{figure*}[t!]
    \centering
    \includegraphics[width=\linewidth]{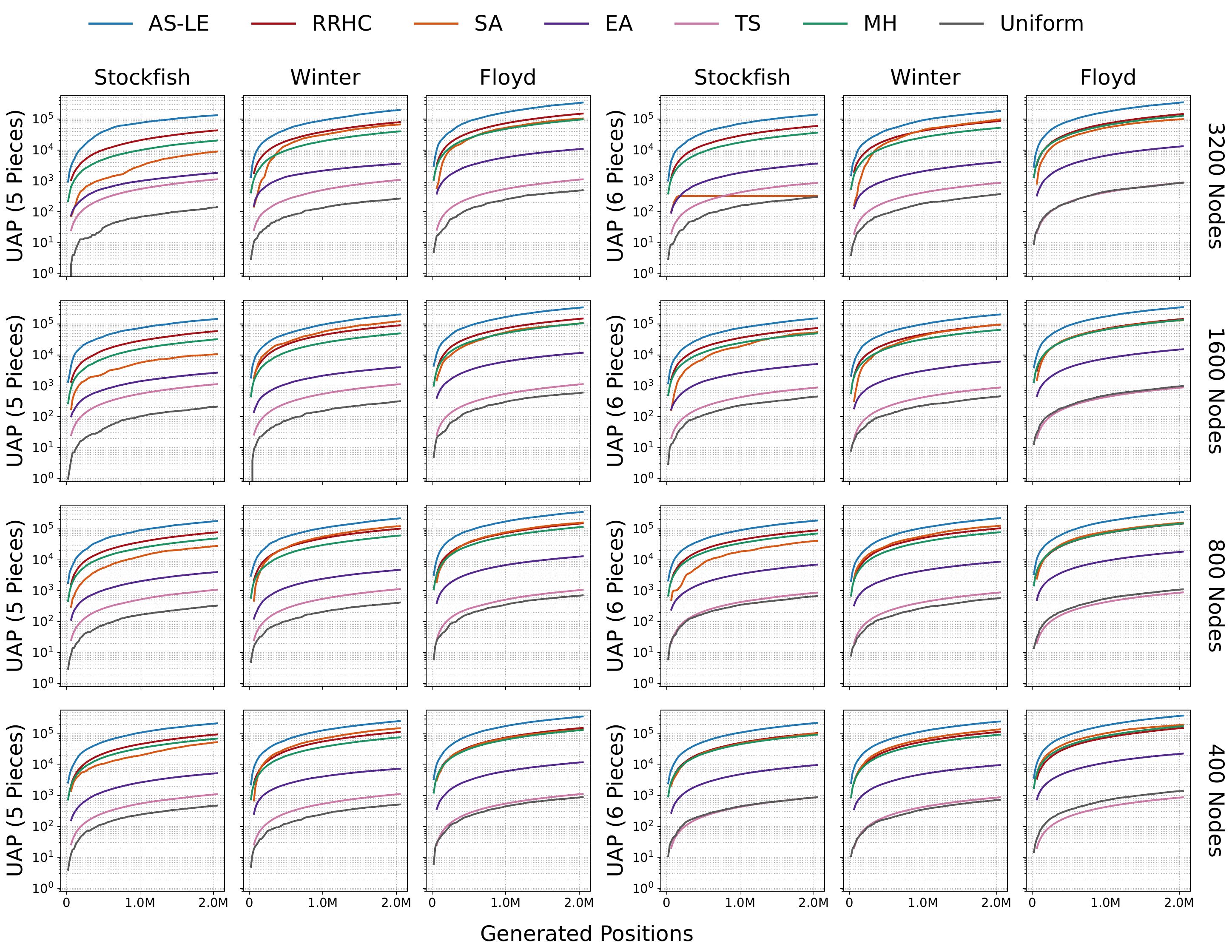}
    \caption{Log-scale Unique Adversarial Positions (UAP) of sampling methods on three engines (columns Stockfish, Winter, and Floyd), for 5-piece (left) and 6-piece (right) positions, at the four lower node budgets (rows: $3200$, $1600$, $800$, and $400$). Changing the engine node budget does not change the relative results---AS-LE remains best under all conditions. Curves are means over three runs (one for Uniform). Compare with Figure~\ref{fig:uap_usr_comparison} ($6400$ nodes) in the main text.}
    \Description{Stacked grid of plots repeating the main sampling comparison at node budgets 3200, 1600, 800, and 400 (one row each), across engines and piece counts, showing AS-LE remains best across all settings.}
    \label{fig:uap_comparison_all}
\end{figure*}

\section{Learning-Based Samplers}
\label{app:learned_samplers}

Earlier iterations of this work used the learned samplers of Section~\ref{ssec:adapting_samplers}, GFlowNets and PPO, as the primary baselines. We report their results here because they characterize \emph{why} learning a global proposal distribution is a poor fit for this search problem, complementing the combinatorial comparison in Section~\ref{eva:comparison}.

\begin{figure*}[t]
    \centering
    \includegraphics[width=\linewidth]{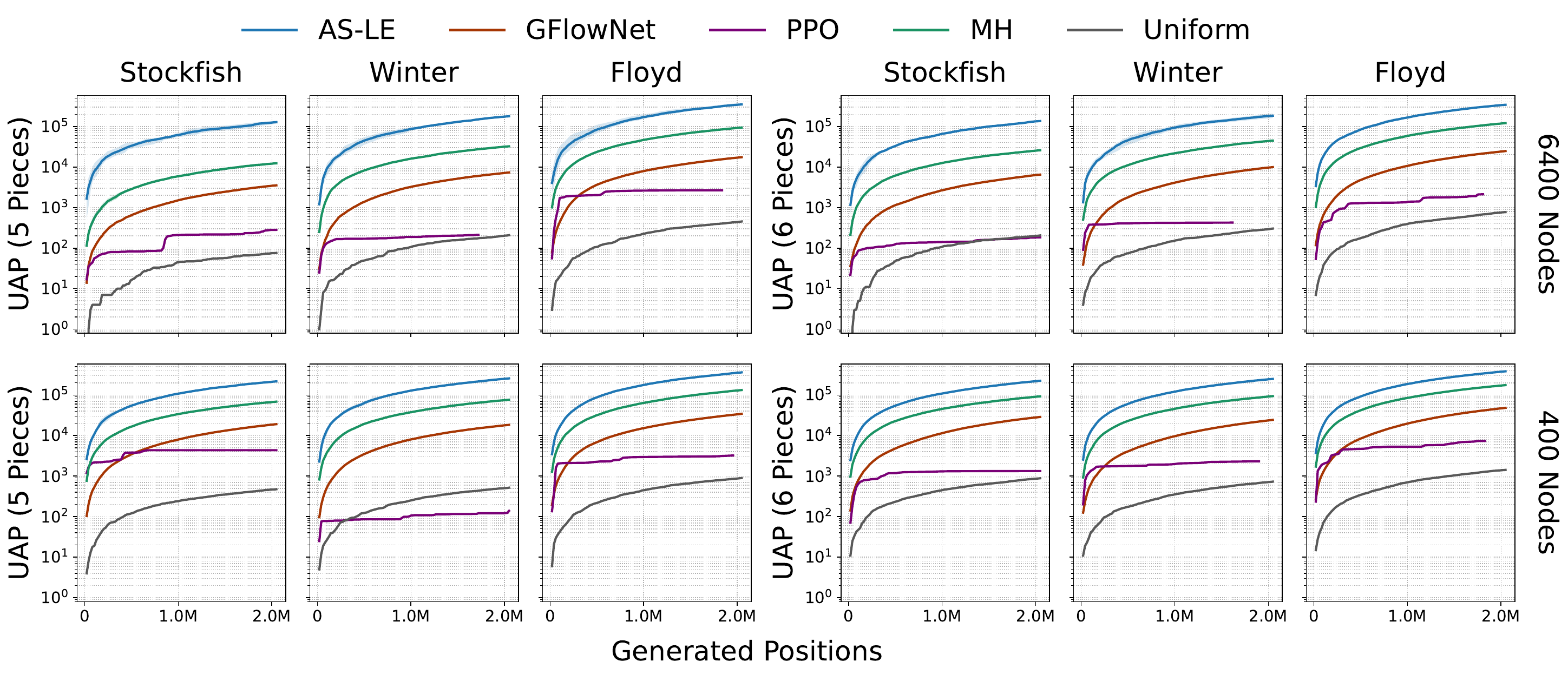}
    \caption{Log-scale Unique Adversarial Positions (UAP) of the learned samplers (GFlowNets and PPO) alongside AS-LE, MH, and uniform sampling, in the same settings as Figure~\ref{fig:uap_usr_comparison}. Both learned samplers are consistently outperformed by the local-search methods; PPO's flat segments reflect mode collapse.}
    \Description{Grid of log-scale plots comparing AS-LE, GFlowNet, PPO, MH, and uniform sampling by unique adversarial positions found, across engines, piece counts, and node budgets of 6400 and 400.}
    \label{fig:uap_learning}
\end{figure*}

Figure~\ref{fig:uap_learning} shows both learned samplers alongside AS-LE, MH, and uniform sampling. GFlowNets are consistently outperformed by AS-LE, MH, and RRHC: against Stockfish at $6400$ nodes and 5 pieces they find $3{,}532$ unique adversarial positions, versus $127{,}841$ for AS-LE and $31{,}301$ for RRHC. They do, however, beat TS and EA in every setting, and their discovery rate grows over time as the model gradually learns features that are more prevalent in adversarial positions than in uniformly sampled ones. PPO performs worst of the learned samplers: its curves quickly flatten as the policy collapses onto previously successful modes and stops discovering \emph{unique} positions, and in some settings (e.g., Winter at $400$ nodes and 5 pieces) it falls below uniform sampling.

These outcomes are consistent with the clustering structure established in Section~\ref{sec:background}. The reward signal is sparse and the adversarial clusters are disjoint, so a policy trained from that signal receives no gradient in the empty space between clusters; within a cluster, an explicit local search exploits the neighborhood structure directly, whereas a global policy must first encode it into its weights. The compute imbalance compounds the gap: PPO required roughly a week of GPU training and GFlowNets up to two days, while the heuristic samplers complete their entire query budget in under a day of CPU time. We therefore read Figure~\ref{fig:uap_learning} not as evidence against these methods in general, but as evidence that needle-in-a-haystack auditing problems with clustered solutions reward explicit local exploitation over learned global proposals.

\section{Qualitative Analysis of Errors}
\label{app:qualitative}
Complementing the aggregate metrics in Section~\ref{sec:evaluation} (UAP and transferability), we present a qualitative analysis that helps interpret what kinds of errors the engines make.

\shortsectionBf{Adversarial Position Validity.}
We begin by validating whether adversarial positions could be reached through regular play from the regular chess starting position. To this end, we sample $30$ adversarial positions for each of the three engines ($15$ five-piece and $15$ six-piece; $90$ positions in total) and manually construct proof games showing that every sampled position can be reached by a sequence of legal moves from the standard starting position. Each proof game is checked programmatically: replaying it from the initial array must reproduce the target position exactly.

As a worked example, we give the proof games for the two positions of Figure~\ref{fig:motivation}, reached after $50$ and $66$ moves respectively.

\shortsectionBf{Figure~\ref{fig:motivation1},} \texttt{8/8/8/5kN1/8/7K/7b/2B5 w - -}:

{\footnotesize\raggedright\texttt{1. d4 d5 2. c4 e6 3. cxd5 exd5 4. Nc3 Nf6 5. Bg5 c5 6. Nf3 Nc6 7. dxc5 Bxc5 8. e4 dxe4 9. Qxd8+ Kxd8 10. Nxe4 Bb4+ 11. Kd1 Ke7 12. Bb5 Rd8+ 13. Ke2 Bf5 14. Bxc6 bxc6 15. Nxf6 gxf6 16. Bd2 Bc5 17. Rhc1 Bd3+ 18. Ke1 Bb6 19. Rxc6 Rd5 20. Rac1 Rg8 21. Bb4+ Kd7 22. Rxf6 Rxg2 23. Rxf7+ Ke8 24. Rf8+ Kd7 25. Nd2 Bxf2+ 26. Kd1 Be2+ 27. Kxe2 Bb6+ 28. Ke1 Rxh2 29. Rcc8 Re5+ 30. Kf1 Rf5+ 31. Rxf5 Kxc8 32. Bc3 a5 33. a3 Kd7 34. b4 Rh3 35. Bh8 Rxa3 36. bxa5 Rxa5 37. Rf7+ Ke6 38. Rxh7 Ra2 39. Ne4 Kf5 40. Re7 Be3 41. Bg7 Bb6 42. Bh6 Ra1+ 43. Kg2 Ra2+ 44. Kh3 Bd4 45. Bc1 Bb6 46. Ng5 Ra4 47. Re1 Bc7 48. Rg1 Ra2 49. Rh1 Rh2+ 50. Rxh2 Bxh2}\par}

\shortsectionBf{Figure~\ref{fig:motivation2},} \texttt{8/2Q4r/4K3/n7/5n2/7k/8/8 w - -}:

{\footnotesize\raggedright\texttt{1. d4 Nf6 2. c4 e6 3. Nc3 Bb4 4. f3 d5 5. a3 Bxc3+ 6. bxc3 c5 7. cxd5 exd5 8. e3 O-O 9. Bd3 b6 10. Ne2 Re8 11. O-O Ba6 12. Ng3 Bxd3 13. Qxd3 Nc6 14. Bb2 h5 15. e4 c4 16. Qe3 dxe4 17. fxe4 h4 18. Nf5 Nxe4 19. Qf3 Qf6 20. Rad1 Rad8 21. Bc1 Rd5 22. Qh3 Qe6 23. Rde1 Qd7 24. Qg4 Rxf5 25. Rxf5 Nxc3 26. Ref1 Nxd4 27. Rg5 f5 28. Qxh4 Nce2+ 29. Kf2 Re4 30. Qh5 f4 31. Rd5 Qe7 32. Rd1 Ne6 33. Rd7 Qxd7 34. Rxd7 Nxc1 35. Qf7+ Kh7 36. Rxa7 Nd3+ 37. Kf3 Re3+ 38. Kg4 Nf2+ 39. Kh4 f3 40. Qb7 fxg2 41. Qxg2 Nd3 42. Re7 Re5 43. Qc6 Ndf4 44. Qxc4 Ra5 45. Kg4 Rxa3 46. Kf5 Rh3 47. Ke5 Rxh2 48. Qe4+ Kg8 49. Kd6 Rh6 50. Qc4 Kh7 51. Ke5 b5 52. Qc3 b4 53. Qxb4 Rh5+ 54. Kd6 Kg6 55. Qb1+ Kg5 56. Qg1+ Kh4 57. Qe1+ Kh3 58. Ra7 Nd4 59. Rxg7 Rh6+ 60. Ke7 Nc6+ 61. Kf7 Na5 62. Qc3+ Nd3 63. Qc7 Rh5 64. Ke6 Rh8 65. Rf7 Rh7 66. Rf4 Nxf4+}\par}

Next, we qualitatively analyze a subset of adversarial positions to categorize the nature of engine errors. While attributing a single root cause is often difficult, we observe three broad categories: \textit{horizon effect}, \textit{excessive pruning}, and \textit{misevaluation}. We illustrate each category with a representative case study; Figure~\ref{fig:case_studies} shows the first two.

\shortsectionBf{Horizon Effect.}
In Figure~\ref{fig:case_study_horizon}, Winter has a single winning move, \texttt{Kc5} (green arrow). This is the only move that prevents black's pawns from advancing while simultaneously restricting the black king. Since \texttt{Kc5} is a move at the root, we know Winter did not prune it; however, the engine prefers either centralizing the king (\texttt{Ke5}, red arrow) or pushing its own pawn. This error arises because the engine does not see far enough into the future to recognize the decisive role of the black king in the pawn race. We confirmed this is not a misevaluation by manually inputting the correct variation and verifying the engine's evaluation function.

\shortsectionBf{Excessive Pruning.}
Floyd's error in Figure~\ref{fig:case_study_pruning} is different in nature. It plays the only move that does not win (\texttt{Ke8}, red arrow). This error is most likely due to excessive pruning, which prevents the engine from seeing that the sequence starting with the purple arrow, \texttt{Ke8 Re6+ Qxe6}, results in stalemate. This is not a horizon effect, as the variation is short, nor is it a misevaluation, as terminal positions are strictly defined by the rules rather than the evaluation function. Instead, the pruning heuristic rejects the move \texttt{Re6+} (purple arrow) prematurely, because at first glance it appears to simply lose a rook.

\shortsectionBf{Misevaluation.}
For the final case study, we refer back to Figure~\ref{fig:motivation}. Since the optimal move involves capturing a free piece immediately at the root, we know with certainty that the correct move was in the engine's search tree. Consequently, Stockfish's errors in this position are due to neither the horizon effect nor excessive pruning. Stockfish certainly identifies the capture; instead, it simply mis-evaluates the resulting position as a draw, regardless of whether the piece is captured or not.

\begin{figure}[t]
    \centering
    \begin{subfigure}[b]{0.49\columnwidth}
        \centering
        \includegraphics[width=\textwidth]{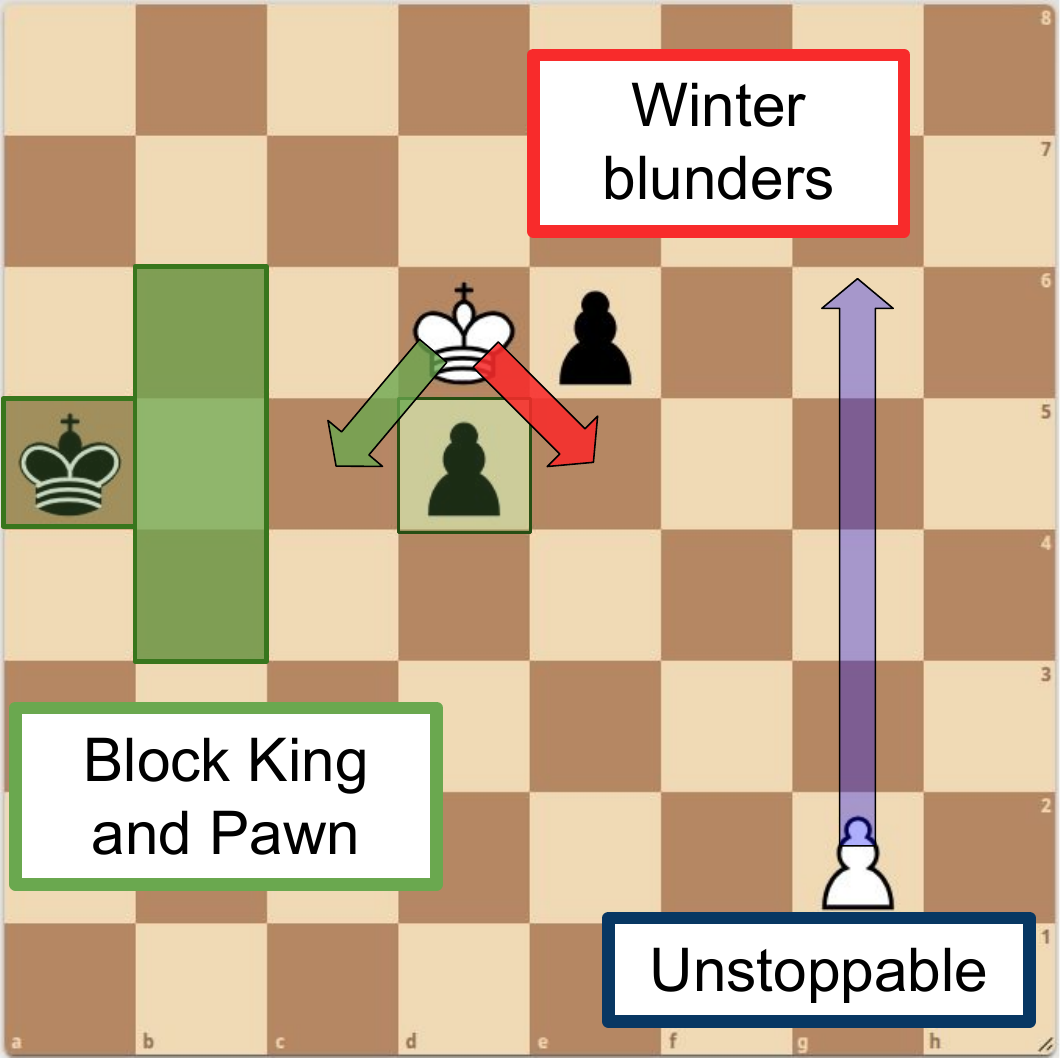} 
        \caption{5-piece adversarial position for Winter. The engine's error is due to the horizon effect.}
        \label{fig:case_study_horizon}
    \end{subfigure}
    \hfill
    \begin{subfigure}[b]{0.49\columnwidth}
        \centering
        \includegraphics[width=\textwidth]{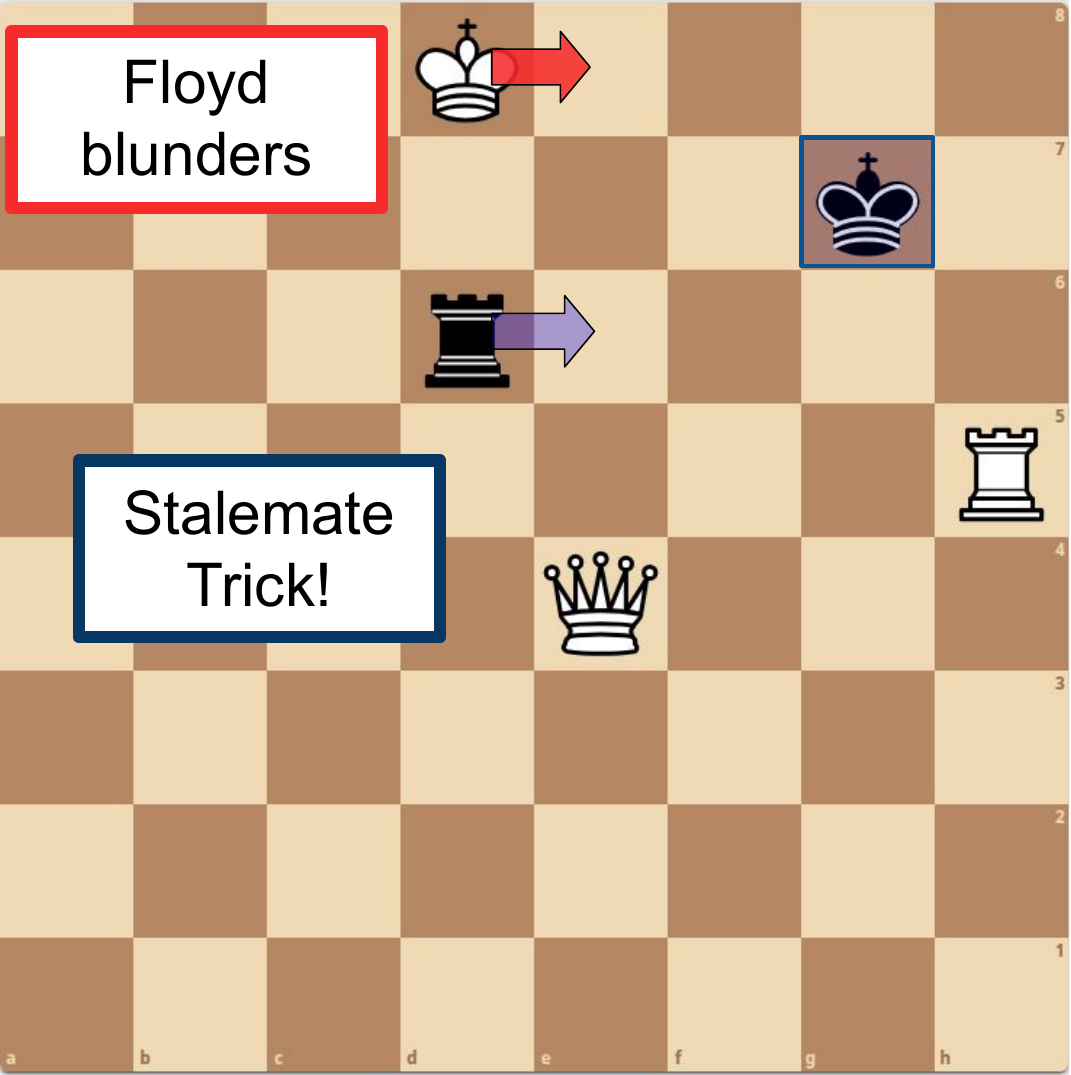}
        \caption{5-piece adversarial position for Floyd. The engine's error occurs due to excessive pruning.}
        \label{fig:case_study_pruning}
    \end{subfigure}
    \caption{Two positions that were selected for the purpose of doing a qualitative root cause analysis.}
    \Description{Two endgame positions used as case studies. Left: Winter misses the only winning king move due to limited lookahead (horizon effect). Right: Floyd prunes a critical tactical line and plays a move that leads to stalemate.}
    \label{fig:case_studies}
\end{figure}

\section{Adversarial Positions in Actual Play}
\label{app:occurrence}

The proof games of \appref{app:qualitative} show that discovered positions are reachable, but not how often such positions arise in play. We measured this in two audits, one of human games and one of engine self-play. Both apply the protocol of our sampling experiments to every distinct five- and six-piece position that the games pass through: the engine searches the position from a fresh state ($1$ thread, $1$~MB hash, $6{,}400$ nodes), and the position counts as adversarial if the chosen move worsens the Syzygy outcome class. Positions with castling rights cannot be probed in the tablebases and are skipped. Table~\ref{tab:occurrence} summarizes the results.

\shortsectionBf{Human Games.} We took all $121{,}332$ rated games of the January 2013 Lichess database. Of these, $11{,}011$ ($9.1\%$) reach five or six pieces, passing through $144{,}588$ distinct positions, of which $142{,}689$ can be probed ($64{,}606$ with five pieces and $78{,}083$ with six). Stockfish errs on $22$ five-piece and $75$ six-piece positions, nine to ten times its rate on uniformly sampled positions; $46$ of its errors turn a win into a draw and $51$ a draw into a loss. Winter errs on $214$ and $354$, $31$ to $32$ times its uniform rate. Measured per game, $0.8\%$ of the games that reach such an endgame pass through a Stockfish error and $3.6\%$ through a Winter error.

\shortsectionBf{Engine Self-Play.} We played Stockfish against itself with the same binary on both sides, $6{,}400$ nodes per move, one thread, a $16$~MB hash, openings from the UHO\_Lichess\_4852\_v1 book, and neither tablebases nor adjudication, so every game is played to its end. Of $5{,}000$ distinct games, $2{,}873$ reach five or six pieces and $2{,}861$ contain at least one probeable position. Stockfish errs on $43$ of $32{,}579$ five-piece and $40$ of $32{,}295$ six-piece positions; $67$ of these errors turn a draw into a loss and $16$ a win into a draw. In all, $51$ of the $2{,}861$ games ($1.8\%$) pass through at least one of them.

\begin{table}[h]
\centering
\caption{Share of distinct five- and six-piece positions in actual games on which the engine makes an outcome-changing error at $6{,}400$ nodes, relative to its rate on uniformly sampled positions, and share of the games reaching such an endgame that pass through at least one error.}
\label{tab:occurrence}
\begin{adjustbox}{max width=\linewidth}
\begin{tabular}{llcccc}
\toprule
\textit{Games} & \textit{Engine} & \textit{5p (\%)} & \textit{6p (\%)} & \textit{vs.\ Uniform} & \textit{Games (\%)} \\
\midrule
Lichess 2013-01 & Stockfish & 0.034 & 0.096 & $9\times$ / $10\times$ & 0.8 \\
Lichess 2013-01 & Winter & 0.331 & 0.453 & $32\times$ / $31\times$ & 3.6 \\
Self-play & Stockfish & 0.132 & 0.124 & $36\times$ / $12\times$ & 1.8 \\
\bottomrule
\end{tabular}
\end{adjustbox}
\end{table}

Two caveats apply to both audits. Each position is searched from a fresh state, as in our sampling experiments, so an error does not imply that the engine played the losing move in the game itself, where its search would have started from a warm hash table. Positions within one game are also correlated, so the per-position rates rest on fewer independent observations than their counts suggest. In the human games, the players of 2013 were also weaker on average than today's, and in self-play the unadjudicated games add many positions that are already decided, which lowers the per-position rate. Even so, both audits show that the errors we search for are not artifacts of uniform sampling: they occur in human and engine games at rates well above the uniform base rate.

\section{Implementation Details}\label{app:implementation}

Our code is implemented in Python 3.12.2 using PyTorch~\citep{pytorch} and NumPy~\citep{numpy}. For our model-based sampling algorithms, we rely on TorchGFN~\citep{torchgfn} for GFlowNet and Stable-Baselines3~\citep{stable-baselines3} for PPO. The Metropolis--Hastings, Uniform Sampling, and our AS-LE algorithm were implemented from scratch. This custom approach allowed us to perform detailed internal logging and observe their operation, with performance consistent with standard libraries, such as scipy. Our AS-LE algorithm is a modification of uniform sampling that incorporates local search. Every AS-LE run reported outside the ablation of \appref{app:asle_ablation} uses a piece-transformation probability of $p_t = 0.1$.
We use the ResNet~\citep{he2016deep} neural network, known for its ability to learn complex patterns in data, to construct a GFlowNet capable of generating adversarial positions. Our ResNet implementation is a modified version of Pytorch's official implementation. Specifically, we employ $14$ residual blocks, each with $256$ filters, a kernel size of $3 \times 3$, and identity mapping for residual connections. The number of residual blocks was selected to be as close to prior work~\citep{alphazero} as possible without running into out-of-memory issues.

\begin{table}[t!]
\centering
\caption{Overview of hyper-parameter settings for training, rewards, and the chess engine.}
\setlength{\tabcolsep}{12pt}
\resizebox{1\columnwidth}{!}{
\begin{tabular}{|l|l|}
\hline
\textbf{Hyperparameter}      & \textbf{Value} \\ \hline \hline
\multicolumn{2}{|c|}{\textbf{Neural Network Training}} \\ \hline \hline
Batch Size                   & 256                    \\ \hline
Optimizer                    & Adam                   \\ \hline
\multirow{2}{*}{Learning Rate} & $3 \times 10^{-3}$ for Flow Head \\ \cline{2-2}
                             & $3 \times 10^{-4}$ for others    \\ \hline
\multirow{2}{*}{Adam Parameters} & $\beta_1 = 0.9$, $\beta_2 = 0.999$ \\ \cline{2-2}
                             & $\varepsilon = 10^{-8}$, no weight decay \\ \hline
Lambda (SubTB Loss)          & 0.8                    \\ \hline
\multirow{3}{*}{FP Model Temp} & 32 max                 \\ \cline{2-2}
                             & 0.996 decay per batch  \\ \cline{2-2}
                             & 1 min                  \\ \hline \hline
\multicolumn{2}{|c|}{\textbf{Reward Function}} \\ \hline \hline
Reward Base $\beta_b$          & $1 \times 10^{-5}$     \\ \hline
Valid Position Reward ($\beta_l$)   & 0.1                    \\ \hline
Balanced Material Reward ($\beta_m$) & 0.9                    \\ \hline
Adversarial Outcome Reward ($\beta_o$) & 125                    \\ \hline \hline
\multicolumn{2}{|c|}{\textbf{Chess Engine}} \\ \hline \hline
Threads                  & $1$        \\ \hline
Hash                      & $1$                      \\ \hline
All other parameters                     & engine defaults                      \\ \hline

\end{tabular}}
\label{tab:hyperparameters}
\end{table}

The network incorporates three distinct output heads. The \emph{forward policy} head predicts the action probabilities for generating the next state in a trajectory, guiding the network towards high-reward positions. The \emph{backward policy} head estimates the probability of transitioning to the previous state on a trajectory, which facilitates efficient sampling and exploration of the state space. Lastly, the \emph{flow estimation} head estimates the flow of a given state, which represents the probability that the state is visited during the generation process. This information is needed for training the network and ensuring convergence to the desired distribution. These three heads share a common ResNet backbone, capitalizing on the inherent overlap in features relevant to each task. This shared representation improves the network's ability to generalize across subproblems and learn efficient representations of chess positions.

We use the Adam optimizer in all our experiments with a learning rate set to $3e-4$. This was initialized at $10$ times the value used in TorchGFN, since the base value resulted in slow convergence. We used a batch size of $256$, chosen as a compromise to allow a fast training speed while accommodating a large model. An overview of training hyperparameters can be found in Table~\ref{tab:hyperparameters}.  

\section{Relation of AS-LE to Existing Algorithms}
\label{app:asle_relation}

What separates AS-LE from the algorithm families below is its objective: they either seek a single high-quality state or sample from a target distribution, whereas AS-LE enumerates all members of the error set that it can reach within its budget. Its ingredients---uniform restarts, neighborhood expansion, a visited set---are individually classical, and this section makes precise which combination of them the enumeration objective requires, and why the standard combinations do not serve it. Table~\ref{tab:asle_relation} summarizes the comparison.

\shortsectionBf{Multi-Start Local Search.} Random-restart hill climbing~\citep{russell2010artificial} maintains a single incumbent, moves along non-decreasing reward, and restarts after a tuned stagnation patience. Two properties of our problem break this template. First, the landscape is plateau-dominated. Adversariality is binary, and even under the shaped reward of Section~\ref{ssec:adapting_samplers} nearly all neighbors of a position score identically, so ``climbing'' reduces to an undirected walk that samples one neighbor at a time. Second, an incumbent-based search passes \emph{through} clusters: after finding an adversarial position, it moves to a single successor and may never return, even though Section~\ref{sec:background} shows the abandoned neighborhood is the most valuable region in the entire space. AS-LE instead maintains a frontier stack, onto which every discovered error pushes \emph{all} of its neighbors. The visited set guarantees each position is queried at most once per local phase, and the local phase terminates exactly when the stack empties---that is, when the connected component of $\mathcal{A}$ containing the seed has been fully mapped (up to budget truncation). The local phase is thus best understood as a depth-first flood fill of a cluster, with membership decided by oracle queries, rather than as local search.

\shortsectionBf{Iterated Local Search.} ILS~\citep{lourenco2003iterated} alternates local descent with small perturbations of the current local optimum, thus biasing successive descents toward correlated basins. AS-LE makes the opposite choice: restarts are uniform over $\mathcal{B}$, because under the unique-discovery objective the value of a restart lies in reaching a \emph{new} cluster, and a perturbation-based restart would tend to re-enter the cluster just exhausted, spending queries on positions already visited.

\shortsectionBf{GRASP.} Greedy randomized adaptive search procedures~\citep{feo1995greedy} pair a randomized greedy construction phase with local improvement. The construction phase requires an incremental heuristic that scores partial solutions; our oracle is defined only on complete legal positions, and partial boards carry no signal. More fundamentally, GRASP returns the best solution encountered, whereas AS-LE's output is the entire set $\mathcal{A}_{found}$.

\shortsectionBf{Basin Hopping and MCMC.} Basin hopping~\citep{wales1997global} perturbs between local minimization runs in pursuit of a global optimum, and tempered MCMC variants jump between modes while preserving a target stationary distribution. Both revisit states by design (in MCMC, reversibility requires it), which is harmless when estimating expectations but wasteful when the budget is metered in unique discoveries. AS-LE's visited set converts every oracle call into a test of a new candidate.

\shortsectionBf{Coverage-Guided Fuzzing.} Among software-testing methods, AS-LE is closest in spirit to corpus-based fuzzers~\citep{godefroid2008automated}, which maintain a queue of interesting inputs and mutate them in search of new failures. The differences are that fuzzers mutate stochastically and prioritize seeds using graded feedback such as branch coverage, whereas AS-LE observes only a binary oracle and therefore substitutes exhaustive neighborhood enumeration for feedback-guided mutation; its global phase plays the role of the fuzzer's seed corpus.

\begin{table}[h!]
\centering
\caption{Design comparison of AS-LE with related algorithm families, by state kept, restart trigger, whether a position can be evaluated twice, and the objective the search optimizes.}
\label{tab:asle_relation}
\renewcommand{\arraystretch}{1.1}
\begin{adjustbox}{max width=\linewidth}
\begin{tabular}{lllll}
\toprule
\textit{Method} & \textit{State kept} & \textit{Restart trigger} & \textit{Revisits} & \textit{Objective} \\
\midrule
RRHC & incumbent & stagnation patience & possible & maximize reward \\
SA & incumbent & cooling schedule & by design & maximize reward \\
Tabu & incumbent + tabu list & stagnation & discouraged & maximize reward \\
EA & population & none & possible & maximize reward \\
ILS & incumbent + best & perturb optimum & possible & maximize reward \\
GRASP & partial + incumbent & every iteration & possible & maximize reward \\
Basin hopping & incumbent + best & perturb after descent & possible & maximize reward \\
MH (MCMC) & current state & none & by design & sample $\propto$ reward \\
Fuzzing & seed corpus & none & possible & maximize coverage \\
\midrule
AS-LE & frontier stack + visited set & stack empty & never & enumerate error set \\
\bottomrule
\end{tabular}
\end{adjustbox}
\end{table}

\section{Discovery in Other Games}
\label{app:other_games}

Section~\ref{sec:background} showed that the dense clustering of adversarial positions is not specific to chess (Tables~\xnum{tab:full_density_draughts} and~\xnum{tab:full_density_xiangqi}\xsuffix{tab:full_density_xiangqi}). Here we confirm that AS-LE's discovery advantage carries over as well. We repeat the main sampling comparison (Figure~\ref{fig:uap_usr_comparison}) in International Draughts, against the engine Scan~\citep{scan}, and in Xiangqi, against the engine Pikafish~\citep{pikafish}, using the identical protocol and the $6400$-node budget. Figures~\ref{fig:uap_draughts} and~\ref{fig:uap_xiangqi} report the results.

The picture matches chess: AS-LE discovers more unique adversarial positions than every baseline at every piece count of both games, usually by a wide margin. The clearest exception is simulated annealing in $7$-piece Draughts, whose two best runs nearly match AS-LE ($312$K and $319$K, against $315$K--$329$K for AS-LE) while its third stalls at $154$K. SA stalls more often at smaller piece counts (one $5$-piece run stays flat below $100$ positions), reflecting its sensitivity to the cooling schedule. For Xiangqi we report $5$ and $6$ pieces; at $4$ pieces adversarial positions are essentially absent---every method finds fewer than ten---consistent with the near-zero base rate noted for that setting in Section~\ref{sec:background}.

\begin{figure*}[t]
    \centering
    \includegraphics[width=\linewidth]{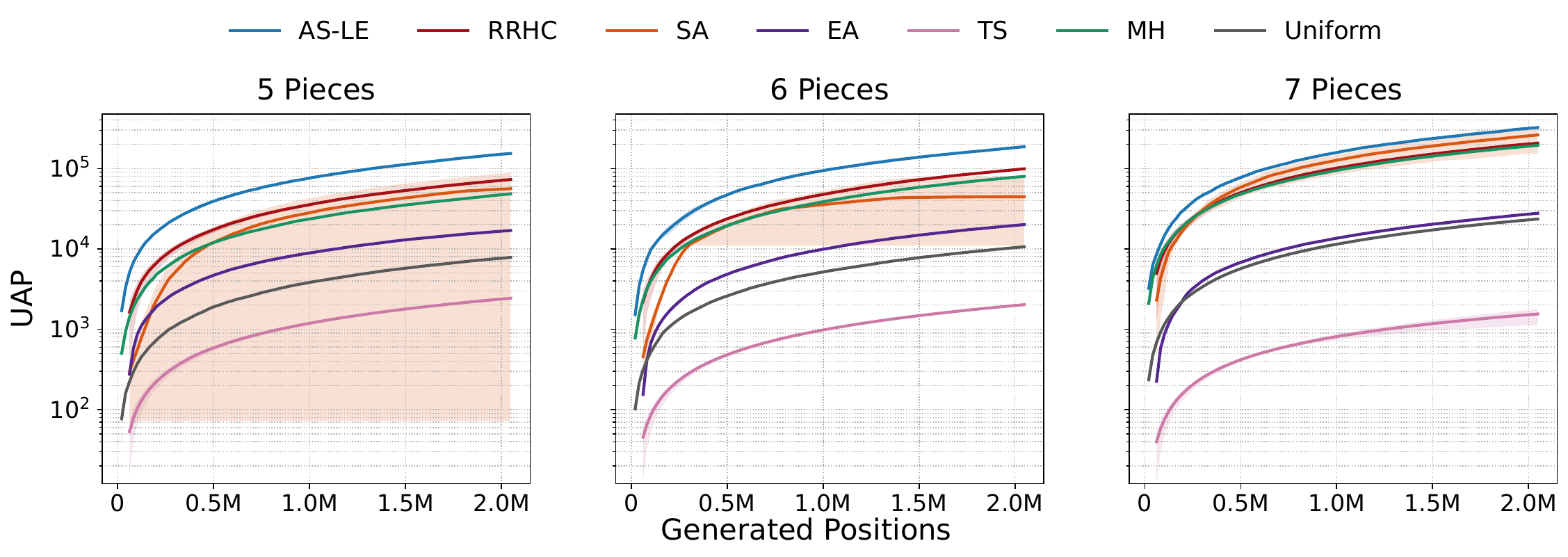}
    \caption{Log-scale Unique Adversarial Positions (UAP) of sampling methods in International Draughts (engine Scan), for $5$, $6$, and $7$ pieces at a $6400$-node budget. Curves are means with min--max bands over three runs (one for EA, and for Uniform at $5$ and $6$ pieces). AS-LE remains best in every setting. Compare with Figure~\ref{fig:uap_usr_comparison} (chess).}
    \Description{Three plots comparing sampling methods by the number of unique adversarial positions found (log scale) in International Draughts, for 5, 6, and 7 pieces, showing AS-LE best throughout.}
    \label{fig:uap_draughts}
\end{figure*}

\begin{figure*}[t]
    \centering
    \includegraphics[width=0.7\linewidth]{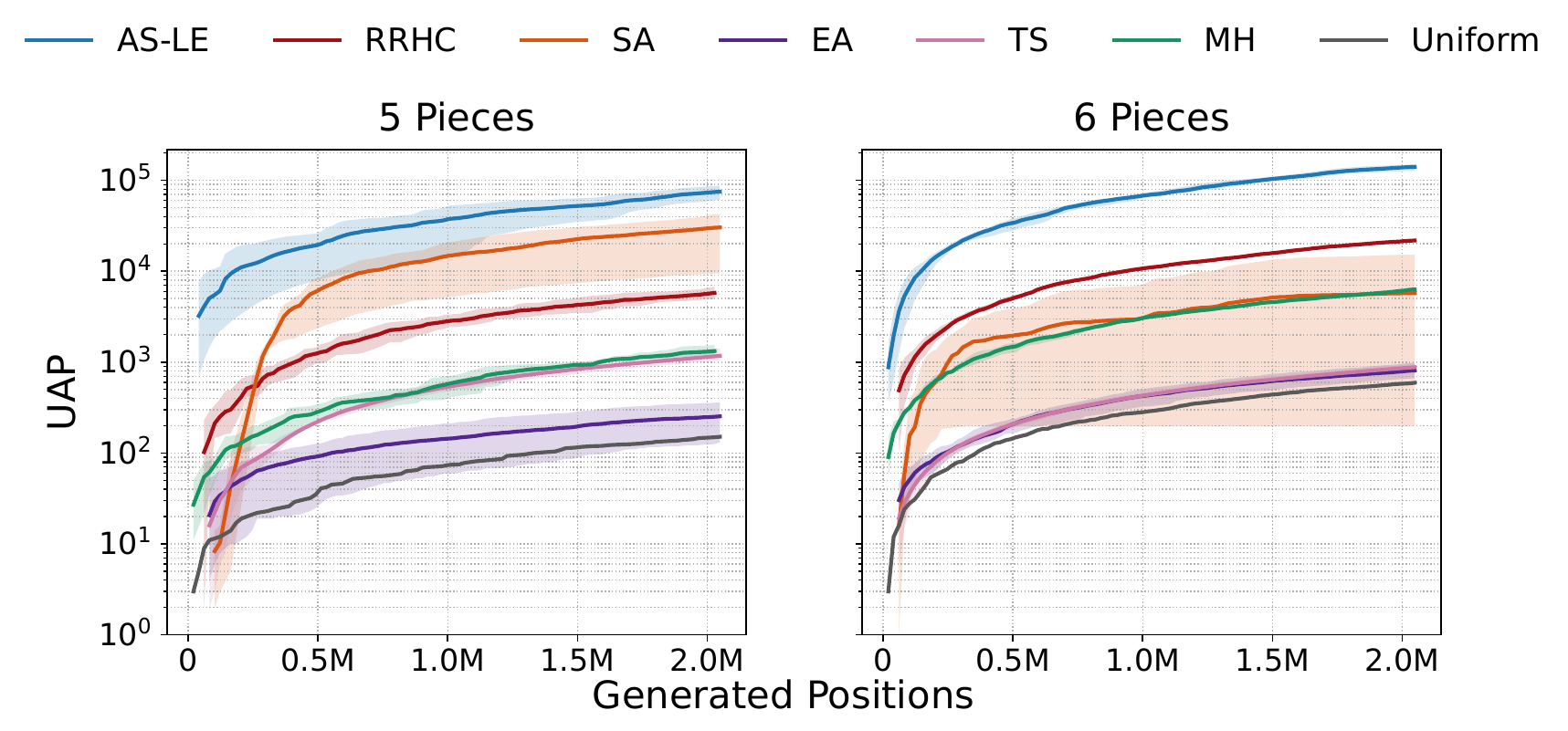}
    \caption{Log-scale Unique Adversarial Positions (UAP) of sampling methods in Xiangqi (engine Pikafish), for $5$ and $6$ pieces at a $6400$-node budget. Curves are means with min--max bands over three runs (one for Uniform). AS-LE is best throughout.}
    \Description{Two plots comparing sampling methods by the number of unique adversarial positions found (log scale) in Xiangqi, for 5 and 6 pieces, showing AS-LE best throughout.}
    \label{fig:uap_xiangqi}
\end{figure*}

\section{Closing the Loop: Engine Repair}
\label{app:closing_loop}

This section documents the repair experiment summarized in Section~\ref{eva:closing_loop}: how the training data was built from AS-LE's discoveries, how much of it is needed, whether the improvement generalizes, what it costs in playing strength, and how much harder the repaired engine is to attack.

\shortsectionBf{Why Winter.} Repairing an engine, unlike auditing one, requires retraining its evaluation network, and therefore its training corpus and pipeline. That is what fixes the choice of target: Winter learns from $260$M positions, whereas Stockfish's network is trained on more than $100$B~\citep{stockfish18}, so an equivalent experiment on Stockfish would mean reproducing a corpus roughly $400$ times larger before any adversarial data could be mixed in. We therefore demonstrate the loop on the engine where it is computationally feasible; nothing in the method is specific to Winter, and the audit half of the pipeline runs against Stockfish throughout the rest of the paper.

\shortsectionBf{Seed Expansion.} Engines select the move they believe lead to the best positions. For this reason it matters little if the adversarial positions themselves are evaluated adequately by the network and thus training on the discovered positions alone therefore supplies little signal. What errs is the search over its descendants. We instead treat each adversarial position as a \emph{seed} and expand it into its descendants: the position itself, the position after every legal move, every position along the engine's principal variation at the node count the seed was found with, and the principal variation following each non-engine move that preserves the tablebase-best win/draw/loss class. Positions in check or already terminal are dropped, and every retained position is labeled with its Syzygy-exact outcome from the side to move. Because a seed that is itself in check contributes only its descendants, the seeds are not a subset of the resulting dataset.

\begin{table}[h!]
\centering
\caption{Training datasets. Each is a set of AS-LE seed positions expanded into their descendants, generated up to a cap of $10$M stored positions. \texttt{PvU1}--\texttt{PvU4} draw seeds uniformly at random; \texttt{Bal}, \texttt{Pv} and \texttt{Pv2} draw round-robin over material signatures under a per-signature cap.}
\label{tab:finetune_data}
\renewcommand{\arraystretch}{0.9}
\begin{adjustbox}{max width=\linewidth}
\begin{tabular}{lccc}
\toprule
\textit{Dataset} & \textit{Seeds} & \textit{Stored positions} & \textit{Per seed} \\
\midrule
\texttt{Bal}  & 561{,}850 & 10{,}000{,}013 & 17.8 \\
\texttt{Pv}   & 319{,}335 & 10{,}000{,}000 & 31.3 \\
\texttt{Pv2}  & 318{,}210 & 10{,}000{,}046 & 31.4 \\
\midrule
\texttt{PvU1} & 304{,}424 & 10{,}000{,}016 & 32.8 \\
\texttt{PvU2} & 304{,}320 & 10{,}000{,}036 & 32.9 \\
\texttt{PvU3} & 304{,}511 & 10{,}000{,}021 & 32.8 \\
\texttt{PvU4} & 304{,}961 & 10{,}000{,}018 & 32.8 \\
\midrule
\texttt{PvU1--4} & \textbf{1{,}218{,}216} & 40{,}000{,}091 & 32.8 \\
\bottomrule
\end{tabular}
\end{adjustbox}
\end{table}

\shortsectionBf{Datasets.} Table~\ref{tab:finetune_data} gives the counts. All $1{,}218{,}216$ \texttt{PvU} seeds are distinct and no seed is shared between the four sets, so they combine without overlap. $\text{Winter}^{+}$ trains on \texttt{PvU1}: $304{,}424$ seeds expanded to $10{,}000{,}016$ labeled positions. Round 1 used \texttt{Pv}, whose round-robin cap of $688$ seeds per material signature is what the sweep below identifies as its failure.

\shortsectionBf{Provenance of the Seeds.} The seeds differ from the discovery protocol of Section~\ref{sec:experimental_setup} in two ways. The seeds were collected before we fixed the reported query budget, from AS-LE runs allowed to continue past $2{,}048{,}000$ queries, and the pool they were drawn from includes a $12{,}800$-node run started out of curiosity, above the $6400$-node cap used everywhere else in the paper. Neither weakens the results below, which are measured on held-out positions and by an independent re-attack, but the seeds are not a sample of exactly the runs reported in Section~\ref{eva:comparison}.

\shortsectionBf{Finetuning.} All variants start from Winter v4.02's released evaluation network and are trained on a mixture of Winter's original training data (weight $0.25$) and the expanded adversarial data, for $42$ epochs at batch size $64$ and initial learning rate $0.008$. Optimization uses SGD with momentum $0.9$ and no weight decay, and no gradient clipping. A step schedule halves the learning rate every $6$ epochs, and training ends once it falls below $10^{-4}$, after the seventh drop. The objective is Winter's own training loss, a mean-squared-error regression term on the expected score plus a cross-entropy term at weight $0.04$; the optional draw-probability term is disabled. Both corpora are resampled every epoch, so each epoch draws a fresh $25\%$ subsample of the original data and of the adversarial set. We denote a mixture by $G\langle N\rangle p\langle XX\rangle$, where $N$ is the number of independently generated $10$M-position adversarial sets included and $XX$ is the percentage weight given to them; the product $N \times XX$ is the adversarial mass seen per epoch. The main text reports $G1p25$ as $\text{Winter}^{+}$.

\shortsectionBf{Metrics.} \emph{Blunder rate} is the criterion the sampler itself selected on: the engine searches a base position at its recorded node count with a cold hash table and errs if its chosen move worsens the tablebase win/draw/loss class, with cursed wins and blessed losses counted as draws. \emph{Eval MAE} is the absolute difference between the network's static expected score and the tablebase expected score, with no search involved, so a correctly recognized dead draw reads $0$. Both are measured on $5{,}000$ AS-LE discoveries that the model never trained on.

\begin{table}[h!]
\centering
\caption{Data-mixture sweep, ordered by adversarial positions seen per epoch. Equal-mass pairs (\emph{twin}) draw that mass from different numbers of distinct positions. Blunder rate and MAE are out-of-sample. Stock Winter v4.02, the discovery target, reads $100.00\%$ / $0.2176$ by construction.}
\label{tab:finetune_grid}
\renewcommand{\arraystretch}{0.9}
\begin{adjustbox}{max width=\linewidth}
\begin{tabular}{lccclc}
\toprule
\textit{Aux/epoch} & \textit{Variant} & \textit{Blunder (\%)} & \textit{MAE} & \textit{Twin} & \textit{Blunder (\%)} \\
\midrule
2.5M  & $G1p25$ ($\text{Winter}^{+}$) & 43.74 & 0.1216 & --- & --- \\
5M    & $G1p50$  & 39.66 & 0.1207 & $G2p25$ & 39.48 \\
7.5M  & $G1p75$  & 37.46 & 0.1191 & $G3p25$ & 36.90 \\
10M   & $G1p100$ & 36.00 & 0.1168 & $G4p25$ & 36.30 \\
15M   & $G2p75$  & 33.48 & 0.1141 & $G3p50$ & 33.90 \\
20M   & $G2p100$ & 31.88 & 0.1134 & $G4p50$ & 31.86 \\
22.5M & $G3p75$  & 31.16 & 0.1100 & --- & --- \\
30M   & $G3p100$ & 30.96 & 0.1082 & $G4p75$ & 30.58 \\
40M   & $G4p100$ & \textbf{29.26} & 0.1090 & --- & --- \\
\midrule
2.5M (balanced) & round 1 & 79.18 & 0.2152 & --- & --- \\
\bottomrule
\end{tabular}
\end{adjustbox}
\end{table}

\shortsectionBf{How Much Data Is Needed.} Table~\ref{tab:finetune_grid} sweeps the mixture, with two main observations. First, the blunder rate depends on the total adversarial mass per epoch and not on how many distinct positions supply it: every equal-mass pair agrees to within $0.6$ percentage points, against a binomial standard error of roughly $0.7$ points at $n = 5{,}000$. Most directly, $G4p25$ draws its $10$M positions per epoch from a pool of $40$M distinct positions and $G1p100$ from a pool of $10$M, yet they land at $36.30\%$ and $36.00\%$. Four times the unique data buys nothing at equal weight, which means that beyond roughly $10$M positions the constraint is optimization budget rather than discovery: AS-LE already produces more adversarial data than the repair can absorb. Second, returns are decelerating but not saturated, at about $4$ points per doubling up to $20$M and $2.6$ points from $20$M to $40$M, and our best cell still errs on $29.26\%$ of held-out discoveries.

\shortsectionBf{Generalization.} Because the evaluation positions are themselves AS-LE discoveries, we must separate ``learned these positions'' from ``learned the pattern.'' We pair each of $5{,}000$ trained-on seeds with an untrained discovery of the same material signature and node count, excluding from the control pool any position belonging to any of the four adversarial sets. Averaged over the $15$ trained variants, the in-sample minus out-of-sample blunder rate is $-0.41$ percentage points (range $-1.04$ to $+0.64$) against a per-model standard error near $1$ point, so at most about $1\%$ of a roughly $65$-point improvement is position-specific. The static evaluation agrees: for $\text{Winter}^{+}$ the paired in-minus-out MAE is $-0.00238 \pm 0.00133$ ($z = -1.79$), against a null of $+0.00060$ measured on the unmodified network.

\shortsectionBf{Playing Strength.} $\text{Winter}^{+}$ was tested against stock Winter v4.02 under a sequential probability ratio test with $H_0$ at $-5$ Elo and $H_1$ at $0$ Elo, at $8.0+0.08$s, one thread and an $8$ MB hash. The test accepted $H_1$ after $13{,}636$ games (LLR $3.08$ against a bound of $2.94$; W $3293$ / L $3219$ / D $7124$; pentanomial $[272, 1627, 2966, 1661, 292]$), with a point estimate of $+1.89 \pm 3.72$ Elo. Neutrality rather than gain is the expected outcome: Games at this time control are usually decided before the endgame. The test rules out the failure mode that matters: a repair that trades general play for endgame accuracy.

\begin{table}[h!]
\centering
\caption{Distinct adversarial positions AS-LE discovers per run against each network, under an identical budget of $2{,}048{,}000$ queries. \emph{Ratio} is $\text{Winter}^{+}$ over stock Winter v4.02. The round-1 column is the material-balanced variant.}
\label{tab:reattack}
\renewcommand{\arraystretch}{0.9}
\begin{adjustbox}{max width=\linewidth}
\begin{tabular}{cccccc}
\toprule
\textit{Pieces} & \textit{Nodes} & \textit{Winter v4.02} & \textit{Round 1} & $\text{Winter}^{+}$ & \textit{Ratio} \\
\midrule
5 & 400  & 255{,}921 & 267{,}691 & 202{,}333 & 0.79 \\
5 & 1600 & 208{,}735 & 204{,}543 & 153{,}139 & 0.73 \\
5 & 6400 & 175{,}584 & 166{,}509 & 119{,}503 & 0.68 \\
\midrule
6 & 400  & 250{,}840 & 241{,}129 & 221{,}480 & 0.88 \\
6 & 1600 & 203{,}332 & 195{,}722 & 182{,}787 & 0.90 \\
6 & 6400 & 195{,}112 & 184{,}753 & 142{,}844 & 0.73 \\
\bottomrule
\end{tabular}
\end{adjustbox}
\end{table}

\shortsectionBf{Re-Attacking the Repaired Engine.} Table~\ref{tab:reattack} reports the yields behind Section~\ref{eva:closing_loop}. Every run spends the same $2{,}048{,}000$ queries, and within a run every recorded success is already a distinct position, so success rate and unique success rate coincide. Pooled over budgets, $\text{Winter}^{+}$ gives up $25.8\%$ fewer distinct adversarial positions at $5$ pieces and $15.7\%$ fewer at $6$. At $5$ pieces the separation is clean run to run: the three $\text{Winter}^{+}$ replicates lie entirely below the two stock replicates at all three budgets, with $117.1$--$123.2$k against $170.7$--$180.5$k at $6400$ nodes. The reduction also grows with the target's node budget at $5$ pieces ($0.79$, $0.73$, $0.68$), so the repair helps most at the deepest search we tested, the setting closest to how engines are used in analysis and tournaments. At $6$ pieces the effect is both smaller and non-monotone, and we read no trend into three points.

Before measuring any of this we confirmed the identity of the deployed network rather than assuming it: a locally rebuilt $\text{Winter}^{+}$ reproduces $200/200$ recorded moves at $400$ nodes and $5$ pieces and $120/120$ at $6400$ nodes and $6$ pieces, whereas stock Winter v4.02 reproduces only $35.0\%$ and $37.5\%$ of the same moves.

\shortsectionBf{Why Round 1 Failed.} Our first attempt used a \emph{material-balanced} selection of the same discoveries, drawn round-robin over material signatures with a per-signature cap. It left the blunder rate at $79.18\%$ (Table~\ref{tab:finetune_grid}) and AS-LE's yield statistically unchanged, at $1.00\times$ the stock yield at $5$ pieces and $0.96\times$ at $6$ (Table~\ref{tab:reattack}), both inside the replicate spread. This is an independent route to the same conclusion as the blunder rate, and the mechanism is clear. Both sets draw about $2.4\%$ of AS-LE's $13.0$M discoveries, but a uniform draw keeps that share of every material signature, whereas capping each signature at $688$ seeds starves the common ones, which are exactly the material the engine misjudges most. The ten most common signatures account for $34\%$ of the discoveries and \texttt{KNNvKP} alone for $7.7\%$, of which the balanced set kept $0.07\%$, against about $2.3\%$ under the uniform draw. Round 1 and $\text{Winter}^{+}$ share a starting checkpoint, an adversarial weight and an adversarial mass per epoch, and differ only in this composition, so the comparison isolates it. The skew of AS-LE's discoveries is itself a finding about where the engine is weak, and balancing it away discards the signal the repair needs.

\begin{table}[h!]
\centering
\caption{Adversarial Position Transferability (APT, Section~\ref{sec:experimental_setup}) between stock Winter v4.02 and $\text{Winter}^{+}$, in both directions, over $18{,}000$ positions per direction. Each position is searched at its discovery node count, from a cold hash table.}
\label{tab:repair_transfer}
\renewcommand{\arraystretch}{0.9}
\begin{adjustbox}{max width=\linewidth}
\begin{tabular}{lcccc}
\toprule
\textit{Direction} & \textit{Pieces} & \textit{400} & \textit{1600} & \textit{6400} \\
\midrule
Winter $\rightarrow$ $\text{Winter}^{+}$ & 5 & 43.40 & 40.03 & 36.07 \\
Winter $\rightarrow$ $\text{Winter}^{+}$ & 6 & 54.60 & 47.03 & 36.90 \\
\midrule
$\text{Winter}^{+}$ $\rightarrow$ Winter & 5 & 62.93 & 61.50 & 60.50 \\
$\text{Winter}^{+}$ $\rightarrow$ Winter & 6 & 59.77 & 58.60 & 57.43 \\
\bottomrule
\end{tabular}
\end{adjustbox}
\end{table}

\shortsectionBf{Transfer Between the Original and Repaired Networks.} Measuring transferability in both directions indicates whether the repair is a genuine robustness gain or a relocated weakness. Table~\ref{tab:repair_transfer} reports it. Pooled, $\text{APT}(\text{Winter}, \text{Winter}^{+}) = 43.01\%$, so the repair fixes $57\%$ of the positions that beat stock Winter, while $\text{APT}(\text{Winter}^{+}, \text{Winter}) = 60.12\%$, so $60\%$ of what AS-LE had to find against the repaired network already beat stock Winter and only about $40\%$ is genuinely new. A control confirms the searches are deterministic enough for these numbers to mean what they appear to: replaying each position against the engine that found it reproduces the recorded move $99.97$--$99.99\%$ of the time, so nothing needs discounting for search noise.

The asymmetry points to a real gain, although the two directions are measured on different positions, so the common pool below is the cleaner comparison. Had the repair merely moved the network's weaknesses around, the two directions would agree, which is exactly what round 1 shows: its near-symmetric $79.0\%$ and $79.8\%$ (over $4{,}000$ positions per setting) is the signature of a network that did not meaningfully change. At $43\%$ against $60\%$, the attacker is instead being pushed into a residue of positions that the original network also erred on, rather than onto a new weakness specific to $\text{Winter}^{+}$. The depth trend is likewise direction-dependent. Winter $\rightarrow \text{Winter}^{+}$ transfer falls steadily with the node budget ($54.60\%$ to $36.90\%$ at $6$ pieces) while $\text{Winter}^{+} \rightarrow$ Winter is nearly flat ($59.77\%$ to $57.43\%$). As with the yield ratios in Table~\ref{tab:reattack}, the repair matters most at the deepest search.

The pooled $43.01\%$ also serves as an independent check on the sweep in Table~\ref{tab:finetune_grid}, which puts $\text{Winter}^{+}$'s out-of-sample blunder rate at $43.74\%$. The two numbers come from different corpora, different sampling, and different measurement code, and agree to within $0.7$ points. One caveat: the two corpora are not equally deep samples, since $\text{Winter}^{+}$'s $6$-piece pool holds $142$k--$221$k distinct positions against Winter's $390$k--$502$k, Winter having two replicate runs there and $\text{Winter}^{+}$ one. This does not bias the per-position transfer rate, but the $\text{Winter}^{+} \rightarrow$ Winter figures rest on the smaller pool.

\shortsectionBf{Common Pool.} Because each transfer direction is measured on the positions found against the other network, we also tested both networks on positions neither of them selected: $1{,}500$ AS-LE discoveries per setting against Stockfish and Floyd at $5$ and $6$ pieces and $400$, $1600$ and $6400$ nodes, $18{,}000$ positions in all, each searched by both networks at its discovery node budget from a cold hash. Stock Winter errs on $30.98\%$ of them and $\text{Winter}^{+}$ on $24.51\%$, a relative reduction of $20.9\%$, and $\text{Winter}^{+}$ errs less often in all twelve settings (for example $35.4\%$ against $38.1\%$ for Stockfish at $6$ pieces and $400$ nodes, and $10.7\%$ against $18.8\%$ for Floyd at $5$ pieces and $6400$ nodes). Both networks err on $2{,}990$ positions, only stock Winter on $2{,}586$ and only $\text{Winter}^{+}$ on $1{,}422$ (McNemar $z \approx 18$). The repair thus fixes $46\%$ of stock Winter's errors on this pool, while $32\%$ of $\text{Winter}^{+}$'s errors are new: a net reduction with partial relocation.

\shortsectionBf{Caveats.} Three limits bound what this experiment shows. The positions were discovered against stock Winter v4.02, so its $100\%$ blunder rate is definitional and not a baseline; the sound comparisons are round 1 against $\text{Winter}^{+}$, which share a starting checkpoint, and either against the re-attack yields, which are measured by an independent search. Playing strength was tested for $\text{Winter}^{+}$ only, which is the \emph{weakest} cell of the sweep; the heavier mixtures push adversarial mass $6$ to $16\times$ higher, and that is where crowding out of the main training signal would first appear, so any heavier model would need its own strength test. Finally, the evaluation positions follow the distribution of AS-LE's discoveries, which is by construction where the base engine errs, so every model in Table~\ref{tab:finetune_grid} is being graded on the base model's error set. The re-attack in Table~\ref{tab:reattack} avoids this last objection, since AS-LE searches for $\text{Winter}^{+}$'s own errors rather than replaying those of the base model.

\fi

\end{document}